\documentclass[preprint,nopreprintline,12pt,authoryear]{elsarticle}

\usepackage{amsmath,amssymb}
\usepackage{graphicx}
\usepackage{algorithm}
\usepackage{algpseudocode}
\usepackage{booktabs}
\usepackage{xcolor}
\usepackage{array}
\usepackage[hidelinks]{hyperref}

\newcommand{\Ours}{MAGPIE}
\newcommand{\OursZero}{MAGPIE ($\pi{=}0$)}
\newcommand{\PMfour}{PM4}
\newcommand{\PT}{P--T}
\newcommand{\PTM}{P--T--M}

\makeatletter
\@ifundefined{highlights}{}{}
\@ifundefined{els@bparagraph}{}{%
  \def\els@aparagraph[#1]#2{\elsparagraph[#1]{#2}}%
  \def\els@bparagraph#1{\elsparagraph*{#1}}}
\makeatother

\journal{Preprint}

\begin{document}

\begin{frontmatter}

\title{MagpieBridge: Multi-topology-aware generative paths for integer-step exploration of interior permanent-magnet synchronous motor designs}

\author[ccs]{Leekyo Jeong}
\author[ccs]{Jinseong Han}
\author[hmc]{Dongwoo Kim}
\author[hmc]{Kijong Park}
\author[me,narnia]{Namwoo Kang\corref{cor1}}
\ead{nwkang@kaist.ac.kr}
\cortext[cor1]{Corresponding author.}
\address[ccs]{Cho Chun Shik Graduate School of Mobility, Korea Advanced Institute of Science and Technology (KAIST), Daejeon 34051, Republic of Korea}
\address[hmc]{Hyundai Motor Company, Hwaseong 18280, Republic of Korea}
\address[me]{Department of Mechanical Engineering, Korea Advanced Institute of Science and Technology (KAIST), Daejeon 34141, Republic of Korea}
\address[narnia]{Narnia Labs, Daejeon 34051, Republic of Korea}

\begin{abstract}
The number of magnet pieces per pole in an interior permanent-magnet synchronous motor (IPMSM) rotor is a discrete topological choice usually fixed up front in parametric optimization. Conditional generative models can represent multiple topologies in one latent space, yet surrogate-guided search still collapses onto a subset. Intermediate topologies often drop out between surviving Pareto fronts, and continuous interpolation rarely recovers them. We introduce MagpieBridge, built on Multi-topology-Aware Generative Paths for Integer-step Exploration (\Ours{}), an inference-time procedure that recovers missing topologies without retraining. Starting from two surviving Pareto parents, \Ours{} steps the discrete magnet-count code in integer steps and guides shape conditioning toward a shared target blending the parent midpoint with nearby reference designs. We evaluate reachability and fixed-budget low-loss candidate supply across token, latent, and pixel generators on two motor-design problems. \Ours{} achieves the missing count in 86--95\% of intermediate steps where straight-line interpolation rarely succeeds. On surrogate predictions, \Ours{} raises loss-tolerant supply over a code-only ladder, improves supply area over a pair-free ladder, and raises supply area when seeding count-locked search at equal budget. Electromagnetic finite-element checks show higher mean power for \Ours{}-seeded search at small budgets (with positive paired differences whose 95\% confidence intervals span zero) and comparable full-budget feasibility. Most torque-screened designs satisfy the torque, power, twelfth-order ripple, and radial-force limits individually, though only a minority pass all limits jointly. Thus, the surrogate supports coarse search and topology recovery, while finite-element verification provides the final check of electromagnetic requirements---particularly sixth-order ripple---and the parity-related stress shift.
\end{abstract}


\end{frontmatter}

\section{Introduction}
\label{sec:intro}

\subsection{Background and problem definition}
\label{sec:intro:bg}
Engineering design rarely finishes in one pass. Requirements and constraints shift across design, manufacturing, and operation, so a single optimum can quickly become unusable. Practical motor development therefore needs several near-optimal candidates and distinct structural alternatives rather than one point solution. In interior permanent-magnet synchronous motor (IPMSM) rotors, permanent-magnet (PM) topology---the number and layout of magnet pieces per pole---is a main source of this variety. Unlike dimensional sizing, changing topology changes the parameterization itself.

Optimization works against this variety. By favoring candidates with the highest predicted performance, search narrows onto a few regions of the design space~\citep{crepinsek2013exploration}. Conditional generative models can place several topologies inside one latent space, yet representation alone does not keep all of them on the final front; imbalanced training data and surrogate errors reinforce this collapse~\citep{trabucco2022design}.

This collapse occurs directly in generative IPMSM rotor design. Even when a generator is trained on multiple magnet counts---combining parametric, synthesized, and published shapes~\citep{shimizu2023automatic}---surrogate-guided search settles on only a subset of them. In our parent searches targeting three-piece (PM3) and five-piece (PM5) rotors, we pooled every evaluated design without a count filter to extract the non-dominated front. Four-magnet (\PMfour{}) rotors made up only 1.7\% of those 4{,}198 non-dominated designs, despite accounting for 39.8\% of the training corpus (Table~\ref{tab:n2_pm_share}). A separate search locked to the \PMfour{} count code serves as our control in Section~\ref{sec:pso}. Once an intermediate topology disappears, continuous interpolation between surviving fronts rarely passes through the missing count (Section~\ref{sec:claim1}). Recovering a dropped topology requires two things: it must be reachable from designs the optimizer already holds, and it must supply enough qualified candidates to compete.

\subsection{Research gap and motivation}
\label{sec:intro:gap}
Current workflows do not meet both requirements. Parametric optimization commits to one topology up front, so changing magnet count means rebuilding the CAD template. Generative models avoid fixed parameterization, but continuous interpolation in latent or image space often blurs material boundaries, breaks solver geometry, or skips intermediate counts. Prior generative motor-design methods let a generator or optimizer pick freely among topologies instead of steering surviving fronts toward a missing one. An inference-time procedure on pretrained generators is therefore needed to recover a dropped topology without retraining or re-parameterization.

\subsection{Contributions and organization}
\label{sec:intro:contrib}
We introduce MagpieBridge, a multi-topology generative design framework built on \Ours{} (Multi-topology-Aware Generative Paths for Integer-step Exploration) as its core inference-time exploration procedure, to recover missing intermediate rotor topologies without retraining. The main contributions of this study are:
\begin{itemize}
\item An end-to-end generative design and verification workflow for an 8-pole, 48-slot IPMSM combining multi-topology rotor generation, a coil-aware surrogate predicting power ($P$), torque ($T$), torque ripples ($r_6$, $r_{12}$), and radial force ($F_r$), multi-objective PSO, and finite-element checks (Sections~\ref{sec:problem}--\ref{sec:method:selection} and~\ref{sec:fea}).
\item \Ours{}, a training-free inference-time procedure on pretrained conditional generators that steps the discrete magnet-count code in integer increments from two surviving Pareto parents while steering shape conditioning toward a shared target blending their midpoint with nearby reference designs of the target topology (Section~\ref{sec:method}).
\item A unified reachability and fixed-budget supply evaluation across three conditional generator families (token, latent, and pixel) and two motor-design problems. The ladder realizes the intermediate count in 86--95\% of intermediate steps, raises surrogate-predicted loss-tolerant supply area over continuous interpolation and, by $+0.047$ (95\% confidence interval (CI) $[+0.035,+0.059]$), over a code-only ladder, and, when seeding count-locked PSO at equal total cost, raises that area by $+.018$ (95\% CI $[+.008,+.028]$) at 208 evaluations (Sections~\ref{sec:setup}, \ref{sec:claim1}--\ref{sec:pso}, and~\ref{sec:disc:implications}).
\item Electromagnetic finite-element checks, a magnet-orientation conversion audit, and a centrifugal-stress audit that separate surrogate screening from physical performance. The checks show higher mean finite-element power for \Ours{}-seeded search at small budgets, with positive common-seed paired differences whose 95\% CIs span zero, and comparable full-budget physical feasibility; they leave sixth-order torque ripple and a parity-driven shift of peak centrifugal stress to be checked at this verification stage (Section~\ref{sec:fea}).
\end{itemize}

Unless attributed to a finite-element solver, performance values are predictions from a surrogate trained solely on finite-element labels inside the 22k-design corpus (2{,}091 labeled corpus designs across PM2--PM5; Section~\ref{sec:problem:data} and Supplementary Section~\ref{app:surrogate}); geometric measures do not use the surrogate.

Section~\ref{sec:related} reviews related work, Section~\ref{sec:methodology} describes the methodology, Section~\ref{sec:results} presents the results, Section~\ref{sec:discussion} discusses implications and limitations, and Section~\ref{sec:conclusion} concludes.

\section{Related work}
\label{sec:related}

\subsection{Learning-based electrical machine design}
Deep learning surrogates are widely used to replace costly finite-element evaluations, predicting torque from magnetic-field distributions or current-dependent maps~\citep{aoyagi2022prediction} and accelerating IPM rotor topology optimization~\citep{sato2023fast}. Generative models have also been paired with topology and shape optimization in general structural design~\citep{oh2019deep}, \citep{kwon2025deepshape}.

\subsection{Generative design of IPMSM rotors}
Shimizu et al.\ combined a generative adversarial network, a convolutional surrogate, and NSGA-II~\citep{deb2002fast} to optimize IPMSM rotors across three topologies~\citep{shimizu2023automatic}, later replacing the surrogate with a vision transformer for efficiency optimization~\citep{shimizu2024automatic}. Recent work has extended this direction with VAE/WGAN-gp generators~\citep{yonekura2025generating}, requirement-driven generation without a preset topology~\citep{luo2026requirement}, and AutoML-assisted multi-objective search~\citep{luo2026topology}. Other studies pair multimodal parameter--topology optimization~\citep{sasaki2026parameter} or reinforcement-learning hybrids~\citep{sato2026data} with rotor synthesis. All of these methods let the generator or optimizer \emph{choose} a topology freely.

\subsection{Generative interpolation and model-based optimization}
Engineering generative-design benchmarks show that visual or statistical similarity does not guarantee physical validity~\citep{regenwetter2023beyond}. Diffusion models have been adapted for constrained synthesis and black-box optimization~\citep{giannone2023aligning,krishnamoorthy2023diffusion}. Because optimizing directly against a learned surrogate exploits prediction error~\citep{trabucco2022design,gao2022scaling}, we separate surrogate screening from finite-element verification. Like inference-time reward steering~\citep{tang2024inference}, our consensus target redirects sampling without retraining, but it uses a geometric conditioning vector built from surviving parents and corpus designs rather than a learned reward model.

Latent interpolation remains the standard way to blend two designs despite interpolation artifacts in diffusion models~\citep{zheng2024noisediffusion}, while latent-space Bayesian optimization searches learned manifolds directly~\citep{maus2022local,chu2024inversion}. Straight-line interpolation of latents and conditions serves as our baseline because it moves the discrete magnet-count code continuously rather than in integer steps.

In summary, prior motor-design work lets the model or optimizer choose a topology freely, while standard interpolation blends parents continuously. We address a different problem: given two Pareto-front rotors with different magnet counts, recovering qualified designs at a missing intermediate topology by stepping the discrete count code one integer at a time at inference, without retraining.

\section{Methodology}
\label{sec:methodology}

\subsection{Design problem and overall framework}
\label{sec:problem}
\paragraph{Rotor design and magnet-piece count.} A rotor design is represented as a three-material image (steel, air, permanent magnet) paired with coil parameters. We denote by PM$k$ a rotor with $k$ magnet pieces per pole, counted by a fixed connected-component counter that ignores components smaller than 1{,}227 pixels throughout all experiments.
Between PM3 and PM5 parents, the intermediate target is PM4. A design is \emph{fragment-free} if no sub-threshold magnet fragment remains. The geometric constraints, including the minimum-gap rule, are listed in Table~\ref{tab:constraints}.

\begin{table}[tbp]
\centering
\caption{Magnet counts among count-ungated non-dominated points pooled from surrogate-guided parent PSO logs over both design problems (90 runs in total: 15 seeds per problem and generator; 95\% seed-level bootstrap CIs).}
\label{tab:n2_pm_share}
\scriptsize
\setlength{\tabcolsep}{3pt}
\begin{tabular}{lrcccc}
\toprule
 & & \multicolumn{3}{c}{Share of non-dominated points (\%)} & Runs with at least \\
\cmidrule(lr){3-5}
Generator & Points & PM3 (\%) & PM4 (\%) [95\% CI] & PM5 (\%) & one PM4 point [95\% CI] \\
\midrule
Token  & 1{,}124 & 91.8 & 1.1 [0.6, 1.6] & 6.1 & 10/30 [16.7, 50.0] \\
Latent & 1{,}466 & 89.6 & 0.3 [0.1, 0.7] & 9.5 & 4/30 [3.3, 26.7] \\
Pixel  & 1{,}608 & 81.5 & 3.4 [1.5, 6.4] & 14.8 & 14/30 [30.0, 63.3] \\
\midrule
All generators & 4{,}198 & 87.1 & 1.7 [0.9, 2.8] & 10.6 & 28/90 [22.2, 41.1] \\
\midrule
\emph{Training corpus} & \emph{22{,}344} & \emph{39.1} & \emph{39.8} & \emph{12.4} & --- \\
\bottomrule
\end{tabular}

\par\smallskip\parbox{0.95\linewidth}{\footnotesize\linespread{1}\selectfont Note: 90 runs in total, 15 seeds per design problem and generator (30 per generator); each run comprises one PM3-targeted and one PM5-targeted search. For each run, all ripple-, fragment-, and requirement-qualified designs ($T\ge 300$~Nm, $P\ge 140$~kW) logged across the PM3- and PM5-targeted PSO runs (2{,}560 evaluations total) are pooled without a count gate to form the non-dominated front. Counts other than PM3, PM4 and PM5 account for the remaining 0.6\% of points. \PMfour{} points are few (71 in total), so their shares are imprecise.}
\end{table}

\paragraph{Two design problems.}
Both problems search the rotor--coil space $\mathcal{X}$ of the same motor class using a surrogate-assisted particle swarm optimizer (Section~\ref{sec:method:selection}), sharing one constraint set $\mathcal{C}$ (Table~\ref{tab:constraints}) while keeping efficiency $\eta$ for audit only:
\begin{equation}
\label{eq:design_problems}
\begin{aligned}
\text{\PT{}}:\quad & \max_{x \in \mathcal{X}}\;\bigl(P(x),\, T(x)\bigr) && \text{s.t.}\;\; x \in \mathcal{C}, \\
\text{\PTM{}}:\quad & \max_{x \in \mathcal{X}}\;\bigl(P(x),\, T(x),\, -M(x)\bigr) && \text{s.t.}\;\; x \in \mathcal{C},
\end{aligned}
\end{equation}
where $P$, $T$, and $M$ denote power, torque, and permanent-magnet area fraction (share of magnet pixels in the $512\times 512$ rotor image), respectively. Because the \PTM{} loss includes a magnet-amount term, absolute losses are not compared across the two problems.

\paragraph{Constraints.}
\label{sec:constraints}
The constraints of both design problems are collected in Table~\ref{tab:constraints}. A design $x$ belongs to $\mathcal{C}$ when every row holds,
\begin{equation}
\label{eq:constraint_set}
\mathcal{C}=\Bigl\{x\in\mathcal{X}:\; r_6\le 7.3\,\mathrm{Nm},\; r_{12}\le 4.9\,\mathrm{Nm},\; F_r\le 29.0\,\mathrm{N},\; g(x)=1\Bigr\},
\end{equation}
where $\mathcal{X}$ is the coil-bounded rotor--coil space (first row of the table) and $g(x)=1$ stands for the geometric rows (magnet count, fragments, minimum gap, and overlap with the reference parent). Torque $T$ and power $P$ are not constraints: they are the objectives of the two problems in Equation~\eqref{eq:design_problems}. Parents and FEA-checked designs are qualified if they lie in $\mathcal{C}$ with $T\ge 300$~Nm and $P\ge 140$~kW; children are judged on $\mathcal{C}$ with torque and power relative to their parent. The ripple and radial-force rows are evaluated on surrogate predictions; the geometric rows are measured on the rotor image without the surrogate. Operating points and definitions of $T$, $P$, $r_6$, $r_{12}$ and $F_r$ are given in Supplementary Section~\ref{app:qualify}.

\begin{table}[tbp]
\centering
\caption{Constraint set $\mathcal{C}$ shared by both design problems.}
\label{tab:constraints}
\scriptsize
\setlength{\tabcolsep}{3pt}
\begin{tabular}{@{}llll@{}}
\toprule
Type & Quantity & Limit & Definition and evaluation \\
\midrule
Design space & \parbox[t]{0.20\linewidth}{\raggedright coil height $h$, width $w$} & \parbox[t]{0.17\linewidth}{\raggedright $10$--$20$~mm, $2$--$5$~mm} & \parbox[t]{0.36\linewidth}{\raggedright bounds of $\mathcal{X}$ for the search and for the parent pool (main geometry in Table~\ref{tab:geom}, details in Supplementary Table~\ref{tab:geom_detail})} \\
Ripple & \parbox[t]{0.20\linewidth}{\raggedright $r_6$, $r_{12}$} & \parbox[t]{0.17\linewidth}{\raggedright $\le 7.3$, $\le 4.9$~Nm} & \parbox[t]{0.36\linewidth}{\raggedright 6th and 12th torque harmonics at 4000~rpm and 300~Nm; averaged over the judgment folds of the surrogate} \\
Radial force & \parbox[t]{0.20\linewidth}{\raggedright $F_r$} & \parbox[t]{0.17\linewidth}{\raggedright $\le 29.0$~N} & \parbox[t]{0.36\linewidth}{\raggedright 12th-order radial force at 8000~rpm; averaged over the judgment folds} \\
Magnet count & \parbox[t]{0.20\linewidth}{\raggedright measured pieces per pole} & \parbox[t]{0.17\linewidth}{\raggedright PM3 or PM5 (parents), PM4 (children)} & \parbox[t]{0.36\linewidth}{\raggedright fixed counter that ignores components below 1{,}227 pixels} \\
Fragments & \parbox[t]{0.20\linewidth}{\raggedright sub-threshold magnet pieces} & \parbox[t]{0.17\linewidth}{\raggedright none} & \parbox[t]{0.36\linewidth}{\raggedright the design is fragment-free} \\
Minimum gap & \parbox[t]{0.20\linewidth}{\raggedright axis gap (no magnet touching the symmetry axis)} & \parbox[t]{0.17\linewidth}{\raggedright $\ge 31$ pixels} & \parbox[t]{0.36\linewidth}{\raggedright rule of Section~\ref{sec:method:selection}} \\
Overlap & \parbox[t]{0.20\linewidth}{\raggedright IoU with the reference parent (children)} & \parbox[t]{0.17\linewidth}{\raggedright $\le 0.95$} & \parbox[t]{0.36\linewidth}{\raggedright magnet-mask overlap} \\
\bottomrule
\end{tabular}
\end{table}

\begin{table}[tbp]
\centering
\caption{Main machine geometry, search range, and drive limits.}
\label{tab:geom}
\scriptsize
\setlength{\tabcolsep}{3pt}
\renewcommand{\arraystretch}{0.95}
\begin{tabular}{@{}lllll@{}}
\toprule
Item & Symbol & Value / range & Unit & Note \\
\midrule
\multicolumn{5}{@{}l}{\emph{(a) Coil (searched)}} \\
Coil height & $h$ & \parbox[t]{0.27\linewidth}{\raggedright $10$--$20$} & mm & \parbox[t]{0.20\linewidth}{\raggedright PSO box and parent pool} \\
Coil width & $w$ & \parbox[t]{0.27\linewidth}{\raggedright $2$--$5$} & mm & \parbox[t]{0.20\linewidth}{\raggedright PSO box and parent pool} \\
Conductors per coil side & -- & \parbox[t]{0.27\linewidth}{\raggedright 8} & -- & \parbox[t]{0.20\linewidth}{\raggedright fixed} \\
Parallel paths per phase & -- & \parbox[t]{0.27\linewidth}{\raggedright 2} & -- & \parbox[t]{0.20\linewidth}{\raggedright fixed; three phases} \\
\multicolumn{5}{@{}l}{\emph{(b) Rotor}} \\
Outer diameter & -- & \parbox[t]{0.27\linewidth}{\raggedright 132} & mm &  \\
Shaft bore & -- & \parbox[t]{0.27\linewidth}{\raggedright 50} & mm &  \\
Magnet pieces per pole & $k$ & \parbox[t]{0.27\linewidth}{\raggedright 2--5 (3 and 5 as parents, 4 as children)} & -- & \parbox[t]{0.20\linewidth}{\raggedright corpus: PM2--PM5} \\
\multicolumn{5}{@{}l}{\emph{(c) Stator and air gap}} \\
Outer diameter & -- & \parbox[t]{0.27\linewidth}{\raggedright 200} & mm &  \\
Inner diameter & -- & \parbox[t]{0.27\linewidth}{\raggedright 133.6} & mm & \parbox[t]{0.20\linewidth}{\raggedright $=132+2\times0.8$} \\
Air gap & -- & \parbox[t]{0.27\linewidth}{\raggedright 0.8} & mm &  \\
Slots / poles & -- & \parbox[t]{0.27\linewidth}{\raggedright 48 / 8} & -- & \parbox[t]{0.20\linewidth}{\raggedright 6 slots per pole} \\
Stack length & -- & \parbox[t]{0.27\linewidth}{\raggedright 153} & mm & \parbox[t]{0.20\linewidth}{\raggedright rotor and stator} \\
\multicolumn{5}{@{}l}{\emph{(d) Drive limits and operating points}} \\
DC-link voltage & $V_{dc}$ & \parbox[t]{0.27\linewidth}{\raggedright 650} & V & \parbox[t]{0.20\linewidth}{\raggedright phase-voltage peak limit 394~V} \\
Current limit & $I_{pk}$ & \parbox[t]{0.27\linewidth}{\raggedright 346.5 (245 rms)} & A & \parbox[t]{0.20\linewidth}{\raggedright peak} \\
Torque limit & -- & \parbox[t]{0.27\linewidth}{\raggedright 300} & Nm &  \\
Power limit & -- & \parbox[t]{0.27\linewidth}{\raggedright 140 (4{,}455--9{,}000 rpm), 122.5 (14{,}600 rpm)} & kW &  \\
\bottomrule
\end{tabular}

\par\smallskip\parbox{0.95\linewidth}{\footnotesize\linespread{1}\selectfont Note: only coil dimensions and the rotor interior vary across designs; all other values are fixed. Slot and shoe dimensions, evaluation speeds, materials, and image representation appear in Supplementary Table~\ref{tab:geom_detail}.}
\end{table}

\begin{figure}[!t]
\centering
\vspace*{-3.4cm}
\makebox[\textwidth][c]{\includegraphics[width=1.0\linewidth]{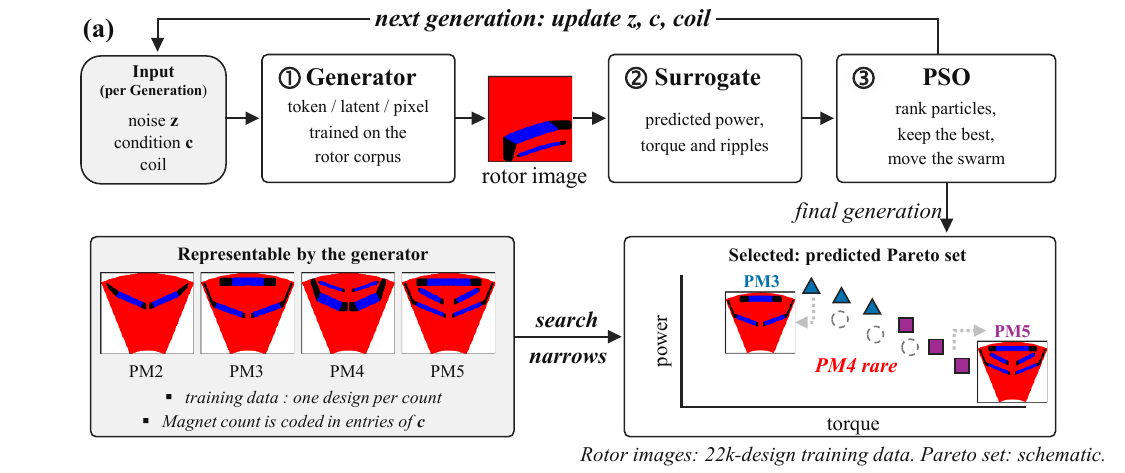}}\\[1pt]
\makebox[\textwidth][c]{\includegraphics[width=1.0\linewidth]{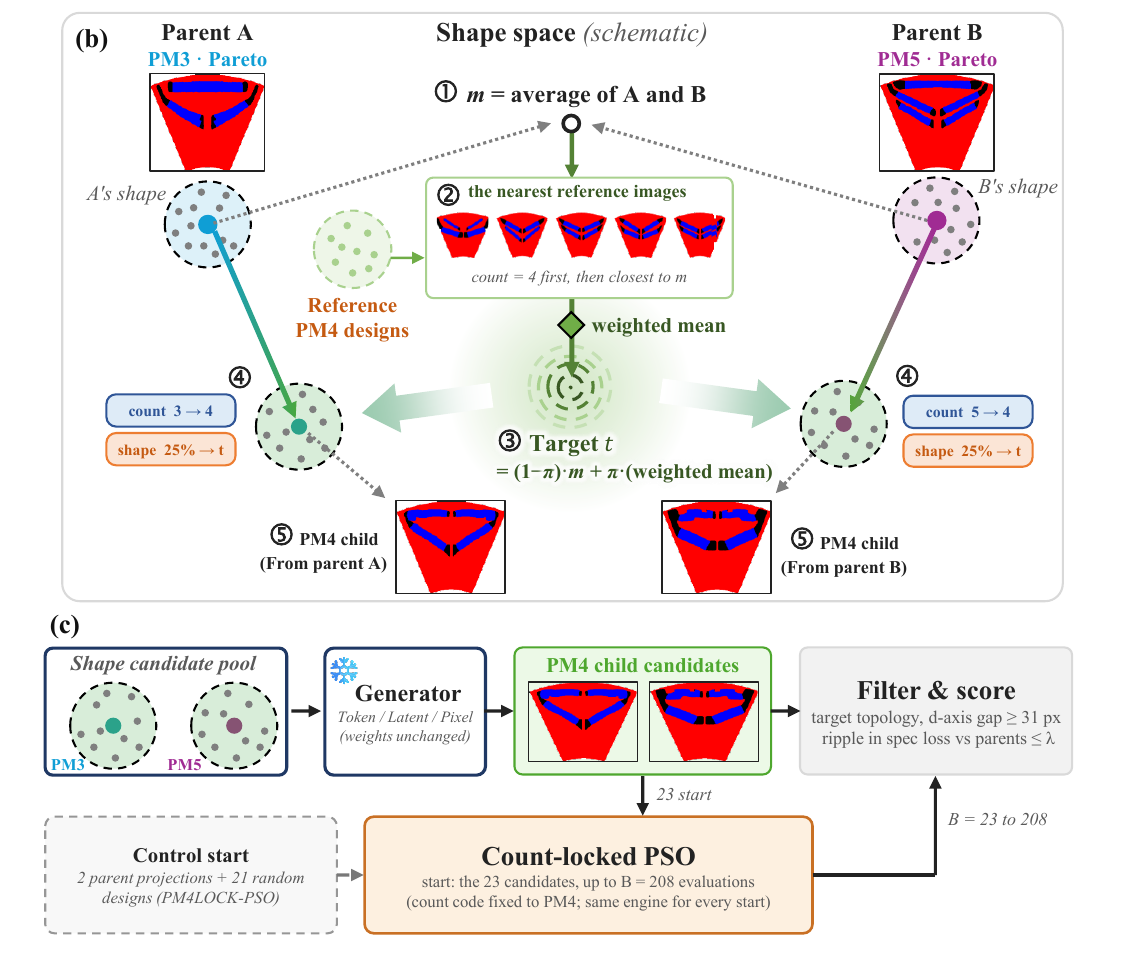}}
\vspace{-8pt}
{\small\linespread{1.00}\selectfont
\caption{Overview of MagpieBridge and \Ours{}. (a)~Surrogate-guided search leaves a gap at \PMfour{}. (b)~Shared target $t=(1-\pi)m+\pi\,(\text{weighted mean})$ and first integer-ladder step (count set to target, shape shifted 25\% toward $t$). (c)~Generator sampling (23 initial candidates) and optional count-locked PSO (up to $B=208$ total surrogate evaluations, including the initial pool).}
\label{fig:overview}}
\end{figure}

\paragraph{The missing \PMfour{} topology.} We ran the parent PSO of Section~\ref{sec:method:selection} with the surrogate in 90 runs in total (15 seeds per problem and generator; 2{,}560 evaluations per run across the PM3- and PM5-targeted searches). Even when all logged evaluations are pooled without a magnet-count gate to extract the non-dominated front, \PMfour{} rotors remain rare (Table~\ref{tab:n2_pm_share}; 2.7\% under a split-union definition in Supplementary Table~\ref{tab:n2_pm_share_alt}). Because parent searches enforce a PM3 or PM5 count gate on archive leadership, Table~\ref{tab:n2_pm_share} reflects front survival rather than visitation frequency. Indeed, \PMfour{} designs are visited frequently (13.1\% of all evaluations and 3.7\% of qualified ones; 88 of 90 runs evaluate at least one qualified \PMfour{} design), yet they retain only 71 front points across 28/90 runs (under 4\% per generator), leaving a wide gap between the PM3 and PM5 fronts.

\paragraph{Framework overview.} Figure~\ref{fig:overview} outlines the framework. Surrogate-guided search forms Pareto fronts on surviving topologies (PM3 and PM5) while leaving an intermediate gap at \PMfour{}~(a). Given two surviving parents A and B, \Ours{} builds a shared shape target by blending their midpoint with nearby reference designs of the target topology~(b). Each end jumps its count code to the target value in one integer step while shifting its shape 25\% toward that target, invoking a pretrained conditional generator to feed screening, optional count-locked PSO (up to $B=208$ evaluations), and physical verification~(c). Sections~\ref{sec:problem:data} and~\ref{sec:problem:gen} detail the dataset, surrogate, and generators.

\subsection{Design dataset, surrogate modeling, and engineering evaluation}
\label{sec:problem:data}
\label{sec:problem:surrogate}
\paragraph{Design data and representation.} Each rotor is encoded as a $512\times512$ three-color RGB image of half a pole (Supplementary Section~\ref{app:defs}), assigning every pixel to magnet, air cavity, or steel. The generators are trained on 22{,}344 rotor images spanning rotor families with two to five magnet pieces per pole (Supplementary Table~\ref{tab:corpus}; the corpus \PMfour{} designs are synthesized shapes, not built machines). The reference bank of Section~\ref{sec:method} holds 100 further synthesized \PMfour{} designs excluded from generator training and used solely for inference-time shape conditioning. By origin, 4{,}810 images (21.5\%) come from our AEDT parametric PM3 family, 6{,}734 (30.1\%) derive from published shapes~\citep{shimizu2023automatic}, and 10{,}800 (48.3\%) are synthesized shapes. Finite-element labels exist for a subset of corpus designs only.

\paragraph{Surrogate ensemble.} Electromagnetic outputs are predicted by a five-fold cross-validation ensemble of DenseNet-161 regressors~\citep{huang2017densely} taking a five-channel $512\times512$ input---the three-color RGB rotor image stacked with two spatially uniform normalized coil-height and coil-width channels---to predict 16 electromagnetic outputs, of which five (torque $T$, power $P$, torque ripples $r_6$ and $r_{12}$, and radial force $F_r$) enter optimization and evaluation (full target list in Supplementary Section~\ref{app:surrogate}). Training uses strictly finite-element labels from inside the corpus: 2{,}091 of the 22{,}344 designs (torque and power 2{,}091, $r_6$ and $r_{12}$ 1{,}336, $F_r$ 953, after excluding 36 \PMfour{} entries failing the magnetization-orientation quality check), with an additional targeted holdout set of 97 high-torque \PMfour{} designs excluded from all folds; no finite-element result of a generated design enters training. The labeled designs are not a uniform sample of the corpus: part of the \PMfour{} labels were chosen for high predicted torque and solved with the 97 full-load points plus direct loss solves (Supplementary Section~\ref{app:surrogate}). Out of fold across a standard set of 1{,}408 labeled designs, $T$ and $P$ both reach $R^2=0.96$, whereas $r_6$, $r_{12}$, and $F_r$ are harder ($R^2=0.91$, $0.86$, and $0.79$; Table~\ref{tab:surrogate_accuracy}). Pooled metrics hide strong topology dependence: PM3 reaches $R^2=0.979$ for $T$ and $0.943$ for $r_6$, while \PMfour{} and PM5 ripple and radial-force scores drop to $0.11$--$0.61$. On FEA checks of generated \PMfour{} search designs (Supplementary Table~\ref{tab:surrogate_accuracy_indep}), $r_6$ gives negative $R^2$, confirming that ripple compliance must be checked by FEA.

\begin{figure}[!htbp]
\centering
\includegraphics[width=\linewidth]{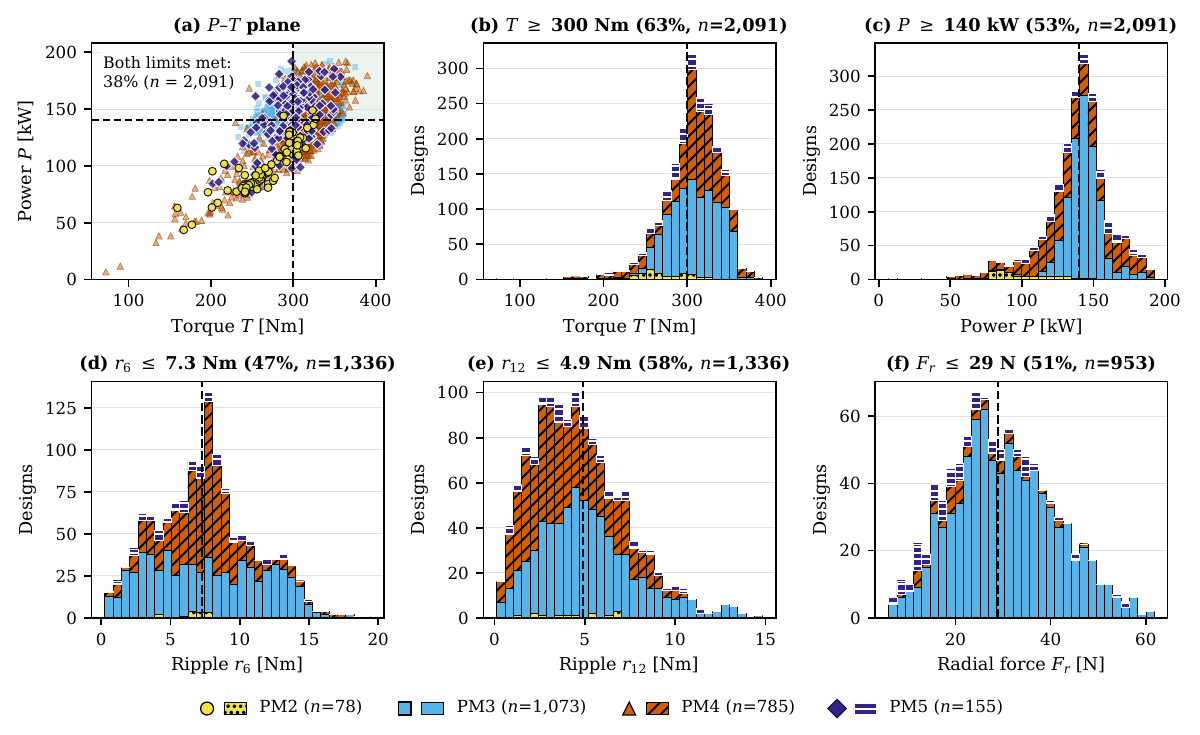}
\caption{Distribution of the 2{,}091 finite-element corpus labels across PM2--PM5: (a)~maximum power versus torque by magnet count; (b)--(f)~stacked histograms of torque, power, $r_6$, $r_{12}$, and $F_r$.}
\label{fig:labeldist}
\end{figure}

Figure~\ref{fig:labeldist} plots the 2{,}091 corpus labels (PM2: 78, PM3: 1{,}073, PM4: 785, PM5: 155). Torque and power cover all 2{,}091 designs, whereas $r_6$/$r_{12}$ cover 1{,}336 and $F_r$ covers 953 (PM2: 13/0, PM3: 670/823, PM4: 579/56, PM5: 74/74). Dashed lines mark the qualification limits of Supplementary Table~\ref{tab:qualify_spec}. To separate candidate selection from scoring, selection uses folds 0--2 and judgment uses folds 3--4 (Section~\ref{sec:setup}); physical reliability on generated \PMfour{} rotors is tested directly in Section~\ref{sec:fea}.

\begin{table}[!htbp]
\centering
\renewcommand{\baselinestretch}{1}\scriptsize
\setlength{\tabcolsep}{6pt}
\renewcommand{\arraystretch}{0.9}
\caption{Out-of-fold surrogate accuracy by magnet count (PM2--PM5) on a standard set of 1{,}408 labeled corpus designs.}
\label{tab:surrogate_accuracy}
\begin{tabular}{llrrrrr}
\toprule
Phase & Metric & $T$ (Nm) & $P$ (kW) & $r_6$ (Nm) & $r_{12}$ (Nm) & $F_r$ (N) \\
\midrule
PM2 & $n$ & 46 & 46 & 5 & 5 & 0 \\
 & MAE & 9.68 & 5.16 & n/a & n/a & n/a \\
 & RMSE & 16.17 & 7.62 & n/a & n/a & n/a \\
 & $R^2$ & 0.773 & 0.831 & n/a & n/a & n/a \\
\addlinespace[2pt]
PM3 & $n$ & 1073 & 1073 & 670 & 670 & 823 \\
 & MAE & 2.57 & 1.40 & 0.68 & 0.48 & 2.43 \\
 & RMSE & 3.99 & 2.37 & 0.98 & 0.72 & 3.93 \\
 & $R^2$ & 0.979 & 0.960 & 0.943 & 0.928 & 0.863 \\
\addlinespace[2pt]
PM4 & $n$ & 156 & 156 & 50 & 50 & 45 \\
 & MAE & 9.75 & 6.63 & 1.51 & 1.22 & 6.80 \\
 & RMSE & 14.20 & 9.17 & 2.16 & 1.51 & 8.07 \\
 & $R^2$ & 0.915 & 0.927 & 0.609 & 0.554 & 0.111 \\
\addlinespace[2pt]
PM5 & $n$ & 133 & 133 & 65 & 65 & 74 \\
 & MAE & 7.12 & 4.72 & 1.56 & 1.75 & 7.10 \\
 & RMSE & 8.89 & 5.98 & 2.03 & 2.27 & 10.28 \\
 & $R^2$ & 0.915 & 0.935 & 0.606 & 0.399 & 0.211 \\
\addlinespace[2pt]
All & $n$ & 1408 & 1408 & 790 & 790 & 942 \\
 & MAE & 4.03 & 2.41 & 0.80 & 0.64 & 3.01 \\
 & RMSE & 7.10 & 4.34 & 1.20 & 1.01 & 4.99 \\
 & $R^2$ & 0.957 & 0.955 & 0.909 & 0.862 & 0.789 \\
\bottomrule
\end{tabular}

\par\smallskip\parbox{0.95\linewidth}{\footnotesize\linespread{1}\selectfont Note: each design is predicted by the fold model excluding it; the remaining 683 training-only labels are excluded. $n$: labeled designs (fewer carry ripple or radial-force labels); n/a: $n<10$.}
\end{table}

\paragraph{Qualification.} Both design problems of Section~\ref{sec:problem} share the constraint set of Table~\ref{tab:constraints}; a parent or FEA-checked design qualifies when it satisfies all rows plus $T\ge 300$~Nm and $P\ge 140$~kW. Without FEA, all five electromagnetic outputs ($T$, $P$, $r_6$, $r_{12}$, $F_r$) are surrogate predictions averaged over the judgment folds ($\mathcal{F}_{\mathrm{jud}}=\{3,4\}$); operating points and specifications appear in Supplementary Section~\ref{app:qualify}.

\paragraph{Finite-element verification and structural check.} Electromagnetic verification uses two 2-D transient FEA protocols on one pole: an initial 577-point full efficiency-map sweep ($\approx 6.5$~h/design on 64 cores) for error diagnostics, and a faster 107-point requirement protocol (50--60~min/design on 64 cores) for the balanced verification set (Section~\ref{sec:fea}; Supplementary Table~\ref{tab:qualify_spec}). The 107-point protocol runs 97 full-load points at 100~rpm (one no-load point plus an $8\times 12$ current-amplitude and angle grid for $T$, $r_6$, and $r_{12}$) and 10 direct-loss and radial-force points at specification speeds (iron loss, $P$ at 9000~rpm, and $F_r$ at 8000~rpm). To skip full solves on weak rotors, the 97 full-load points run in two stages: an initial \emph{25-point screening gate} requires a torque-spline upper bound $\ge 300$~Nm before solving the remaining 72 points. Because $r_6$/$r_{12}$ are defined at 4000~rpm, 300~Nm and $F_r$ at 8000~rpm, 140~kW, those quantities are undefined if a rotor misses the required torque or power point. All solves use nonlinear core steel, two-step skew, and losses averaged over 1.5 electrical periods; shortening the window to two-thirds of a period underestimated 4000~rpm iron loss by $\approx 21\%$ and overestimated torque by 0.21~Nm. Before solving, each generated image is converted to solver geometry and checked for magnetization orientation (Supplementary Section~\ref{app:fea}). For structural checks, a centrifugal stress index is computed at 14{,}600~rpm using two independent solvers. A design is accepted only when both solvers agree within 5\% in stress and 2~mm in hot-spot location; because absolute stress depends on contact modeling, relative changes along one consistent path are primary (Supplementary Section~\ref{app:stress}). Generated-design FEA labels are used solely for verification (Section~\ref{sec:fea}) and never enter training.

\paragraph{Three levels of evaluation.} The surrogate screens and ranks candidates and supplies the performance values of the supply measures; finite-element analysis is run on a limited number of designs and is the only basis for physical performance statements. Three levels are therefore kept apart throughout: (i)~\emph{geometric recovery} of the intermediate count, measured without the surrogate; (ii)~\emph{surrogate qualification}; and (iii)~\emph{physical validity} under finite-element analysis. Section~\ref{sec:setup} formalizes these three evaluation levels, and the magnetization audit and physical findings are reported in Section~\ref{sec:fea}.

\subsection{Generative models for IPMSM rotor design}
\label{sec:problem:gen}
The generators learn the rotor-image distribution from the corpus and return topologies that parametric templates cannot express. Table~\ref{tab:gen_summary} summarizes the three conditional generator families tested under a shared diffusion-transformer backbone~\citep{peebles2023scalable} (upper block of the table), identical seven-entry condition vector, and unguided training; full settings appear in Supplementary Tables~\ref{tab:gen_settings} and~\ref{tab:tok_settings}. At search time, each generator is sampled deterministically from a stored start latent with four function evaluations (NFE~4).
The seven-entry condition vector (entries listed in Table~\ref{tab:cond_entries}) encodes three magnet-count entries (entries 1, 4, 5: $d$-axis magnet ratio, normalized connected-region count, and $(\text{pieces}-2)/3$), three shape entries (entries 0, 2, 6: magnet area, dispersion, and angular spread), and a magnet-shortening level (entry 3, in $[0,1]$). Because sampling setups and compute costs differ across families, each generator is reported separately without cross-generator ranking.

\begin{table}[!t]
\centering
\caption{Shared DiT backbone (upper block) and the three conditional generative model families (lower block).}
\label{tab:gen_summary}
\scriptsize
\setlength{\tabcolsep}{3pt}
\begin{tabular}{@{}ll@{}}
\toprule
\multicolumn{2}{@{}l}{\emph{DiT backbone, common to the three families}} \\
\midrule
\parbox[t]{0.30\linewidth}{\raggedright Blocks / width / attention heads} & 12 / 768 / 12 \\
\parbox[t]{0.30\linewidth}{\raggedright Tokens per sample} & 256 \\
\parbox[t]{0.30\linewidth}{\raggedright Condition input} & \parbox[t]{0.58\linewidth}{seven-entry condition vector $\rightarrow$ Fourier features $\rightarrow$ MLP $\rightarrow$ adaptive layer normalization} \\
\parbox[t]{0.30\linewidth}{\raggedright Training} & \parbox[t]{0.58\linewidth}{AdamW~\citep{loshchilov2019decoupled}, learning rate $5\times10^{-5}$, batch size 256, 600 epochs, EMA 0.9999, dropout 0.1, no guidance} \\
\parbox[t]{0.30\linewidth}{\raggedright Sampling} & \parbox[t]{0.58\linewidth}{deterministic: Heun~\citep{karras2022elucidating} for Token, DDIM~\citep{song2021denoising} for Latent/Pixel; from a stored start latent, NFE~4} \\
\bottomrule
\end{tabular}

\vspace{4pt}
\begin{tabular}{@{}llllll@{}}
\toprule
\parbox[t]{0.08\linewidth}{\raggedright Family} & \parbox[t]{0.16\linewidth}{\raggedright Representation} & \parbox[t]{0.20\linewidth}{\raggedright Formulation (references)} & \parbox[t]{0.06\linewidth}{\raggedright Patch size} & \parbox[t]{0.11\linewidth}{\raggedright Parameters} & \parbox[t]{0.26\linewidth}{\raggedright Network output} \\
\midrule
\parbox[t]{0.08\linewidth}{\raggedright Token} & \parbox[t]{0.16\linewidth}{\raggedright $32\times32$ grid of codebook indices} & \parbox[t]{0.20\linewidth}{\raggedright discrete variational flow matching~\citep{vandenoord2017neural,lipman2023flow,eijkelboom2024variational,matisan2026purrception}} & \parbox[t]{0.06\linewidth}{\raggedright 2} & \parbox[t]{0.11\linewidth}{\raggedright 134.3~M} & \parbox[t]{0.26\linewidth}{\raggedright categorical distribution over the 256 codebook entries at each position (cross-entropy)} \\
\parbox[t]{0.08\linewidth}{\raggedright Latent} & \parbox[t]{0.16\linewidth}{\raggedright $4\times32\times32$ KL-AE latent} & \parbox[t]{0.20\linewidth}{\raggedright latent diffusion, cosine schedule~\citep{rombach2022high,ho2020denoising,nichol2021improved,song2021denoising}} & \parbox[t]{0.06\linewidth}{\raggedright 2} & \parbox[t]{0.11\linewidth}{\raggedright 133.2~M} & \parbox[t]{0.26\linewidth}{\raggedright predicted noise ($\varepsilon$-prediction)} \\
\parbox[t]{0.08\linewidth}{\raggedright Pixel} & \parbox[t]{0.16\linewidth}{\raggedright $512\times512\times3$ rotor image} & \parbox[t]{0.20\linewidth}{\raggedright pixel-space diffusion, deterministic~\citep{ho2020denoising,song2021denoising,peebles2023scalable}} & \parbox[t]{0.06\linewidth}{\raggedright 32} & \parbox[t]{0.11\linewidth}{\raggedright 137.9~M} & \parbox[t]{0.26\linewidth}{\raggedright predicted clean image ($x_0$-prediction)} \\
\bottomrule
\end{tabular}
\par\smallskip
\parbox{\linewidth}{\linespread{1}\selectfont\scriptsize Full settings: Supplementary Table~\ref{tab:gen_settings}.}
\end{table}

\begin{table}[tbp]
\centering
\caption{Seven entries $s_0,\dots,s_6$ of the DiT condition vector (all in $[0,1]$).}
\label{tab:cond_entries}
\scriptsize
\setlength{\tabcolsep}{3pt}
\begin{tabular}{@{}cllll@{}}
\toprule
\# & Symbol & Quantity & Meaning and role & Range or normalization \\
\midrule
0 & $s_0$ & \parbox[t]{0.17\linewidth}{\raggedright Magnet area} & \parbox[t]{0.40\linewidth}{\raggedright Share of the rotor image occupied by magnet material; sets how much magnet the design uses.} & \parbox[t]{0.22\linewidth}{\raggedright min--max scaled to $[0,1]$ over the corpus} \\
1 & $s_1$ & \parbox[t]{0.17\linewidth}{\raggedright $d$-axis magnet ratio} & \parbox[t]{0.40\linewidth}{\raggedright Share of the magnet pixels that lie in the $d$-axis region (count-code entry); it is zero when no magnet sits on the $d$ axis.} & \parbox[t]{0.22\linewidth}{\raggedright fraction, $[0,1]$} \\
2 & $s_2$ & \parbox[t]{0.17\linewidth}{\raggedright Magnet dispersion} & \parbox[t]{0.40\linewidth}{\raggedright Spatial spread of the magnet pixels (sum of the standard deviations of their row and column positions, divided by the image size); separates compact from spread-out layouts.} & \parbox[t]{0.22\linewidth}{\raggedright min--max scaled to $[0,1]$ over the corpus} \\
3 & $s_3$ & \parbox[t]{0.17\linewidth}{\raggedright Short-magnet level} & \parbox[t]{0.40\linewidth}{\raggedright How far the lower magnet of the design was shortened during data augmentation; the ladder keeps the parent's value.} & \parbox[t]{0.22\linewidth}{\raggedright $\{0,0.25,0.5,0.75,1\}$} \\
4 & $s_4$ & \parbox[t]{0.17\linewidth}{\raggedright Connected-region count} & \parbox[t]{0.40\linewidth}{\raggedright Number of connected magnet regions (at least 20 pixels each), normalized (count-code entry).} & \parbox[t]{0.22\linewidth}{\raggedright $(n-1)/4$, clipped to $[0,1]$} \\
5 & $s_5$ & \parbox[t]{0.17\linewidth}{\raggedright Magnet-count code} & \parbox[t]{0.40\linewidth}{\raggedright Number of magnet pieces per pole, normalized; the entry the ladder sets to the PM4 value (count-code entry).} & \parbox[t]{0.22\linewidth}{\raggedright $(\text{pieces}-2)/3$: PM2 0, PM3 1/3, PM4 2/3, PM5 1} \\
6 & $s_6$ & \parbox[t]{0.17\linewidth}{\raggedright Angular spread} & \parbox[t]{0.40\linewidth}{\raggedright Standard deviation of the polar angle of the magnet pixels about the rotor center; describes how widely the magnets span the pole.} & \parbox[t]{0.22\linewidth}{\raggedright angle divided by $\pi$, $[0,1]$} \\
\bottomrule
\end{tabular}
\end{table}

\paragraph{Why generators alone are not enough.} A pretrained generator maps a start latent and condition vector to one rotor image; nothing inside it steps the discrete magnet-count code one integer at a time, coordinates a shared target between two parents, or preserves intermediate counts along a path. Straight-line interpolation moves the count-code entries continuously and rarely lands on the missing target topology (Section~\ref{sec:claim1}, Table~\ref{tab:chain}). Integer-step exploration across topologies therefore requires an inference-time procedure built on top of the generators.

\subsection{\Ours{}: consensus-guided integer-step design exploration}
\label{sec:method}
\Ours{} requires no retraining: it is an inference-time procedure that chooses the condition vector and start latent fed to each call of a pretrained generator (Section~\ref{sec:problem:gen}). It updates only the three continuous shape entries, locks the discrete count-code entries to the target topology (\PMfour{} in our PM3--PM5 study), and holds each parent's shortening level fixed, whereas straight-line baselines interpolate all seven entries.

\subsubsection{Integer-step ladder}
Let $c(\cdot)$ denote the magnet-count entries of a condition vector, $u(\cdot)$ its three continuous shape entries, and $m=\tfrac{1}{2}(u(s^{(A)})+u(s^{(B)}))$ the parent shape midpoint. Let $b_k \in \mathcal{B}_k$ denote a reference bank of target topology $k$ (100 synthesized \PMfour{} rotors excluded from generator training and used exclusively for inference-time shape conditioning). Starting from parent $p$ with stored latent $z_T^{(p)}$ and condition $s^{(p)}$, the first integer step sets $c(\cdot)$ directly to the target count, reuses $z_T^{(p)}$ instead of fresh noise, and moves $u(\cdot)$ a fraction $\beta=0.25$ toward a shape target $t$. Setting $c(\cdot)$ directly enforces an integer-step topology transition, whereas shifting $u(\cdot)$ only partially retains parent-specific geometry while steering toward the shared target. All subsequent refinement rounds keep $c(\cdot)$ locked.

After this jump, each end runs six local-search rounds of 4, 4, 4, 4, 4, and 2 candidates (23 candidates per end), guided by the surrogate selection folds ($\mathcal{F}_{\mathrm{sel}}=\{0,1,2\}$). Around the incumbent fragment-free target-count child $(z^\star, s^\star)$, each round applies four perturbation operators: one pulls shape a fraction $\eta=0.15$ toward $t$ with half-size shape noise, and three add shape noise, latent noise, or both. Noise scales decay across rounds 1--3 as $\sigma_c=(0.06, 0.03, 0.015)$ and $\sigma_z=(0.03, 0.015, 0.008)$, then remain at the round-3 level for rounds 4--6 (Supplementary Section~\ref{app:ladder_steps}). Each eligible candidate is scored by $J(x,p)$, the minimum scaled margin across power, torque, ripple limits (plus magnet area fraction $M$ for \PTM{}) relative to parent $p$ at its coil, where $1$ means no loss and $0$ marks the tolerance boundary of $S$ (Section~\ref{sec:method:selection}). Whenever a higher $J$ appears, it replaces the incumbent.

\paragraph{Candidate-pool slicing and multi-step chains.} Generating 23 candidates from each end uses up to 46 end-level evaluations per pair (the preparation ceiling counted in equal-cost PSO, Section~\ref{sec:pso}). For fixed-budget comparisons against 23-candidate straight-line interpolation (Section~\ref{sec:claim2}), the pair pool slices the first 12 candidates of end~A and the first 11 of end~B ($\mathcal{P}_{23}=\mathcal{P}_A[1{:}12]\cup\mathcal{P}_B[1{:}11]$), fixing total budget at 23 without post-hoc selection on judgment folds. Each pass runs twice with independent noise streams, and seed scores average the two runs. To evaluate full transition chains across $\Delta\text{PM}=2$ ($\text{PM3}\to\text{PM4}\to\text{PM5}$) or $\Delta\text{PM}=3$ ($\text{PM2}\to\text{PM3}\to\text{PM4}\to\text{PM5}$) in Section~\ref{sec:claim1}, integer steps are chained sequentially: the first step uses the consensus target and later steps target the nearest bank design of the next count (Supplementary Section~\ref{app:defs}). If no fragment-free candidate reaches the planned count at a step, the chain falls back to that step's initial jump child (\emph{ladder fallback}).

\subsubsection{Consensus target and ablation arms}
\label{sec:method:consensus}
Members of the ladder family differ only in the shape target $t$. Let $\mathrm{proj}(m)$ be the inverse-distance-weighted mean of the shape entries of the five bank designs nearest to $m$ (unnormalized Euclidean distance in the three shape entries, weights proportional to $1/d$). Both ends share
\begin{equation}
 t_\pi \;=\; (1-\pi)\,m \;+\; \pi\,\mathrm{proj}(m),\qquad c(t_\pi)=c_{\mathrm{PM4}},
 \label{eq:target}
\end{equation}
applied to the shape entries (where $c_{\mathrm{PM4}}$ denotes the target-topology count code). The weight $\pi$ composes the target; $\beta=0.25$ is only the fraction of the first jump toward it.
Throughout the paper, \Ours{} denotes this pair-informed ladder at default weight $\pi=0.50$ (contrasts C1 and C2 in Section~\ref{sec:setup}). The weight $\pi=0.50$ was selected during method development and held fixed for all main evaluations without further tuning; Supplementary Section~\ref{app:bankpull} details sensitivity to $\pi$. Alongside \Ours{}, we evaluate five reference variants:
\begin{itemize}
\item \textbf{\OursZero{}}: zero bank pull, targeting the parent midpoint $m$ alone.
\item \textbf{Pair-free ladder (LAD)}: ignores the partner; each end targets the bank design nearest its own parent.
\item \textbf{Code-only ladder (PM4LOCK-L)}: switches only the count code to the target topology, holding each parent's shape entries fixed.
\item \textbf{Straight-line interpolation}: linear or spherical~\citep{shoemake1985animating} interpolation of the latent and all seven condition entries without fixing the count code ($\alpha=j/24$, $j=1\dots 23$).
\item \textbf{Wasserstein crossover}: Wasserstein transport in image space~\citep{kii2026wasserstein} followed by inversion and regeneration (token generator only).
\end{itemize}
Here \OursZero{} removes the bank pull, LAD steers each parent independently toward its own single nearest reference-bank design, and PM4LOCK-L switches only the count code with no shape steering. Algorithm~\ref{alg:magpie} summarizes the inference loop for one parent pair.

\begin{algorithm}[!htbp]
\linespread{1.24}\selectfont
\caption{\Ours{} for one parent pair ($\Delta\text{PM}=2$ recovery to \PMfour{}; multi-step chains repeat Stage~2 sequentially).}
\label{alg:magpie}
\small
\renewcommand{\algorithmicrequire}{\textbf{Input:}}
\renewcommand{\algorithmicensure}{\textbf{Output:}}
\begin{algorithmic}[1]
\Require Parents $A$ (PM3), $B$ (PM5) with $(z_T^{(A)}, s^{(A)})$, $(z_T^{(B)}, s^{(B)})$; \PMfour{} bank $\mathcal{B}_4$; weights $\pi=0.50$, $\beta=0.25$; round sizes $(m_1,\dots,m_6)=(4,4,4,4,4,2)$; pair-pool shares $(n_A, n_B)=(12,11)$
\Ensure Fixed-budget pair pool $\mathcal{P}_{23}$ scored by parent-relative loss $S(x,p)$
\Statex \vspace{4pt}\noindent\textbf{Stage 1: Shared consensus target}
\State $m \gets \tfrac{1}{2}\big(u(s^{(A)}) + u(s^{(B)})\big)$ \Comment{shape midpoint}
\State $\mathrm{proj}(m) \gets \sum_{k \in \mathcal{N}_5} w_k\, u(b_k), \;\; w_k = \dfrac{\|u(b_k)-m\|_2^{-1}}{\sum_{j\in\mathcal{N}_5}\|u(b_j)-m\|_2^{-1}}$ \Comment{5-NN in $\mathcal{B}_4$}
\State $t_\pi \gets (1 - \pi)\,m + \pi\,\mathrm{proj}(m)$ \Comment{Eq.~\eqref{eq:target}}
\Statex \vspace{4pt}\noindent\textbf{Stage 2: Bidirectional integer-step ladder}
\For{each parent $p \in \{A, B\}$}
  \State $c(s) \gets c_{\mathrm{PM4}}, \quad u(s) \gets u(s^{(p)}) + \beta\big(t_\pi - u(s^{(p)})\big)$ \Comment{integer jump to \PMfour{}}
  \State $x_0 \gets G(z_T^{(p)}, s); \quad (z^\star, s^\star) \gets (z_T^{(p)}, s); \quad \mathcal{P}_p \gets [x_0]$
  \For{round $r = 1, \dots, 6$} \Comment{$\sigma_c^{(r)}\!\in\!(.06,.03,.015)$, $\sigma_z^{(r)}\!\in\!(.03,.015,.008)$}
    \For{$i = 1, \dots, m_r$} \Comment{4 operators ($\eta{=}0.15$ on $i{=}2$; Suppl.\ S3.2)}
      \State $c(s_i) \gets c_{\mathrm{PM4}}, \quad u(s_i) \gets \operatorname{clip}_{[0,1]}\!\big(u(s^\star) + \eta_i(t_\pi - u(s^\star)) + \sigma_{c,i}^{(r)} \epsilon_i\big)$
      \State $z_i \gets z^\star + \sigma_{z,i}^{(r)} \xi_i, \quad x_i \gets G(z_i, s_i)$, \quad append $x_i$ to $\mathcal{P}_p$
    \EndFor
    \State $(z^\star, s^\star) \gets \arg\max_{(z,s) \in \mathcal{E}_p} J\big(G(z,s),\, p\big)$ \quad if $\mathcal{E}_p \neq \emptyset$ \Comment{selection folds 0--2}
  \EndFor
\EndFor
\State \Return $\mathcal{P}_{23} \gets \mathcal{P}_A[1{:}12] \cup \mathcal{P}_B[1{:}11]$ scored by $S(x,p)$ on judgment folds 3--4
\end{algorithmic}
\vspace{2pt}
{\footnotesize \emph{Note:} $c(\cdot)$ and $u(\cdot)$ denote count-code and shape entries; $\epsilon_i, \xi_i \sim \mathcal{N}(0, I)$; $\mathcal{E}_p \subseteq \mathcal{P}_p$ denotes fragment-free \PMfour{} candidates from end $p$; $J(x,p)$ is the minimum scaled performance-and-ripple margin relative to parent $p$ on folds 0--2 (1 = no loss, 0 = tolerance boundary of $S$; Supplementary Section~\ref{app:ladder_steps}).}
\end{algorithm}

\subsection{Candidate selection and downstream optimization}
\label{sec:method:selection}
\paragraph{Qualification and filtering.} Consistent with Section~\ref{sec:problem}, a \PMfour{} child is \emph{qualified} when it satisfies all rows of Table~\ref{tab:constraints} (measured count \PMfour{}, fragment-free, minimum axis gap, parent IoU $\le 0.95$, $r_6 \le 7.3$~Nm, $r_{12} \le 4.9$~Nm, and $F_r \le 29.0$~N) without absolute torque or power floors, which enter through the parent-relative loss below. The minimum-gap rule applies to designs where no magnet touches the symmetry axis (column 511 of the 512-pixel-wide image): it requires at least 31 pixels between the axis and the nearest large magnet component. Because 31 pixels is the first percentile of the training-corpus \PMfour{} axis gap, this rule acts as a geometric filter rather than a stress criterion.

\paragraph{Selection by parent-relative loss.} Candidates are scored by the surrogate via the parent-relative loss $S=\max(-\Delta P/2.6,\,-\Delta T/4.0)$ (in kW and Nm); for \PTM{} the maximum also includes the magnet term $(\Delta M/M_p)/0.025$. Here $\Delta$ denotes child minus parent, $M$ is the magnet-pixel area fraction of the rotor image, and $M_p$ is its value for the parent, so that the magnet term equals 1 at a 2.5\% relative increase in magnet area. Thus $S\le\lambda$ permits a shortfall of at most $2.6\lambda$~kW and $4\lambda$~Nm relative to the parent and, for \PTM{}, a relative magnet-area increase of at most $2.5\lambda$\%.

\subsubsection{Particle swarm search on generator inputs}
\label{sec:method:pso}
All searches of this paper use one multi-objective particle swarm optimizer~\citep{kennedy1995particle} that moves the inputs of a pretrained generator. It is run in three forms: unlocked, to obtain PM3 and PM5 parents; with the count code locked to \PMfour{} and started from the candidates of \Ours{} (MAGPIE-PSO); and in the same locked form started from a control set (PM4LOCK-PSO). Both problems of Section~\ref{sec:problem} are searched; the symbols are listed after the equations.

\paragraph{Particles, fitness and feasibility.} A particle is $x=(z,s,\kappa)$: the start latent $z$ from which the sampler of generator $G$ begins, the seven-entry condition vector $s\in[0,1]^7$ with count-code entries $c(s)$ (Section~\ref{sec:problem:gen}), and the coil dimensions $\kappa=(h,w)$. Its design is the image $u=G(z,s)$ sampled with NFE~4 and snapped to the three material colors. The search box is
\begin{equation}
\label{eq:pso_box}
\mathcal{X}_{\mathrm{s}}=[-3,3]^{d_z}\times[0,1]^{7}\times[10,20]\,\mathrm{mm}\times[2,5]\,\mathrm{mm}.
\end{equation}
Let $\hat q_m(u,\kappa)=(\hat T,\hat P,\hat r_6,\hat r_{12},\hat F_r)$ be the prediction of ensemble fold $m$ and $\bar q_{\mathcal{F}}(x)=\lvert\mathcal{F}\rvert^{-1}\sum_{m\in\mathcal{F}}\hat q_m(u,\kappa)$ its mean over a fold set $\mathcal{F}$. The seeded searches use the selection folds $\mathcal{F}_{\mathrm{sel}}=\{0,1,2\}$, so that the judgment folds $\mathcal{F}_{\mathrm{jud}}=\{3,4\}$ of Section~\ref{sec:setup} never guide the search; the parent searches use the mean of all five folds. The objective vector and the feasibility indicator are
\begin{align}
\label{eq:pso_obj}
f(x)&=\begin{cases}(\bar P,\;\bar T) & \text{\PT{}},\\ (\bar P,\;\bar T,\;-M) & \text{\PTM{}},\end{cases}\\
\label{eq:pso_feas}
\phi(x)&=\begin{cases}1 & \text{if }\bar r_6\le 7.3,\;\bar r_{12}\le 4.9,\;\bar F_r\le 29.0,\\ & \phantom{\text{if }}\mathrm{cnt}(u)=k^{\ast},\;\text{and $u$ is fragment-free},\\ 0 & \text{otherwise},\end{cases}
\end{align}
where $f$ in Equation~\eqref{eq:pso_obj} is maximized and $\phi$ in Equation~\eqref{eq:pso_feas} is the feasibility indicator; $M$ is the magnet amount measured on the image, $\mathrm{cnt}(u)$ is the measured magnet count and $k^{\ast}$ the target count (PM3 or PM5 in the parent searches, PM4 in the seeded searches; the fragment condition is part of $\phi$ in the seeded searches). Torque and power are objectives of the search and are not hard floors in it; the requirements $T\ge 300$~Nm and $P\ge 140$~kW enter only when designs are judged (Section~\ref{sec:setup}), so $\phi$ uses the ripple and radial-force limits of Table~\ref{tab:constraints} together with the count and fragment conditions.

\paragraph{Velocity and position update.} For particle $i$ at iteration $t$, with personal best $p_i$ and leader $l_i^t$,
\begin{align}
\label{eq:pso_vel}
v_i^{t+1}&=\omega\,v_i^{t}+a_1 r_1\,(p_i-x_i^{t})+a_2 r_2\,(l_i^{t}-x_i^{t}),\\
\label{eq:pso_pos}
x_i^{t+1}&=\Pi_{\mathcal{X}_{\mathrm{s}}}\!\bigl(x_i^{t}+v_i^{t+1}\bigr),
\end{align}
with $\omega=0.7$ and $a_1=a_2=1.5$ (inertia weight and cognitive/social acceleration coefficients, often written $c_1$ and $c_2$). Scalar random draws $r_1,r_2\sim\mathcal{U}(0,1)$ are sampled once per particle and iteration and shared across $(z,s,\kappa)$, while $\Pi_{\mathcal{X}_{\mathrm{s}}}$ clips componentwise to the box of Equation~\eqref{eq:pso_box} without velocity clipping. Initial velocities are $0.1\,\mathcal{N}(0,I)$ for $z$, $0.05\,\mathcal{N}(0,I)$ for $s$, and $0.1\,\mathcal{N}(0,I)$ for $\kappa$. The personal best updates when a new design is no worse on every objective and better on at least one, or with probability $1/2$ when the two are non-comparable. The leader $l_i^t$ is chosen from archive $\mathcal{A}_t$ via binary tournament on crowding distance; $\mathcal{A}_t$ stores feasible non-dominated designs and is capped at 150 members by crowding distance.

\paragraph{Constraint and discrete-variable handling.} No penalty term is used. An infeasible particle ($\phi(x)=0$) stays in the swarm and may update its personal best, but it never enters $\mathcal{A}_t$ and never acts as a leader. Because $c(s)$ only guides the generator, magnet count is measured on the decoded image and designs with $\mathrm{cnt}(u)\neq k^{\ast}$ are infeasible (count gate). In the locked form, the count code is reset after every update with zero velocity,
\begin{equation}
\label{eq:pso_lock}
c(s_i^{t+1})\leftarrow c_{\mathrm{PM4}},\qquad v_i^{t+1}\big|_{c(\cdot)}\leftarrow 0,
\end{equation}
so the swarm searches only over $z$, the three shape entries, and $\kappa$; the ladder of Section~\ref{sec:method} moves the same latent and shape entries while holding the parent's coil fixed.

\paragraph{Initialization, seeding and budget.} The swarm uses 32 particles. Each unseeded particle initializes from $z\sim\mathcal{N}(0,I)$, a randomly chosen corpus condition vector plus $\mathcal{N}(0,0.05^{2}I)$ noise clipped to $[0,1]$, and uniform $\kappa$. Parent searches (unlocked, one per target count, 1{,}280 surrogate evaluations or 40 iterations each) use only unseeded particles. In seeded searches, the 23 stored candidates of a pair (12 from end~A, 11 from end~B) are evaluated once and counted in the budget. From each end, the two qualified candidates with the smallest loss $S$ on $\mathcal{F}_{\mathrm{sel}}$ seed the swarm without re-evaluation; if an end supplies fewer than two, next-ranked qualified candidates from the other end fill the slots, followed by random particles if needed. These seeds enter the personal bests and archive, and the remaining 28 particles start randomly with the count code locked. Both arms share this seeding rule and differ only in their 23 stored candidates: \Ours{} candidates versus a code-only control set (two direct \PMfour{} count-code projections of the parents, retaining each parent's latent and shape entries while overwriting only $c(s)$ to $c_{\mathrm{PM4}}$, plus 21 random \PMfour{}-coded corpus-perturbed particles). The total budget is
\begin{equation}
\label{eq:pso_budget}
B_{\max}=\underbrace{23}_{\text{stored candidates}}+\underbrace{185}_{\text{swarm evaluations}}=208,
\end{equation}
and the pool at budget $B\in\{23,26,52,104,208\}$ is the first $B$ designs in evaluation order. Each pair is run for two generator noise streams and two swarm random streams, and its value is the mean of the four runs.
\begin{center}
\footnotesize
\begin{tabular}{@{}llll@{}}
\toprule
Symbol & Meaning & Symbol & Meaning \\
\midrule
$z$, $s$, $\kappa$ & \parbox[t]{0.27\linewidth}{\raggedright start latent, condition vector, coil height and width} & $\omega$, $a_1$, $a_2$ & \parbox[t]{0.27\linewidth}{\raggedright inertia, cognitive and social coefficients ($0.7$, $1.5$, $1.5$)} \\
$c(s)$, $c_{\mathrm{PM4}}$ & \parbox[t]{0.27\linewidth}{\raggedright count-code entries and their PM4 value} & $p_i$, $l_i^t$, $\mathcal{A}_t$ & \parbox[t]{0.27\linewidth}{\raggedright personal best, leader, archive (at most 150)} \\
$\hat q_m$, $\bar q_{\mathcal{F}}$ & \parbox[t]{0.27\linewidth}{\raggedright fold-$m$ prediction, mean over a fold set} & $\mathcal{F}_{\mathrm{sel}}$, $\mathcal{F}_{\mathrm{jud}}$ & \parbox[t]{0.27\linewidth}{\raggedright selection folds $\{0,1,2\}$, judgment folds $\{3,4\}$} \\
$f$, $\phi$ & \parbox[t]{0.27\linewidth}{\raggedright objective vector, feasibility indicator} & $B$, $B_{\max}$ & \parbox[t]{0.27\linewidth}{\raggedright evaluations used, total budget (208)} \\
\bottomrule
\end{tabular}
\end{center}

\subsection{Evaluation protocol and performance metrics}
\label{sec:setup}
\subsubsection{Judgment protocol}
The three evidence levels of Section~\ref{sec:problem:data} are kept strictly separate. The \emph{geometry level} uses surrogate-independent measurements (magnet count, fragments, parent overlap, and axis gap). The \emph{surrogate-performance level} adds surrogate-predicted requirements and the loss score of Section~\ref{sec:method:selection}; to limit selection bias, candidates are selected on ensemble folds 0--2 ($\mathcal{F}_{\mathrm{sel}}$) and scored on folds 3--4 ($\mathcal{F}_{\mathrm{jud}}$). Only the \emph{finite-element level} supports physical performance claims. For each contrast we report the difference with its 95\% confidence interval (95\% CI), on the benchmarks a bootstrap interval resampled as described below; a CI that includes zero does not show that two arms are equivalent.

\subsubsection{Evaluation benchmarks and seeds}
Because GPU-dependent sampling noise varies across hardware and software stacks for the same seed index, runs are grouped into separate evaluation suites and are never paired or pooled across environments:
\begin{itemize}
\item \textbf{Chain-metric benchmark} (Section~\ref{sec:claim1}): 300 parent pairs excluded from generator training ($\Delta\text{PM}=2$, plus 150 $\Delta\text{PM}=3$ pairs in Supplementary Table~\ref{tab:chain_dpm3}), three repeats, three generators, NFE~4. Because these pairs were also used during method development, values on this benchmark are descriptive.
\item \textbf{Main supply benchmark} (Section~\ref{sec:claim2}): 90 independent seeds per problem, 23 candidates per pair, NFE~4, retaining all seeds in the denominator (seeds without a valid parent pair score zero rather than being dropped). Sample sizes follow each evaluation protocol: the main supply benchmark, downstream PSO, and one-parent/reversed-direction controls use 90 seeds per problem, whereas external reference arms, the NFE sweep, the shuffled-partner check, and finite-element verification use the first 30 seeds per problem (seed counts and surrogate checkpoints per result are summarized in Supplementary Section~\ref{app:surrogate}). For each generator and seed, parent PSO (Section~\ref{sec:method:selection}) runs once toward PM3 and once toward PM5 (1{,}280 evaluations per target under a count gate on archive leadership) to form a pool of qualified, fragment-free, non-dominated parents with coil sizes in $10$--$20$~mm and $2$--$5$~mm. Whenever a seed yields at least four PM5 parents and a matching PM3 parent, a deterministic hash pairs a surviving PM3 parent with a PM5 partner from the opposing front (choosing a power--torque trade-off partner on even seeds and a dominating/dominated partner on odd seeds; Supplementary Section~\ref{app:cond_eval}). Because each generator produces its own parents, parent pairs differ across generators.
\end{itemize}

\subsubsection{Chain metric}
For a PM3$\times$PM5 pair ($\Delta\text{PM}=2$) stepped from both ends, four geometry measures appear in the main text: \textbf{Middle-step \PMfour{}} (raw share of 1{,}800 intermediate children across 300 pairs $\times$ two ends $\times$ three repeats whose measured count is four), \textbf{Count-order score (S-cnt)} (fraction of chains preserving integer count order from start to target), \textbf{Partner specificity (PS)}, and \textbf{Partner identification rate (ID rate)}. Individual corpus parents recur across multiple pairs in the 300-pair benchmark (typically two pairs per PM5 parent on the B side and about three per PM3 parent on the A side), so children from the same parent paired with different partners form a \emph{sibling set}. PS is the mask IoU between a child generated with partner B and B itself minus the mean IoU of its sibling children with B, averaged over both ends. The ID rate gives the probability that the child generated with B lies closer to B than its siblings do (chance equals mean $1/\text{set size}$: 0.500 on the B side and 0.334--0.343 on the A side). Supplementary tables also report \textbf{chain realization} (valid intermediate and final steps, including ladder fallback).

Measures are averaged over both ends and three repeats (fixed denominator of 300 pairs), with 95\% pair-clustered bootstrap CIs~\citep{efron1979bootstrap} over 10{,}000 resamples; ``AND'' variants require success at both ends. Performance terms are not scored on this benchmark; the surrogate enters only through the ladder's internal candidate selection, here with the surrogate of Section~\ref{sec:problem:data} for Table~\ref{tab:chain} (Supplementary Section~\ref{app:surrogate}).

\subsubsection{Supply-curve metric}
Qualification of a child is defined in Section~\ref{sec:method:selection}. Across the fixed-budget 23-candidate pair pool (first 12 candidates from parent~A and 11 from parent~B; Section~\ref{sec:method}):
\begin{itemize}
\item \textbf{Supply@$k$}: fraction of reference parents (averaged over both ends and all seeds, with unacquired seeds scored as zero) for which at least one qualified \PMfour{} child appears among the first $k$ candidates (default $k=23$).
\item \textbf{Loss-tolerant supply curve} supply@23($\lambda$): fraction of reference parents supplied with a qualified child (selected on folds 0--2) whose judgment-fold loss score is at most $\lambda$. The \textbf{loss-tolerant supply area} is its trapezoidal integral over $\lambda\in[0,10]$ divided by 10, summarizing both candidate yield and robustness as the allowable shortfall tightens.
\end{itemize}
The default coil sweep evaluates a $5\times5$ coil grid centered on each parent's coil $(h,w)$ with steps $\Delta h=1.5$~mm and $\Delta w=0.45$~mm (clipped to $[10,20]\times[2,5]$~mm) on folds 0--2 and scores on folds 3--4; fixed-coil results are reported separately. Because $\lambda=1$ allows only 2.6~kW and 4~Nm of shortfall, curves remain near zero there and separate over $\lambda\in[3,10]$ (up to $\approx 26$~kW and $40$~Nm).

\subsubsection{Contrasts and statistics}
The primary contrast on loss-tolerant supply area in the main supply benchmark is \textbf{C2} (\Ours{} minus PM4LOCK-L), which captures the combined effect of the shared two-parent target and the bank pull. \textbf{C1} (\Ours{} minus LAD) is a supporting contrast. Because LAD differs from \Ours{} in both target center (its own parent rather than the parent midpoint) and bank use (one nearest design rather than a five-design weighted mean), C1 alone does not isolate the shared target; a one-parent variant keeping \Ours{}'s bank blend separates the two in Section~\ref{sec:disc:implications}. Differences are computed per (problem, generator) cell and averaged equally across all six cells using 10{,}000 seed-level bootstrap resamples without multiplicity correction. Because parent pairs differ by generator, comparisons are always made within generator cells.

\section{Results}
\label{sec:results}
The results follow the three levels defined in Section~\ref{sec:setup}: geometric reachability of the intermediate count, scored on geometry alone although the ladder's internal selection uses surrogate predictions (Section~\ref{sec:claim1}); qualified candidate supply and downstream optimization on surrogate predictions (Sections~\ref{sec:claim2}--\ref{sec:pso}); and finite-element validity (Section~\ref{sec:fea}). All performance values outside Section~\ref{sec:fea} are surrogate predictions.

\subsection{Integer-step topology reachability}
\label{sec:claim1}
\paragraph{Question and benchmark.} On the chain-metric benchmark of Section~\ref{sec:setup} (300 parent pairs excluded from generator training, $\Delta$PM$=2$, three repeats, three generators, NFE~4), we test whether the ladder realizes the intermediate \PMfour{} count in integer order and whether generated children reflect their paired partner rather than one parent alone (Table~\ref{tab:chain}).

\begin{figure}[tbp]
\centering
\makebox[\textwidth][c]{\includegraphics[width=1.38\linewidth]{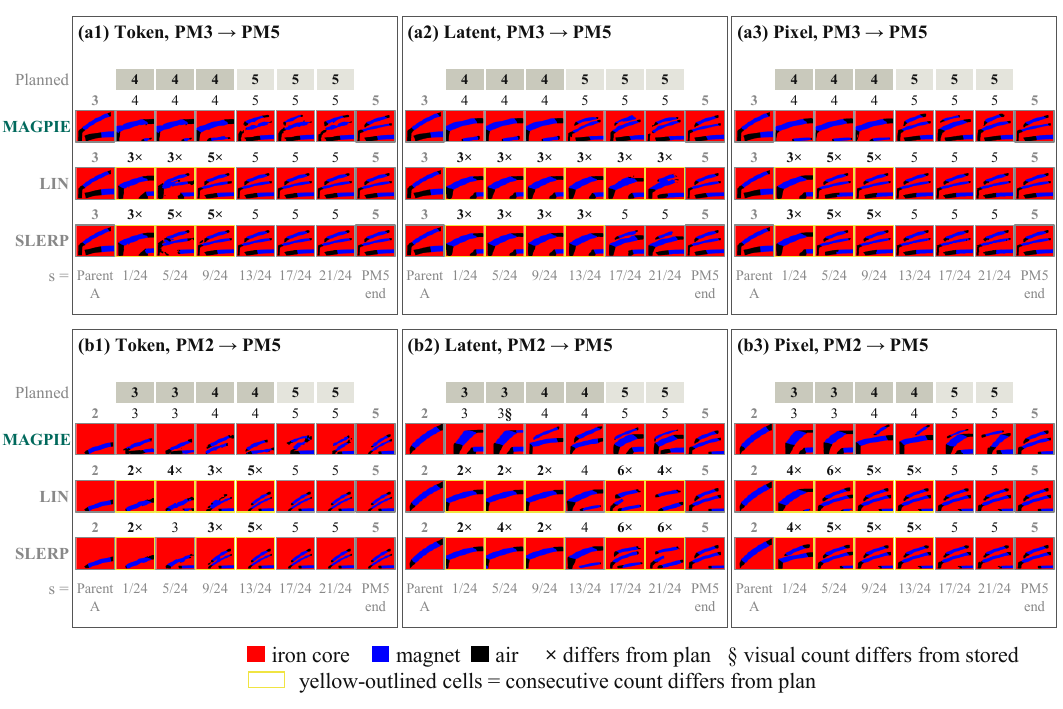}}
\caption{Transition chains from a PM3 (top) or PM2 (bottom) parent A toward PM5 (one pair and seed per panel): planned count, \Ours{} candidates 1, 5, \ldots, 21 of 23, and linear (LIN) and spherical (SLERP) interpolation at position $s$; the PM5 end column is the PM5 reference design toward which the straight lines interpolate (candidates selected with a reduced-label surrogate; Supplementary Section~\ref{app:surrogate}). Numbers show measured magnet counts ($\times$: off plan; \S: differs on the displayed image).}
\label{fig:claim1_qual}
\end{figure}

\paragraph{Reaching the middle count.} Figure~\ref{fig:claim1_qual} shows representative transition chains (iron core red, magnet blue, air black; each panel displays the first pair, by ascending index, where \Ours{} matches all six planned counts). The ladder steps cleanly through the planned counts, whereas straight-line interpolation skips \PMfour{} in the top row (3 to 5) and visits counts out of order in the bottom row (such as 2, 4, 3, 5 on the token generator). Across all three generators, ladder intermediate children achieve a measured count of four in 86\%--95\% of cases (Middle-step \PMfour{} 0.858--0.953), versus at most 0.093 (token), 0.012 (latent), and 0.015 (pixel) for the best of three straight-line baselines. The count-order score shows the same gap: 0.378--0.617 for ladder arms versus $\le 0.027$ for straight-line interpolation. Requiring order preservation at both ends simultaneously yields 22.1\% (token), 16.2\% (latent), and 36.7\% (pixel) for \Ours{}, so full two-end order preservation remains difficult.

Within the ladder family, \Ours{}, \OursZero{}, and LAD perform similarly on the token and latent generators. On the pixel generator, pulling toward reference \PMfour{} designs raises Middle-step \PMfour{} from .903 ($\pi=0$) to .934 ($\pi=0.50$) and count-order score from .519 to .601, though both stay below LAD (.953 and .617). Thus the integer-step ladder itself drives most intermediate-count recovery (LAD uses no consensus target yet scores highest on the pixel generator), while the bank pull adds a further boost only on the pixel generator.

\begin{table}[tbp]
\centering\footnotesize\linespread{1}\selectfont
\caption{Intermediate-count realization and partner specificity on 300 PM3$\times$PM5 pairs excluded from generator training (3 repeats, NFE~4, geometry only; 95\% CIs below each value).}
\label{tab:chain}
\setlength{\tabcolsep}{2.5pt}\renewcommand{\arraystretch}{1.1}
\begin{tabular}{lcccc}
\toprule
 & \multicolumn{2}{c}{Reaches and orders \PMfour{}} & \multicolumn{2}{c}{Reflects partner B} \\
\cmidrule(lr){2-3}
\cmidrule(lr){4-5}
Method & \begin{tabular}[b]{@{}c@{}}Middle-step\\\PMfour{} $\uparrow$\end{tabular} & \begin{tabular}[b]{@{}c@{}}Count-order\\score $\uparrow$\end{tabular} & \begin{tabular}[b]{@{}c@{}}Partner specificity\\$\uparrow$ (vs.\ 0)\end{tabular} & \begin{tabular}[b]{@{}c@{}}Partner ID, B side\\$\uparrow$ (vs.\ 0.500)\end{tabular} \\
\midrule
\multicolumn{5}{l}{\textit{Token}} \\
\Ours{} ($\pi{=}0.50$) & 0.947 & \begin{tabular}[t]{@{}c@{}}0.457\\{\scriptsize[0.427, 0.486]}\end{tabular} & \textbf{\begin{tabular}[t]{@{}c@{}}0.0033\\{\scriptsize[0.00003, 0.0066]}\end{tabular}} & \textbf{\begin{tabular}[t]{@{}c@{}}0.576\\{\scriptsize[0.516, 0.635]}\end{tabular}} \\
\Ours{} ($\pi{=}0$) & 0.944 & \begin{tabular}[t]{@{}c@{}}0.445\\{\scriptsize[0.416, 0.474]}\end{tabular} & \textbf{\begin{tabular}[t]{@{}c@{}}0.0046\\{\scriptsize[0.0011, 0.0083]}\end{tabular}} & \textbf{\begin{tabular}[t]{@{}c@{}}0.605\\{\scriptsize[0.540, 0.669]}\end{tabular}} \\
LAD & 0.931 & \begin{tabular}[t]{@{}c@{}}0.419\\{\scriptsize[0.393, 0.446]}\end{tabular} & \multicolumn{2}{c}{\textit{pair-free by construction}} \\
\cmidrule(lr){1-5}
Straight line (max)$^{*}$ & $\le$ 0.093 & $\le$ 0.027 & --- & --- \\
\midrule
\multicolumn{5}{l}{\textit{Latent}} \\
\Ours{} ($\pi{=}0.50$) & 0.858 & \begin{tabular}[t]{@{}c@{}}0.386\\{\scriptsize[0.361, 0.412]}\end{tabular} & \begin{tabular}[t]{@{}c@{}}0.0031\\{\scriptsize[$-$0.0006, 0.0068]}\end{tabular} & \textbf{\begin{tabular}[t]{@{}c@{}}0.603\\{\scriptsize[0.541, 0.664]}\end{tabular}} \\
\Ours{} ($\pi{=}0$) & 0.862 & \begin{tabular}[t]{@{}c@{}}0.385\\{\scriptsize[0.361, 0.409]}\end{tabular} & \textbf{\begin{tabular}[t]{@{}c@{}}0.0057\\{\scriptsize[0.0018, 0.0097]}\end{tabular}} & \textbf{\begin{tabular}[t]{@{}c@{}}0.585\\{\scriptsize[0.518, 0.648]}\end{tabular}} \\
LAD & 0.859 & \begin{tabular}[t]{@{}c@{}}0.378\\{\scriptsize[0.352, 0.405]}\end{tabular} & \multicolumn{2}{c}{\textit{pair-free by construction}} \\
\cmidrule(lr){1-5}
Straight line (max)$^{*}$ & $\le$ 0.012 & $\le$ 0.020 & --- & --- \\
\midrule
\multicolumn{5}{l}{\textit{Pixel}} \\
\Ours{} ($\pi{=}0.50$) & 0.934 & \begin{tabular}[t]{@{}c@{}}0.601\\{\scriptsize[0.572, 0.631]}\end{tabular} & \textbf{\begin{tabular}[t]{@{}c@{}}0.0045\\{\scriptsize[0.0010, 0.0080]}\end{tabular}} & \textbf{\begin{tabular}[t]{@{}c@{}}0.633\\{\scriptsize[0.562, 0.702]}\end{tabular}} \\
\Ours{} ($\pi{=}0$) & 0.903 & \begin{tabular}[t]{@{}c@{}}0.519\\{\scriptsize[0.488, 0.551]}\end{tabular} & \textbf{\begin{tabular}[t]{@{}c@{}}0.0050\\{\scriptsize[0.0012, 0.0088]}\end{tabular}} & \textbf{\begin{tabular}[t]{@{}c@{}}0.634\\{\scriptsize[0.563, 0.703]}\end{tabular}} \\
LAD & 0.953 & \begin{tabular}[t]{@{}c@{}}0.617\\{\scriptsize[0.588, 0.646]}\end{tabular} & \multicolumn{2}{c}{\textit{pair-free by construction}} \\
\cmidrule(lr){1-5}
Straight line (max)$^{*}$ & $\le$ 0.015 & $\le$ 0.018 & --- & --- \\
\bottomrule
\end{tabular}

\par\smallskip\parbox{0.95\linewidth}{\footnotesize\linespread{1}\selectfont Note: higher is better. Bold: 95\% CI excludes the reference (0 or 0.500), uncorrected for multiplicity. $^{*}$Maximum across three 23-candidate straight-line baselines (definition not symmetric with ladder rows). LAD ignores the partner, so partner specificity is 0 and the ID rate is at chance. Straight lines interpolate the condition toward the nearest bank design of the final count (not toward parent B), starting from seeded noise (Supplementary Section~\ref{app:defs}). Generators are not pooled; A-side ID rates appear in Supplementary Table~\ref{tab:chain_aside}.}
\end{table}

\paragraph{Function evaluations and larger count gaps.} On a separate token-generator NFE sweep using a reduced-label surrogate (NFE~4--64, reusing stored start states across NFE), \Ours{} raises chain realization over LAD by $+.021$ (95\% CI $[+.008,+.034]$) at NFE~4, the difference has a 95\% CI spanning zero at NFE~8--32, and \Ours{} lowers it by .009 (95\% CI $[-.018,-.001]$) at NFE~64. Across a three-piece gap (150 PM2$\times$PM5 pairs, same reduced-label surrogate), ladder arms reach 60\%--91\% chain realization and 26\%--37\% count-order score versus at most 49\% and 0.9\% for straight-line baselines. Full tables appear in Supplementary Section~\ref{app:chain_detail} (Tables~\ref{tab:chain_nfe} and~\ref{tab:chain_dpm3}).

\subsection{Qualified candidate supply and baseline comparisons}
\label{sec:claim2}
\paragraph{Setting.} On the main supply benchmark of Section~\ref{sec:setup} (surrogate predictions, 90 seeds per problem with unacquired seeds scored as zero), we compare \Ours{} ($\pi=0.50$), \OursZero{}, LAD, and PM4LOCK-L. Acquired parent pairs per generator (token, latent, pixel), out of 90 seeds, were 57, 70, and 62 for \PT{} and 64, 68, and 64 for \PTM{}.

\paragraph{Loss-tolerant supply area and supply.} Table~\ref{tab:area} reports loss-tolerant supply area, supply@23, and the C1/C2 contrasts across all six (problem, generator) cells; Supplementary Figure~\ref{fig:area_old} shows the underlying supply@23($\lambda$) curves. Six-cell means for loss-tolerant supply area are .283 (\Ours{}), .276 (\OursZero{}), .262 (LAD), and .236 (PM4LOCK-L), with corresponding supply@23 means of .639, .603, .643, and .580. LAD leads supply@23 in four cells and \Ours{} in two, whereas loss-tolerant supply area is highest for \Ours{} in four cells and for \OursZero{} in two. Because single-cell intervals (Supplementary Table~\ref{tab:area_cells}) are wide, headline comparisons rely on the six-cell macro-averages at the bottom of Table~\ref{tab:area}.

\begin{table}[tbp]
\centering\footnotesize\linespread{1}\selectfont
\caption{Loss-tolerant supply area and supply@23 by setting, with paired contrasts C2 (\Ours{}$-$PM4LOCK-L) and C1 (\Ours{}$-$LAD); surrogate predictions, 90 seeds per cell, NFE~4.}
\label{tab:area}
\setlength{\tabcolsep}{1.5pt}\renewcommand{\arraystretch}{1.15}
\begin{tabular}{@{}lccccc@{}}
\toprule
Setting (obtained) & \Ours{} & LAD & PM4LOCK-L & \begin{tabular}[b]{@{}c@{}}C2\\vs.\ PM4LOCK-L\end{tabular} & \begin{tabular}[b]{@{}c@{}}C1\\vs.\ LAD\end{tabular} \\
\midrule
\multicolumn{6}{@{}l}{\textit{Panel A: loss-tolerant supply area}} \\
\PT{}, Token (57/90) & .302 & .273 & .244 & \textbf{+.058} & +.029 \\
\PT{}, Latent (70/90) & .295 & .293 & .248 & \textbf{+.047} & +.002 \\
\PT{}, Pixel (62/90) & .322 & .311 & .271 & \textbf{+.051} & +.011 \\
\PTM{}, Token (64/90) & .264 & .239 & .220 & \textbf{+.044} & +.025 \\
\PTM{}, Latent (68/90) & .210 & .202 & .163 & \textbf{+.048} & +.008 \\
\PTM{}, Pixel (64/90) & .306 & .253 & .271 & \textbf{+.035} & \textbf{+.053} \\
\midrule
\textbf{6-cell macro-average} & \textbf{.283} & \textbf{.262} & \textbf{.236} & \textbf{+.047} & \textbf{+.021} \\
\hfill 95\% CI & & & & \textbf{[+.035, +.059]} & \textbf{[+.010, +.033]} \\
\midrule
\multicolumn{6}{@{}l}{\textit{Panel B: supply@23}} \\
\PT{}, Token (57/90) & .625 & .583 & .533 & \textbf{+.092} & \textbf{+.042} \\
\PT{}, Latent (70/90) & .689 & .736 & .664 & +.025 & \textbf{$-$.047} \\
\PT{}, Pixel (62/90) & .672 & .675 & .600 & \textbf{+.072} & $-$.003 \\
\PTM{}, Token (64/90) & .583 & .597 & .536 & +.047 & $-$.014 \\
\PTM{}, Latent (68/90) & .608 & .633 & .564 & +.044 & $-$.025 \\
\PTM{}, Pixel (64/90) & .656 & .633 & .581 & \textbf{+.075} & +.022 \\
\midrule
\textbf{6-cell macro-average} & \textbf{.639} & \textbf{.643} & \textbf{.580} & \textbf{+.059} & $-$.004 \\
\hfill 95\% CI & & & & \textbf{[+.041, +.078]} & [$-$.019, +.012] \\
\bottomrule
\end{tabular}

\par\smallskip\parbox{0.95\linewidth}{\footnotesize\linespread{1}\selectfont Note: main supply benchmark, fixed 90-seed denominators (unacquired seeds scored as zero), coil sweep; parent pairs obtained are in parentheses. Single-cell values are point estimates (per-cell intervals and $\pi{=}0$ in Supplementary Table~\ref{tab:area_cells}); bold: 95\% paired-bootstrap CI excludes zero. Absolute \PT{} and \PTM{} areas are not directly comparable (Section~\ref{sec:problem}).}
\end{table}

\begin{figure}[tbp]
\centering
\includegraphics[width=\linewidth]{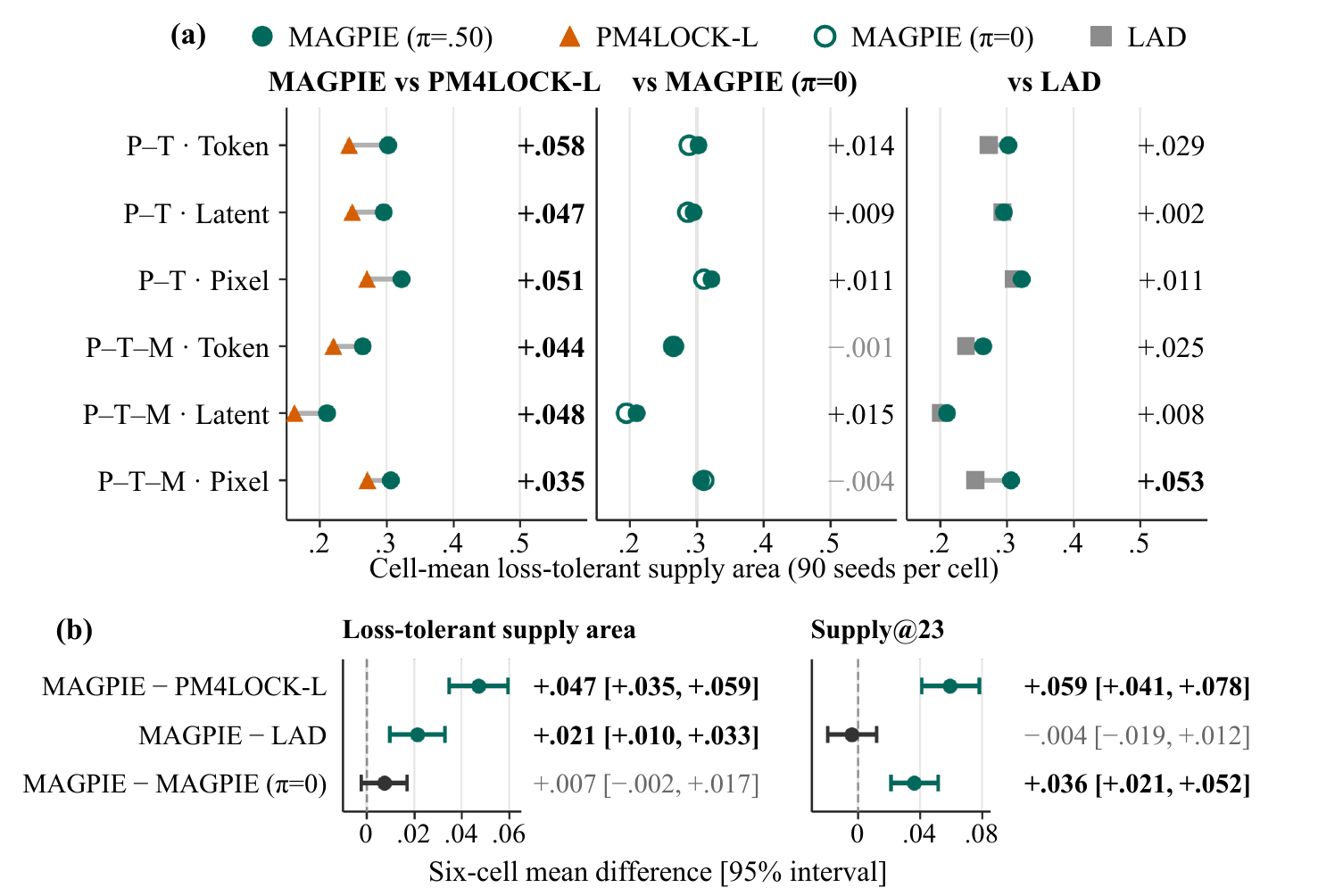}
\caption{\Ours{} versus reference arms at NFE~4 (surrogate predictions, 90 seeds per cell): (a)~cell-mean loss-tolerant supply area and paired differences (bold: 95\% CI excludes zero); (b)~six-cell pooled contrasts in area (left) and supply@23 (right); green: 95\% bootstrap CI excludes zero (uncorrected).}
\label{fig:forest}
\end{figure}

\paragraph{Contrasts C1 and C2.} Pooled across all six cells (Table~\ref{tab:area}, Figure~\ref{fig:forest}), \Ours{} raises surrogate-predicted loss-tolerant supply area over PM4LOCK-L (C2) by $+0.047$ (95\% CI $[+0.035,+0.059]$) and supply@23 by $+0.059$ (95\% CI $[+0.041,+0.078]$). Area point estimates are positive in every cell, and all six cell-level 95\% CIs lie above zero. Against LAD (C1), it raises pooled area by $+0.021$ (95\% CI $[+0.010,+0.033]$); area point estimates are positive in all six cells, although individual cell intervals remain wide. In supply@23, \Ours{} is comparable to LAD ($-.004$, 95\% CI $[-0.019,+0.012]$, with mixed signs across cells) while having the higher loss-tolerant supply area; both arms sit close to the .713 acquisition ceiling (Supplementary Section~\ref{app:defs}). On a 30-seed sweep across NFE~4--64 (Supplementary Table~\ref{tab:nfe_supply}), \Ours{} raises area over PM4LOCK-L at every NFE by $+.042$ to $+.052$ (95\% CIs in that table), and the NFE-averaged C1 area difference is also positive ($+.015$), with a 95\% CI that spans zero ($[-.001,+.030]$).

\paragraph{Per-cell variation.} C1 point estimates in area are positive in every cell ($+.002$ to $+.053$), although individual cell intervals remain wide (Supplementary Table~\ref{tab:area_cells}). In supply@23, \Ours{} lowers the value relative to LAD in one cell (\PT{} Latent; $-.047$, 95\% CI $[-.094,-.006]$).

\subsection{Bank pull and geometric partner trace}
\label{sec:pairinfo}
Here we examine two components of the ladder family: bank pull toward reference designs of the target topology ($\pi$) on the 90-seed supply benchmark, and partner specificity on the 300-pair chain benchmark. Two-parent targeting is examined against one-parent and reversed-direction controls in Section~\ref{sec:disc:implications}. Contrast C1 (\Ours{}$-$LAD) is reported in Section~\ref{sec:claim2}.

\paragraph{Role of the bank pull $\pi$.} \Ours{} (.283) and \OursZero{} (.276) are comparable in six-cell area ($+.007$, 95\% CI $[-.002,+.017]$), whereas \Ours{} raises supply@23 over \OursZero{} by $+.036$ (95\% CI $[+.021,+.052]$; positive in all six cells). This gap widens when fewer candidates are counted (Supplementary Section~\ref{app:bankpull}). Compared with LAD, the two target components act on different metrics in the main supply benchmark. Without bank pull, the midpoint target raises area over LAD by $+.014$ (95\% CI $[+.001,+.027]$) and lowers supply@23 by .040 (95\% CI $[-.061,-.021]$); with the pull, \Ours{} is comparable to LAD in supply@23 ($-.004$, 95\% CI $[-.019,+.012]$) and raises loss-tolerant supply area by $+.021$ (95\% CI $[+.010,+.033]$). Even without bank pull, \OursZero{} raises area over PM4LOCK-L by $+.040$ (95\% CI $[+.029,+.051]$).

\paragraph{Partner specificity in the chain metric.} The right half of Table~\ref{tab:chain} tests whether a child resembles its paired partner B more closely than sibling children do. Partner specificity is 0.003--0.006 in IoU above that of sibling children for \OursZero{} on all three generators and for default \Ours{} on token and pixel generators (95\% CIs in Table~\ref{tab:chain}, uncorrected for multiplicity), while all six B-side ID rates exceed chance (A-side intervals overlap chance at 0.334--0.343; Supplementary Table~\ref{tab:chain_aside}). This is a geometric trace of the partner rather than a transfer of its performance properties, and it shrinks when bank pull is added. Substituting a mismatched partner of the same count, at the same bank-pull weight ($\pi=0.25$, reduced-label surrogate), leaves both-end count order unchanged (95\% CIs span zero; Supplementary Section~\ref{app:chain_detail}), so partner identity leaves a geometric trace without measurably altering count realization.

\subsection{Downstream optimization performance}
\label{sec:pso}
\begin{figure}[!tb]
\centering
\includegraphics[width=0.9\linewidth]{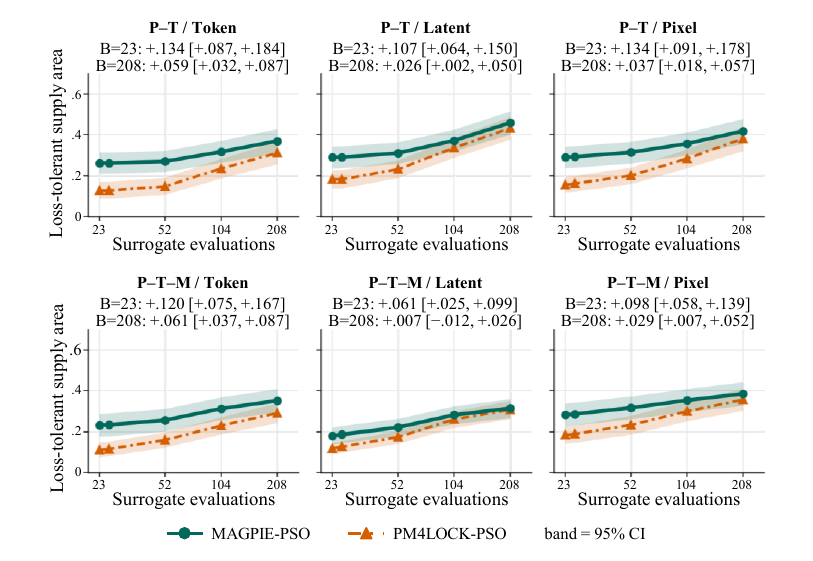}
\caption{Loss-tolerant supply area of MAGPIE-PSO and PM4LOCK-PSO across $B=23$, 26, 52, 104, and 208 evaluations (surrogate predictions, 95\% bands, 90 seeds). Panel headers list differences at $B=23$ and $208$. The seeded-search starting pool is generated and scored separately from Table~\ref{tab:area} (Supplementary Section~\ref{app:defs}).}
\label{fig:area}
\end{figure}

\begin{sloppypar}
\paragraph{Seeded surrogate-guided PSO.} Unseeded surrogate-guided search rarely keeps \PMfour{} (Table~\ref{tab:n2_pm_share}). When generated children seed count-locked PSO (90 seeds per cell), MAGPIE-PSO raises six-cell mean surrogate-predicted loss-tolerant supply area over PM4LOCK-PSO at every tested budget (Figure~\ref{fig:area}): from .146 to .255 at $B=23$ ($+.109$, 95\% CI $[+.092,+.127]$) and from .346 to .383 at $B=208$ ($+.037$, 95\% CI $[+.027,+.046]$). Every cell point estimate is positive at every budget; the cell-level 95\% CI lies above zero in all six cells at $B=23$ and in five of six at $B=208$ (all except \PTM{} Latent).
\end{sloppypar}

\paragraph{Equal total cost.} Preparing MAGPIE-PSO's two end ladders costs up to 46 surrogate calls, charged entirely on top of $B$. Even at equal total cost, it raises six-cell mean loss-tolerant supply area over PM4LOCK-PSO by $+.031$ (95\% CI $[+.015,+.047]$) at 69 evaluations and by $+.018$ (95\% CI $[+.008,+.028]$) at 208, and stays above it in between (interpolated in $\log B$ between checkpoints). The difference varies by cell: at 69 evaluations, cell-level 95\% CIs lie above zero for \PT{} Token, \PT{} Pixel, and \PTM{} Token, while \PTM{} Latent is negative.

\subsection{Electromagnetic and structural checks}
\label{sec:fea}
\paragraph{Scope and verification campaign.} Because Sections~\ref{sec:claim1}--\ref{sec:pso} rely on geometry and surrogate predictions, physical performance is checked through electromagnetic FEA and a centrifugal-stress audit. This is the second stage of the design workflow: the surrogate supports coarse search and topology recovery, and finite elements give the final physical judgment. The main comparison is a \emph{balanced 107-point verification set} (Table~\ref{tab:fea_means}) of benchmark parents and MAGPIE-PSO versus PM4LOCK-PSO designs at four search budgets under the surrogate; all errors are reported as \emph{surrogate minus FEA}. Auxiliary 577-point diagnostics using reduced-label surrogates, which exposed optimistic ripple screening, are reported in Supplementary Section~\ref{app:fea_yield}.

\paragraph{Balanced 107-point finite-element verification (Table~\ref{tab:fea_means}).} MAGPIE-PSO and PM4LOCK-PSO designs were evaluated in FEA at $B=23$, 52, 104, and 208 evaluations. From the first 30 seeds, each cell and arm took the first nine designs completing the solve in ascending seed order (so budget rows overlap), alongside 36 randomly sampled parents of which 23 completed (the rest failed conversion, one-point checks, or the screening gate). In the row means of Table~\ref{tab:fea_means}, \Ours{}-PSO has higher mean power than PM4LOCK-PSO at small budgets, $171.1\pm4.6$ versus $158.5\pm6.0$~kW at $B=23$ (95\% CI half-widths), and its row mean stays higher at $B=52$ (171.0 versus 165.8~kW), 104 (174.3 versus 172.9~kW), and 208 (178.3 versus 174.1~kW). The two arms, however, finish different seeds. These row means use all completed designs in each row. Restricted to the common cell--seed pairs (\Ours{}-PSO minus PM4LOCK-PSO; 21, 27, 27, and 25 pairs from $B=23$ to 208), the paired power difference is positive at $B=23$ ($+6.5$~kW, 95\% CI $[-1.6,+16.5]$) and $B=52$ ($+1.6$~kW, 95\% CI $[-4.6,+7.6]$), with CIs that span zero, and the two arms are comparable at $B=104$ ($-0.5$~kW, 95\% CI $[-6.0,+4.7]$) and 208 ($-0.4$~kW, 95\% CI $[-4.6,+3.1]$). All paired torque intervals include zero. Paired differences need not equal the differences between row means. At the full budget, physical feasibility is comparable: at $B=208$, 14/54 \Ours{}-PSO and 15/54 PM4LOCK-PSO designs meet all five requirements, 19/54 in each arm meet the $r_6$ limit, and the paired $r_6$ difference is $+0.4$~Nm (95\% CI $[-0.5,+1.4]$). At $B=23$, \Ours{}-PSO raises paired mean $r_6$ by $+2.5$~Nm (95\% CI $[+0.7,+4.3]$). Mean $r_6$ is higher for \Ours{}-PSO at every budget, and at $B=23$ to 104 \Ours{}-PSO has fewer designs meeting the $r_6$ limit and all five requirements (Table~\ref{tab:fea_means}).

\paragraph{Requirement by requirement.} Rows of Table~\ref{tab:fea_means} overlap across budgets, so each distinct completed design is counted once here. Torque, power, $r_{12}$, and $F_r$ are each met by 86\%--98\% of MAGPIE-PSO designs and 84\%--99\% of PM4LOCK-PSO designs, whereas $r_6$, the lowest-order torque-ripple harmonic of the three-phase machine, is met by 39\% and 47\%. The MAGPIE-PSO counts are $T\ge 300$~Nm: 129/131, $P\ge 140$~kW: 123/131, $r_{12}\le 4.9$~Nm: 112/131, $F_r\le 29$~N: 112/131, and $r_6\le 7.3$~Nm: 51/131; the PM4LOCK-PSO counts are 148/149, 135/149, 133/149, 125/149, and 70/149. Only 36/131 (27.5\%) and 49/149 (32.9\%) designs meet all five simultaneously, and $r_6$ fails most often (80 and 79 designs). Radial force $F_r$ is undefined (and counted as not met) for 3 MAGPIE-PSO and 9 PM4LOCK-PSO designs that miss 140~kW at 8000~rpm. These are shares of completed solves, pooled across budgets: the 25-point screening gate (Section~\ref{sec:problem:data}) had already stopped 39 MAGPIE-PSO and 49 PM4LOCK-PSO further distinct designs that cannot reach 300~Nm (counting them as torque failures gives torque shares of 129/170, 76\%, and 148/198, 75\%), and designs that failed conversion or meshing are also absent.

\paragraph{Division of labor between surrogate and finite elements.} At $B=208$, at least 47 of the 54 completed designs in each arm meet each of the torque, power, $r_{12}$, and $F_r$ limits, but only 19 meet the $r_6$ limit, although the surrogate predicted all 54 to meet it (Supplementary Table~\ref{tab:fea_transfer}; at this budget the gate had stopped 7 and 13 further designs). The $r_6$ limit is demanding even in the labeled corpus, where 47\% of the designs with ripple labels meet it, the lowest share among the five limits (the other four: 51\%--63\%; Figure~\ref{fig:labeldist}). We therefore treat the two stages as a division of labor: the surrogate serves coarse search and topology recovery, and the final FEA screens $r_6$, which is poorly predicted in both arms. These checks do not yet establish a finite-element counterpart of the surrogate-level supply advantage of Section~\ref{sec:pso}.

\begin{table}[tbp]
\centering\footnotesize\linespread{1}\selectfont
\caption{Mean and 95\% confidence interval (Student $t$) of 107-point physical FEA results for parent designs and the two seeded searches.}
\label{tab:fea_means}
\setlength{\tabcolsep}{3pt}\renewcommand{\arraystretch}{1.05}
\begin{tabular}{llccccc}
\toprule
 & $n$ (T/$F_r$) & $T$ (Nm) & $P$ (kW) & $r_6$ (Nm) & $r_{12}$ (Nm) & $F_r$ (N) \\
\midrule
\multicolumn{7}{l}{\textit{Parents (PM3/PM5)}} \\
All (14) & 23/23 & 350.5 $\pm$ 9.3 & 184.8 $\pm$ 4.2 & 5.73 $\pm$ 1.29 & 2.69 $\pm$ 0.61 & 19.6 $\pm$ 4.0 \\
\midrule
\multicolumn{7}{l}{\textit{MAGPIE-PSO}} \\
$B=23$ (10) & 51/49 & 325.1 $\pm$ 5.0 & 171.1 $\pm$ 4.6 & \textbf{9.52 $\pm$ 1.02} & 3.53 $\pm$ 0.45 & 16.9 $\pm$ 1.7 \\
$B=52$ (9) & 54/52 & 325.5 $\pm$ 4.7 & 171.0 $\pm$ 4.7 & \textbf{8.93 $\pm$ 1.06} & 3.29 $\pm$ 0.44 & 19.4 $\pm$ 2.4 \\
$B=104$ (14) & 54/54 & 327.3 $\pm$ 5.1 & 174.3 $\pm$ 3.7 & \textbf{8.48 $\pm$ 0.95} & 3.03 $\pm$ 0.42 & 18.2 $\pm$ 2.3 \\
$B=208$ (14) & 54/54 & 326.6 $\pm$ 5.0 & 178.3 $\pm$ 3.4 & \textbf{8.48 $\pm$ 0.81} & 2.76 $\pm$ 0.44 & 18.6 $\pm$ 2.2 \\
\midrule
\multicolumn{7}{l}{\textit{PM4LOCK-PSO}} \\
$B=23$ (13) & 54/45 & 323.8 $\pm$ 4.3 & 158.5 $\pm$ 6.0 & \textbf{7.58 $\pm$ 0.71} & 3.01 $\pm$ 0.42 & 19.3 $\pm$ 3.1 \\
$B=52$ (17) & 54/54 & 323.9 $\pm$ 4.3 & 165.8 $\pm$ 4.2 & 7.06 $\pm$ 0.66 & 2.84 $\pm$ 0.37 & 20.4 $\pm$ 2.5 \\
$B=104$ (21) & 54/54 & 328.7 $\pm$ 4.9 & 172.9 $\pm$ 3.4 & \textbf{7.84 $\pm$ 0.73} & 2.74 $\pm$ 0.39 & 17.1 $\pm$ 1.9 \\
$B=208$ (15) & 54/54 & 329.5 $\pm$ 5.5 & 174.1 $\pm$ 3.5 & \textbf{8.13 $\pm$ 0.63} & 2.53 $\pm$ 0.39 & 17.5 $\pm$ 1.8 \\
\midrule
Limit & & & & $\le 7.3$ & $\le 4.9$ & $\le 29$ \\
\bottomrule
\end{tabular}

\par\smallskip\parbox{0.95\linewidth}{\footnotesize\linespread{1}\selectfont Note: in parentheses, the number of designs in the row meeting all five requirements. Parents are PM3/PM5 designs of the search benchmark drawn at random (36 drawn, 23 completed); each search row takes the first nine completed designs per cell in ascending seed order, which is not a performance rank (up to 54 per row; the rows overlap across budgets). Column $n$ lists designs with torque/power/ripple values versus defined $F_r$ values ($F_r$ is undefined for designs failing to reach 140~kW at 8000~rpm; $P$ itself is the maximum at 9000~rpm, and $F_r$ means cover defined values only). Only designs passing the 25-point screening gate (Section~\ref{sec:problem:data}) enter these means. Bold: mean above the $r_6$, $r_{12}$, or $F_r$ limit.}
\end{table}

\begin{figure}[!t]
\centering
\includegraphics[width=0.9\linewidth]{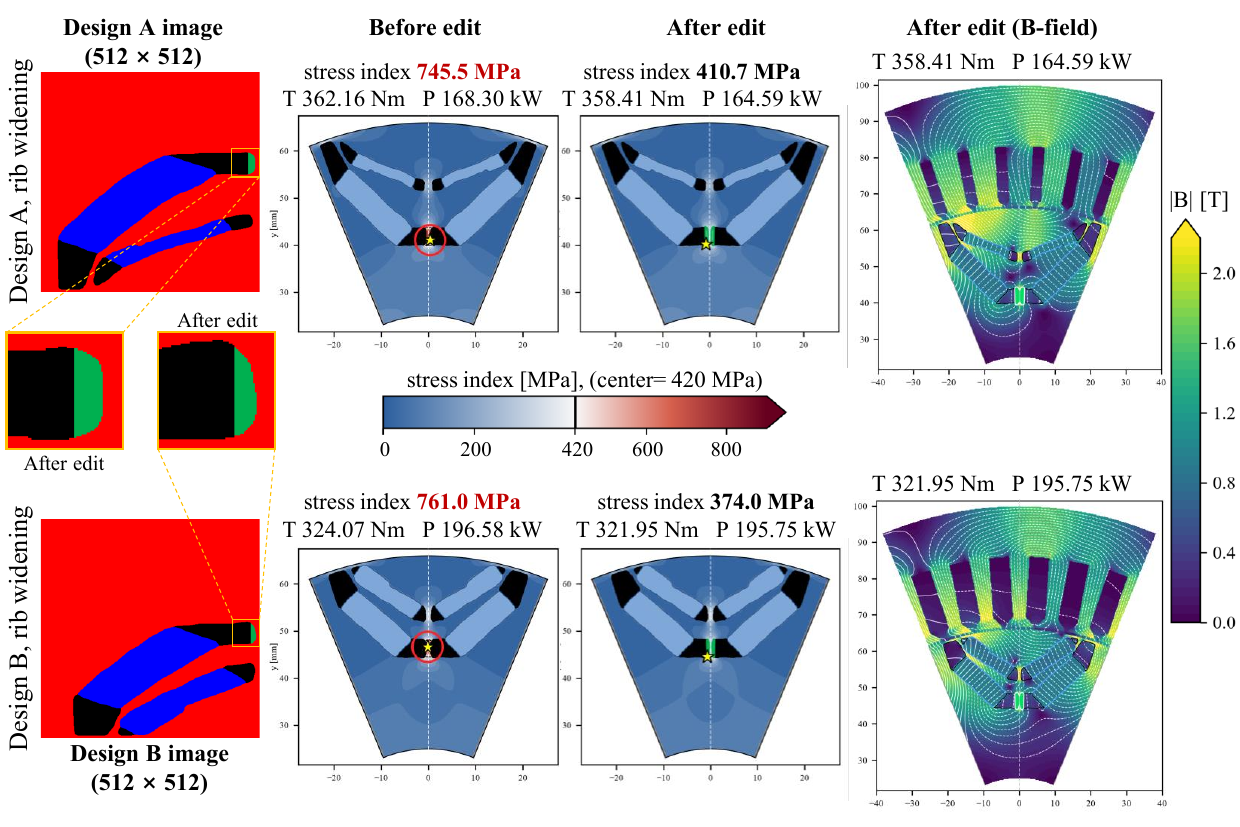}
\caption{Two MAGPIE-PSO designs (Latent, \PTM{}) before and after $d$-axis rib widening (A: 16~px/side; B: 12~px/side). Left: added steel (green); middle: 0.5~mm disk-averaged first principal stress at 14{,}600~rpm (frictional-contact solver; star: maximum; red circle: $>420$~MPa); right: post-edit $|B|$ and flux (single unskewed solve). $T$, $P$: 107-point FEA.}
\label{fig:stress_em}
\end{figure}

\paragraph{Magnet-orientation audit and correction.} Every converted rotor model is checked for magnetization direction before solving. In an initial 65-file audit, deviations above $30^\circ$ from the magnet short axis occurred in 0/20 PM3 parents (0/60 magnets) and 2/19 PM5 parents (4/97 magnets), but in 20/26 \PMfour{} children (40/104 magnets), where outer magnet pairs were magnetized nearly circumferentially. The image-to-CAD converter aligns magnetization with the longest outline edge, which misfires on the left--right outer pair of even-count rotors; this rule reproduces all 261 magnet axes across the 65 files (Supplementary Section~\ref{app:cond_mag}). Later runs realign any magnet deviating by $>10^\circ$ to its short axis (keeping $30^\circ$ as the blocking threshold) and exclude uncorrected child FEA values. A retrospective check of 1{,}486 previously converted CAD files confirmed the same even-count concentration: 349/840 \PMfour{} files (42\%) versus 16/574 odd-count files (3\%) and 15 of 72 other even-count files (Supplementary Table~\ref{tab:mag_hist}).

\paragraph{Mechanical audit.} Centrifugal stress was not an optimization objective. Auditing 36 parents and 36 \Ours{} children (18 pairs, generated with a reduced-label surrogate) via the structural pipeline of Section~\ref{sec:problem:data} gave valid two-solver runs for 25 parents and 22 children (Supplementary Section~\ref{app:stress}). Stress is tracked by an index equal to the iron maximum of first principal stress averaged over a 0.5~mm disk. The hot spot sat in an outer bridge for all 25 parents, but shifted to a $d$-axis rib in 17/22 children. This shift follows rotor parity: every parent has a magnet straddling the $d$-axis, whereas no \PMfour{} child does (though corpus PM3 rotors can also show $d$-axis hot spots). Across the 16 ends where both designs were valid, children had lower stress at nine ends and higher stress at seven (median $-10\%$, range $-69\%$ to $+67\%$), pointing to a load-path shift rather than a uniform change. The stress index exceeded the 420~MPa reference level in 21/25 parents and 9/22 children. Widening the $d$-axis rib by $\approx 0.4$~mm (six pixels per side) cut the index by 5\%--37\% (median 17\%) across all 17 rib-limited children, versus 1\%--8\% for equal-pixel control edits elsewhere (16 pairs). None of the six audited children exceeding 420~MPa by $>100$~MPa dropped below 420~MPa under rib widening or outer-bridge thickening; moreover, no audited edit was re-solved electromagnetically, and absolute stresses remain sensitive to contact modeling.

\paragraph{Two edited designs.} Figure~\ref{fig:stress_em} shows two Latent \PTM{} designs from MAGPIE-PSO (A at 208 evaluations, B at 104) before and after widening the $d$-axis rib. Both belong to the Table~\ref{tab:fea_means} set and met all five requirements in FEA; neither belongs to the 36-child audit. At the audit width of six pixels per side, the stress index fell from 745.5 to 535.5~MPa for A and from 761.0 to 480.1~MPa for B. Taking 420~MPa as a reference target, the smallest tested width below it was 16 pixels per side for A (410.7~MPa) and 12 for B (374.0~MPa). In 107-point FEA, both edited designs still met all five requirements: torque and power moved from 362.16~Nm and 168.30~kW to 358.41~Nm and 164.59~kW for A, and from 324.07~Nm and 196.58~kW to 321.95~Nm and 195.75~kW for B. These two are selected examples. An equal-pixel control edit on each, adding the same number of steel pixels on another pocket wall, lowered the index by 11\% (A, to 663~MPa) and 6\% (B, to 717~MPa), against 45\% and 51\% for the rib widening; the two cases do not establish a general rule. Their right-hand field plots are taken at each edited shape's maximum-torque current angle (4000~rpm, 346.48~A).

\section{Discussion}
\label{sec:discussion}

\subsection{Implications for generative engineering design}
\label{sec:disc:implications}
\paragraph{What the evidence supports.} Across all three generators, the integer-step ladder recovered the intermediate magnet count and supplied surrogate-qualified \PMfour{} children to far more parents than continuous interpolation (Sections~\ref{sec:claim1} and~\ref{sec:claim2}). A shared two-parent target with bank pull raises surrogate-predicted supply area over PM4LOCK-L (C2) by $+0.047$ (95\% CI $[+0.035,+0.059]$) and supply@23 by $+0.059$ (95\% CI $[+0.041,+0.078]$), and raises both at every tested NFE. Over LAD (C1), it raises supply area by $+0.021$ (95\% CI $[+0.010,+0.033]$) with comparable supply@23, and, in the main supply benchmark, this area difference comes from sharing the two-parent target. Adding the bank pull keeps supply area comparable while bringing supply@23 on par with LAD, though with lower partner-specificity estimates (Section~\ref{sec:pairinfo}).

\begin{figure}[tb]
\centering
\includegraphics[width=0.9\linewidth]{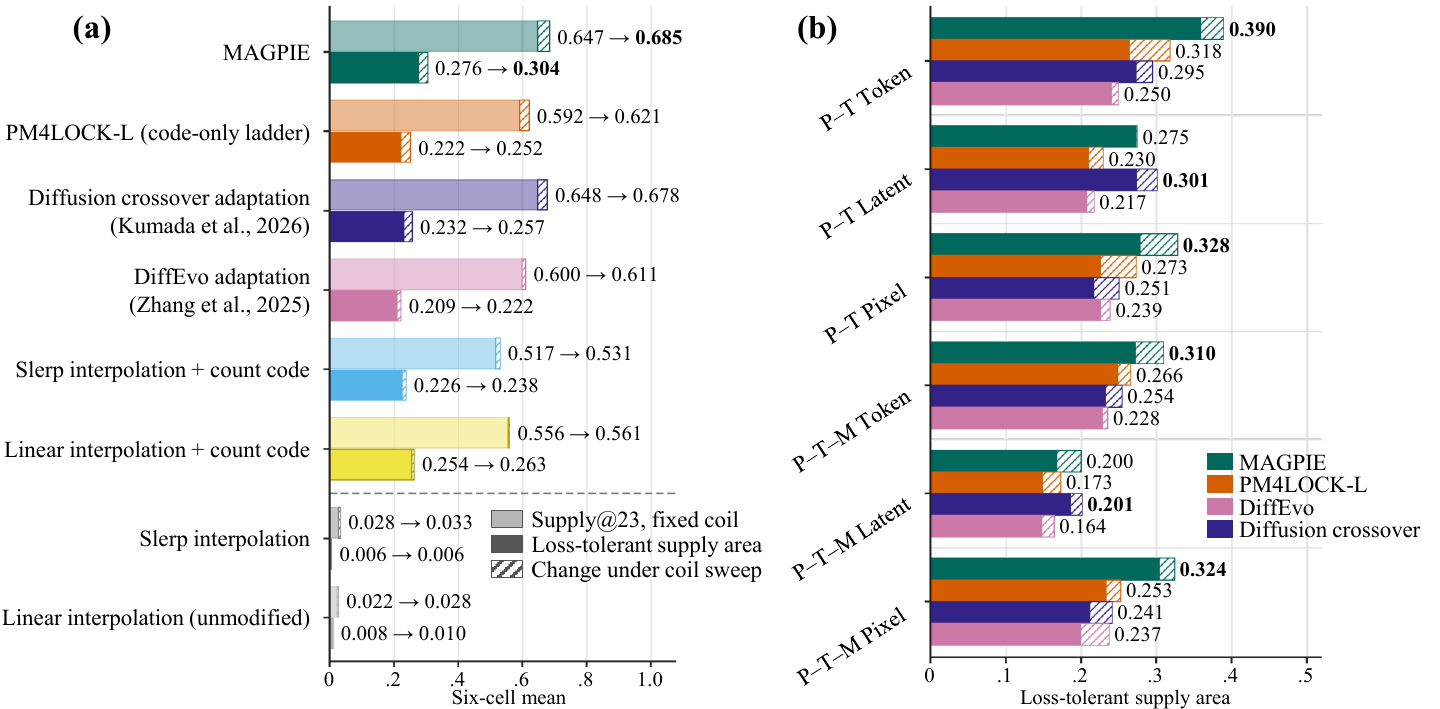}
\caption{Reference-arm comparison on surrogate predictions (first 30 seeds per cell): (a)~six-cell means from fixed coil to coil sweep (hatched: change; \Ours{} values in bold); (b)~coil-sweep area by cell (bold: highest in each cell).}
\label{fig:refarms}
\end{figure}

\begin{sloppypar}
\paragraph{Positioning against interpolation and external generative baselines.} Steering pretrained models toward a missing topology between surviving parents differs from letting the optimizer choose freely~\citep{shimizu2023automatic,luo2026requirement}. Figure~\ref{fig:refarms} compares \Ours{} against PM4LOCK-L, adapted diffusion-crossover~\citep{kumada2026diffusion} and evolutionary-search (DiffEvo) \citep{zhang2025diffusion} baselines, and spherical and linear interpolation with and without the count code set to \PMfour{} on 30 seeds per cell. Wasserstein crossover~\citep{kii2026wasserstein}, run on a parent set from a reduced-label surrogate, yielded 0 valid \PMfour{} designs out of 2{,}070 candidates and is not shown. Baseline definitions appear in Section~\ref{sec:method:consensus} and Supplementary Section~\ref{app:refarms}.
\end{sloppypar}

\begin{sloppypar}
First, fixing the discrete count code accounts for most of the gain over unmodified interpolation. On the 30-seed reference-arm runs, unmodified linear or spherical interpolation of latents and all seven condition entries achieves supply@23 of only 0\%--10\% across cells (six-cell means .028 and .033; area .010 linear and .006 spherical), compared with 55.0\%--76.7\% (six-cell mean .685, area .304) for \Ours{}. Simply overwriting the three count-code entries with \PMfour{} during straight-line interpolation (without bank pull or shape steering) lifts six-cell supply@23 to .561 (linear) and .531 (spherical), and area to .263 and .238. That single step closes roughly 76\%--81\% of the supply gap and 78\%--86\% of the area gap between unmodified interpolation and \Ours{}, though \Ours{} still leads by $+.124$ to $+.154$ in supply@23 and $+.041$ to $+.066$ in area (point differences; see Supplementary Tables~\ref{tab:code4} and~\ref{tab:code4_contrasts}, evaluated with a reduced-label surrogate).
\end{sloppypar}

Among the arms shown in these 30-seed runs, \Ours{} has the largest six-cell mean coil-sweep area (.304; PM4LOCK-L .252, diffusion-crossover adaptation .257, DiffEvo adaptation .222, code-fixed interpolations .238--.263; point estimates). The ordering is not uniform: in the two Latent cells the diffusion-crossover adaptation is highest (.301 vs.\ .275 and .201 vs.\ .200; differences not tested). Second, qualification depends on geometry and ripple bounds, of which 6th-order ripple is judged at the finite-element stage (Section~\ref{sec:disc:validity}).

\begin{figure}[tb]
\centering
\includegraphics[width=0.62\linewidth]{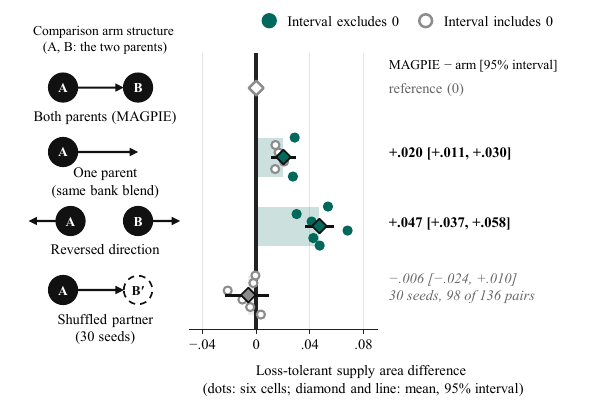}
\caption{Two parents versus one: six-cell mean difference in loss-tolerant supply area between \Ours{} and each comparison arm (surrogate predictions, 90 seeds per cell; shuffled-partner row: 30 seeds, 98 of 136 pairs, Supplementary Table~\ref{tab:swap}).}
\label{fig:parents}
\end{figure}

\paragraph{Two parents versus one.} Steering toward a second parent from the opposing front---rather than the five-design bank blend alone---accounts for \Ours{}'s supply-area gain over LAD (Figure~\ref{fig:parents}). Comparing full \Ours{} against a one-parent variant (A$\rightarrow$, built around each parent alone) and a reversed-direction control ($\leftarrow$A\,B$\rightarrow$, stepping away from the partner by the same distance) on the 90-seed benchmark separates these two effects. Removing the second parent lowers pooled six-cell area by .020 (95\% CI $[.011,.030]$) and reduces the one-parent variant to the level of LAD ($+.001$, 95\% CI $[-.010,+.012]$), showing that the bank blend alone does not reproduce the gain. Stepping the same distance away from the partner drops area even more sharply, by .047 (95\% CI $[.037,.058]$), with losses in all six cells; the direction toward the opposing topology front therefore matters, not mere displacement from the starting parent. In a 30-seed shuffled-partner check, replacing a pair's shared target with that of another valid pair keeps supply area comparable or slightly higher (own-pair minus donor-pair: $-.006$, 95\% CI $[-.024,+.010]$ with same-generator donors; $-.017$, 95\% CI $[-.033,-.0004]$ with other-generator donors; Supplementary Table~\ref{tab:swap}). In the same 30-seed check, the own-pair target lowers supply@23 by .032 (95\% CI $[-.058,-.009]$) against same-generator donors, so we claim no pair-specific supply effect. The mismatched-partner control likewise leaves the count chains unchanged (Section~\ref{sec:pairinfo}). Together, these controls show that two-parent guidance works by steering designs into the shared cross-topology corridor between surviving fronts, rather than relying on an exclusive pairing with one specific partner.

\paragraph{Workflow implications.} Because \Ours{} runs purely at inference time, engineers can recover dropped topologies after late changes in cost, manufacturing, or operating constraints without retraining generators or rebuilding parametric CAD templates.

\subsection{From topology recovery to engineering validity}
\label{sec:disc:validity}
\paragraph{Three levels of evidence.} A rotor that passes geometric checks or surrogate screening can still fail electromagnetic or structural limits. Keeping geometric recovery, surrogate supply, and finite-element verification separate prevents surrogate exploitation from being read as physical improvement and gives each check to the level suited to it: the surrogate for coarse search and topology recovery, and finite elements for the final judgment, including 6th-order torque ripple.

\paragraph{Where surrogate and physics diverge.} In FEA, \Ours{}-seeded search has higher mean power at small budgets, with positive common-seed paired differences whose 95\% CIs span zero, and comparable feasibility at the full budget (Section~\ref{sec:fea}). Power carries over from the surrogate to FEA, whereas 6th-order ripple does not, and torque is overpredicted by 9 and 7~Nm in the two arms (Supplementary Table~\ref{tab:fea_transfer}). In the 107-point set at 208 evaluations, at least 47 of the 54 screened and fully solved designs in each arm met each of the torque, power, $r_{12}$, and $F_r$ limits. In contrast, the surrogate predicted every design in both arms to meet the $r_6$ limit, yet only 19/54 MAGPIE-PSO and 19/54 PM4LOCK-PSO designs met it in FEA (14/54 and 15/54 met all five requirements). Predicted and FEA $r_6$ were nearly uncorrelated in both arms ($r=0.13$ and $-0.06$; Supplementary Table~\ref{tab:fea_transfer}). Both arms therefore underpredict $r_6$; the larger offset in MAGPIE-PSO ($-2.2$ vs.\ $-1.9$~Nm at $B=208$, and $-2.0$ vs.\ $-1.3$~Nm across all completed search designs) is consistent with selection optimism~\citep{trabucco2022design}: \Ours{} candidates pass through ladder rounds that keep children with better surrogate scores, whereas the control set is sampled without surrogate guidance. Sparser ripple labels near the generated shapes offer an alternative explanation that these data cannot rule out, and the ladder arms of C1 and C2 were not compared by FEA. Relative to the parents, the recovered \PMfour{} designs of both seeded searches at 208 evaluations have lower mean torque and power and higher mean $r_6$ in FEA (\Ours{}-PSO 326.6~Nm, 178.3~kW, and 8.5~Nm; PM4LOCK-PSO 329.5~Nm, 174.1~kW, and 8.1~Nm; parents 350.5~Nm, 184.8~kW, and 5.7~Nm), with radial force $F_r$ no higher (18.6 and 17.5 vs.\ 19.6~N). Physical compliance must therefore rely on FEA alone. Structurally, in the audited four-magnet \Ours{} children the change from odd to even count moved the centrifugal-stress hot spot from an outer bridge to a $d$-axis rib in 17 of 22. This is a parity-driven load-path shift rather than a uniform stress change, and stress was audited rather than optimized (Section~\ref{sec:fea}).

\subsection{Limitations and future directions}
\paragraph{Limitations.} Four constraints bound these findings. First, Sections~\ref{sec:claim2}--\ref{sec:pso} rely on surrogate predictions, where FEA shows large ripple discrepancies and out-of-fold $r_6$ accuracy on \PMfour{} remains modest ($R^2=0.61$, MAE 1.5~Nm; Table~\ref{tab:surrogate_accuracy}). Second, a 30-seed shuffled-partner check showed no pair-specific gain (Section~\ref{sec:disc:implications}). In FEA (Section~\ref{sec:fea}), the higher row-mean power of MAGPIE-PSO at small budgets corresponds to positive common-seed paired differences whose 95\% CIs span zero, its mean $r_6$ is higher at every budget (paired $+2.5$~Nm, 95\% CI $[+0.7,+4.3]$, at $B=23$), and it has fewer designs meeting all five requirements at $B=23$ to 104. In addition, the 300 chain-metric pairs were also used during method development, bootstrap intervals are uncorrected for multiplicity, and single-cell intervals remain wide (90 seeds per problem on the supply benchmark and downstream search; 30 in the reference-arm runs), so headline claims rest on six-cell pooled contrasts. Third, runs from distinct compute environments are never pooled, and each generator uses its own parent pairs and compute budget, confounding generator and parent-pair effects. Fourth, centrifugal stress was audited under linear-elastic contact modeling rather than optimized, and no audited edit was re-checked electromagnetically (Supplementary Section~\ref{app:stress}).

\paragraph{Future work.} In the two-stage workflow used here, the surrogate handles coarse search and topology recovery, and the final FEA screens $r_6$. Predicting ripple more accurately on generated \PMfour{} rotors would move part of that screen into candidate selection. Adding a validated stress margin to ladder selection and improving count-chain preservation across wider topology gaps (Section~\ref{sec:claim1}) are further natural steps.

\section{Conclusion}
\label{sec:conclusion}

We formulated IPMSM rotor magnet-piece count as a discrete integer code set to the target count at inference, guiding three pretrained generators with \Ours{} toward a missing intermediate topology. On parent pairs excluded from generator training, the ladder achieved the missing count in 86--95\% of intermediate steps where continuous interpolation rarely succeeded, though count order at both ends held less often (16--37\%). On the main supply benchmark, \Ours{} raises surrogate-predicted loss-tolerant supply area over a code-only ladder (C2) by $+0.047$ (95\% CI $[+0.035,+0.059]$) and over a pair-free ladder (C1) by $+0.021$ (95\% CI $[+0.010,+0.033]$), with supply@23 comparable to the latter ($-.004$, 95\% CI $[-.019,+.012]$).

Finite-element checks show higher mean power for \Ours{}-seeded search at small budgets (171.1 versus 158.5~kW at 23 evaluations over all completed designs; paired difference $+6.5$~kW over the 21 common cell--seed pairs, 95\% CI $[-1.6,+16.5]$~kW, which spans zero) and comparable feasibility at the full budget (14/54 versus 15/54 designs meeting all five requirements at 208 evaluations). At 208 evaluations, at least 47 of the 54 screened and fully solved designs in each arm met each of the torque, power, $r_{12}$, and $F_r$ limits, compared with 19 for $r_6$. This supports a two-stage division of labor: the surrogate for coarse search and topology recovery, and final finite-element verification to screen $r_6$ and to check the centrifugal-stress hot spot, which moved to a $d$-axis rib in 17 of 22 audited four-magnet children.

These conclusions rest on surrogate screening and a limited finite-element sample, and a finite-element counterpart of the surrogate-level supply advantage is not yet established. Ripple-aware selection confirmed by FEA and a validated stress margin inside ladder selection are the immediate next steps.

\section*{CRediT authorship contribution statement}
\textbf{Leekyo Jeong:} Conceptualization, Methodology, Software, Validation, Formal analysis, Investigation, Data curation, Visualization, Writing -- original draft. \textbf{Jinseong Han:} Validation, Data curation, Writing -- review \& editing. \textbf{Dongwoo Kim:} Validation, Data curation. \textbf{Kijong Park:} Conceptualization, Project administration, Supervision. \textbf{Namwoo Kang:} Conceptualization, Project administration, Supervision.

\section*{Declaration of competing interest}
The authors declare that they have no known competing financial interests or personal relationships that could have appeared to influence the work reported in this paper.

\section*{Data availability}
The 22{,}344-image generative training corpus combines rotor geometries derived from \citet{shimizu2023automatic} (6{,}734 images) and synthesized shapes including \PMfour{} designs (10{,}800 images), together with 4{,}810 PM3 rotor images from an Ansys Electronics Desktop (AEDT) parametric template (Supplementary Table~\ref{tab:corpus}). Finite-element labels follow the protocol of Section~\ref{sec:problem:data} and Supplementary Section~\ref{app:fea}. The parametric PM3 geometries and all finite-element labels used to train the surrogate are confidential and cannot be shared publicly.

\section*{Declaration of generative AI and AI-assisted technologies in the manuscript preparation process}
During the preparation of this work the authors used generative AI tools (including Anthropic's Claude) to translate native-language drafts into English and to refine academic phrasing. After using these tools, the authors reviewed and edited the content as needed and take full responsibility for the content of the published article.

\section*{Acknowledgements}
This work was supported by grants from the Ministry of Science and ICT (GTL24033-000, N1026002, and RS-2025-25444634), the Ministry of Trade, Industry and Energy (RS-2025-02317327), the Ministry of Oceans and Fisheries (PET0050), Korea Hydro \& Nuclear Power Co., Ltd. (No. 8-Tech-07), and Hyundai Motor Company.

\setlength{\bibsep}{0.5pt}%
\bibliographystyle{elsarticle-harv}
{\small\linespread{1.0}\selectfont\bibliography{references_261218f}\par}

\clearpage
\setcounter{section}{0}
\setcounter{table}{0}
\setcounter{figure}{0}
\setcounter{equation}{0}
\setcounter{algorithm}{0}
\renewcommand{\thesection}{S\arabic{section}}
\renewcommand{\theHsection}{S\arabic{section}}
\renewcommand{\thetable}{S\arabic{table}}
\renewcommand{\theHtable}{S\arabic{table}}
\renewcommand{\thefigure}{S\arabic{figure}}
\renewcommand{\theHfigure}{S\arabic{figure}}
\renewcommand{\theequation}{S\arabic{equation}}
\renewcommand{\theHequation}{S\arabic{equation}}
\begin{center}
{\large\bfseries Supplementary material\par}
\vspace{0.5em}
{MagpieBridge: Multi-topology-aware generative paths for integer-step exploration of interior permanent-magnet synchronous motor designs\par}
\end{center}

\noindent Section, table and figure numbers of the main text are cited without a prefix; those of this Supplementary Material carry the prefix S.

\section{Robustness and additional evidence}
\label{app:robust}

\subsection{Pair selection and ripple judgment}
\label{app:ripple}
\label{app:cond_eval}
On the main supply benchmark (Section~\ref{sec:setup} of the paper), whenever a seed yields at least four qualified PM5 parents and a matching PM3 parent, a deterministic hash picks the PM3 parent and pairs it with a PM5 parent that trades off power against torque (even seeds) or dominates/is dominated in both (odd seeds). Because ripple acts as a hard binary filter whose margin matches surrogate ripple error, physical ripple compliance is established only via finite-element analysis (Section~\ref{sec:fea} of the paper).

\subsection{Magnet-code diagnostic and NFE axis}
\label{app:pisweep}
\paragraph{Magnet-count code fixed on straight-line baselines.}
To isolate the discrete magnet-count code on the main supply benchmark (23 candidates per pair, NFE~4), two straight-line baselines interpolated latents and all seven condition entries linearly or spherically, then overwrote only the three count-code entries with \PMfour{} (no bank pull or shape steering). With the surrogate on 30 seeds per cell (coil sweep; Figure~\ref{fig:refarms} of the paper), locking the count code alone raises six-cell supply@23 from .028 to .561 (linear) and from .033 to .531 (spherical), and supply area from .010 to .263 and from .006 to .238. That single change closes roughly 76\%--81\% of the supply gap and 78\%--86\% of the area gap relative to \Ours{} (.685 and .304). Tables~\ref{tab:code4} and~\ref{tab:code4_contrasts} report the full paired-bootstrap sensitivity sweep using a reduced-label surrogate under both coil-sweep and fixed-coil settings; the ordering is identical, and \Ours{} raises supply@23 over the code-fixed lines by $+.089$ to $+.104$ and supply area by $+.041$ to $+.059$ (95\% CIs in Table~\ref{tab:code4_contrasts}).

\begin{table}[tbp]
\centering
\caption{Straight-line baselines with and without count-code locking versus \Ours{} (reduced-label surrogate; Section~\ref{app:surrogate}).}
\label{tab:code4}
\scriptsize
\begin{tabular}{lcc}
\toprule
Arm & Supply@23 & Loss-tolerant supply area \\
\midrule
Linear interpolation & .017 [.000, .039] & .0010 [.0000, .0025] \\
Linear interpolation, code fixed & .592 [.519, .661] & .2488 [.2110, .2869] \\
Spherical interpolation & .022 [.006, .044] & .0033 [.0000, .0095] \\
Spherical interpolation, code fixed & .600 [.533, .667] & .2573 [.2188, .2960] \\
\Ours{} & .696 [.631, .758] & .3075 [.2712, .3440] \\
\bottomrule
\end{tabular}

\par\smallskip\parbox{0.95\linewidth}{\footnotesize\linespread{1}\selectfont Note: six-cell means and 95\% seed-bootstrap CIs (coil sweep, NFE~4). Six-cell means with the main surrogate appear in Figure~\ref{fig:refarms} of the paper.}
\end{table}

\begin{table}[tbp]
\centering
\caption{Paired differences for code-fixed straight-line baselines (reduced-label surrogate; Section~\ref{app:surrogate}).}
\label{tab:code4_contrasts}
\scriptsize
\setlength{\tabcolsep}{3pt}
\resizebox{\linewidth}{!}{%
\begin{tabular}{lcccc}
\toprule
 & \multicolumn{2}{c}{Coil sweep} & \multicolumn{2}{c}{Fixed coil} \\
\cmidrule(lr){2-3}\cmidrule(lr){4-5}
Difference & Supply@23 & Loss-tolerant supply area & Supply@23 & Loss-tolerant supply area \\
\midrule
Linear, code fixed minus unmodified & $+.575$ [$+.503$, $+.644$] \{6/0\} & $+.2478$ [$+.2099$, $+.2855$] \{6/0\} & $+.550$ [$+.478$, $+.622$] \{6/0\} & $+.2205$ [$+.1849$, $+.2570$] \{6/0\} \\
Spherical, code fixed minus unmodified & $+.578$ [$+.506$, $+.644$] \{6/0\} & $+.2540$ [$+.2148$, $+.2937$] \{6/0\} & $+.550$ [$+.478$, $+.622$] \{6/0\} & $+.2179$ [$+.1812$, $+.2563$] \{6/0\} \\
Linear, code fixed minus \Ours{} & $-.104$ [$-.153$, $-.060$] \{0/6\} & $-.0587$ [$-.0882$, $-.0302$] \{0/6\} & $-.094$ [$-.147$, $-.044$] \{1/5\} & $-.0409$ [$-.0690$, $-.0136$] \{0/6\} \\
Spherical, code fixed minus \Ours{} & $-.096$ [$-.143$, $-.050$] \{1/5\} & $-.0502$ [$-.0791$, $-.0226$] \{0/6\} & $-.089$ [$-.142$, $-.039$] \{1/4\} & $-.0409$ [$-.0699$, $-.0130$] \{1/5\} \\
\bottomrule
\end{tabular}%
}

\par\smallskip\parbox{0.95\linewidth}{\footnotesize\linespread{1}\selectfont Note: six-cell means, 95\% bootstrap CIs, and \{positive/negative\} cell counts; settings match Table~\ref{tab:code4}.}
\end{table}

\paragraph{Function-evaluation sweep.}
Table~\ref{tab:nfe_supply} repeats the main supply comparison across 4--64 function evaluations on the same parent pairs (30 seeds per cell). This sweep uses the first 30 seeds per cell (supply@23 ceiling .756) and a different GPU model; its NFE~4 row therefore differs from Table~\ref{tab:area} of the paper. \Ours{} raises area over PM4LOCK-L by $+.042$ to $+.052$ and supply@23 by $+.061$ to $+.078$ at every NFE (95\% CIs in Table~\ref{tab:nfe_supply}). Against LAD (C1), \Ours{} raises area by $+.031$ (95\% CI $[+.010,+.051]$) at NFE~8; at the other NFE values the point estimates are positive ($+.005$ to $+.017$) with CIs spanning zero, and supply@23 never exceeds LAD. Averaged across all five NFE values (carrying each pair's five values through the bootstrap), C1 is $+.015$ (95\% CI $[-.001,+.030]$) in area and $-.009$ (95\% CI $[-.028,+.008]$) in supply@23, whereas against PM4LOCK-L (C2) \Ours{} raises area by $+.046$ (95\% CI $[+.029,+.063]$) and supply@23 by $+.069$ (95\% CI $[+.044,+.094]$). Because all five NFE runs reuse the same parent pairs, they are not independent replications; the pooled summary is an additional check. The supply area of \Ours{} differs between NFE~64 and NFE~4 by $+.011$ (95\% CI $[-.009,+.029]$), which spans zero.

\begin{table}[tbp]
\centering
\caption{Supply@23 and contrasts across NFE~4--64 (surrogate predictions, 30 seeds per cell).}
\label{tab:nfe_supply}
\scriptsize
\setlength{\tabcolsep}{3pt}
\resizebox{\linewidth}{!}{%
\begin{tabular}{rcccccc}
\toprule
 & \multicolumn{3}{c}{Supply@23} & \multicolumn{2}{c}{Area difference} & \multicolumn{1}{c}{Supply difference} \\
\cmidrule(lr){2-4}\cmidrule(lr){5-6}\cmidrule(lr){7-7}
NFE & \Ours{} & \OursZero{} & LAD & minus LAD (C1) & minus PM4LOCK-L (C2) & minus PM4LOCK-L \\
\midrule
 4 & .685 & .649 & .707 & $+.013$ [$-.007$, $+.033$] & $+.052$ [$+.030$, $+.075$] & $+.064$ [$+.029$, $+.100$] \\
 8 & .689 & -- & .696 & $+.031$ [$+.010$, $+.051$] & $+.045$ [$+.026$, $+.066$] & $+.067$ [$+.033$, $+.101$] \\
16 & .714 & -- & .717 & $+.017$ [$-.003$, $+.036$] & $+.042$ [$+.021$, $+.064$] & $+.075$ [$+.044$, $+.107$] \\
32 & .699 & -- & .706 & $+.008$ [$-.011$, $+.027$] & $+.046$ [$+.023$, $+.069$] & $+.078$ [$+.044$, $+.114$] \\
64 & .700 & -- & .708 & $+.005$ [$-.016$, $+.025$] & $+.044$ [$+.021$, $+.067$] & $+.061$ [$+.032$, $+.094$] \\
\bottomrule
\end{tabular}%
}

\par\smallskip\parbox{0.95\linewidth}{\footnotesize\linespread{1}\selectfont Note: six-cell means and 95\% seed-bootstrap CIs (first 30 seeds per cell, unacquired seeds scored as zero, coil sweep; run on a different GPU model from Table~\ref{tab:area} of the paper). \OursZero{} was evaluated at NFE~4 only (--).}
\end{table}

\begin{table}[tbp]
\centering
\caption{Per-cell loss-tolerant supply area, supply@23, and paired contrasts behind Table~\ref{tab:area} of the paper.}
\label{tab:area_cells}
\scriptsize
\setlength{\tabcolsep}{3pt}
\resizebox{\linewidth}{!}{%
\begin{tabular}{lcccc}
\toprule
Setting & \Ours{} & \OursZero{} & LAD & PM4LOCK-L \\
\midrule
\multicolumn{5}{l}{\textit{Loss-tolerant supply area}} \\
\PT{}, Token & .302 [.247, .356] & .288 [.234, .341] & .273 [.217, .329] & .244 [.193, .296] \\
\PT{}, Latent & .295 [.241, .349] & .286 [.234, .339] & .293 [.239, .347] & .248 [.198, .299] \\
\PT{}, Pixel & .322 [.270, .374] & .311 [.258, .362] & .311 [.259, .361] & .271 [.221, .320] \\
\PTM{}, Token & .264 [.209, .321] & .265 [.211, .319] & .239 [.189, .290] & .220 [.170, .271] \\
\PTM{}, Latent & .210 [.167, .254] & .195 [.152, .239] & .202 [.158, .247] & .163 [.124, .204] \\
\PTM{}, Pixel & .306 [.252, .361] & .310 [.254, .367] & .253 [.204, .303] & .271 [.217, .327] \\
\midrule
\multicolumn{5}{l}{\textit{Supply@23}} \\
\PT{}, Token & .625 [.525, .722] & .578 [.481, .675] & .583 [.483, .683] & .533 [.439, .628] \\
\PT{}, Latent & .689 [.594, .778] & .672 [.578, .761] & .736 [.644, .819] & .664 [.567, .753] \\
\PT{}, Pixel & .672 [.578, .767] & .639 [.544, .728] & .675 [.581, .767] & .600 [.506, .689] \\
\PTM{}, Token & .583 [.489, .678] & .542 [.450, .633] & .597 [.500, .689] & .536 [.442, .631] \\
\PTM{}, Latent & .608 [.514, .703] & .567 [.472, .661] & .633 [.539, .722] & .564 [.469, .656] \\
\PTM{}, Pixel & .656 [.564, .744] & .619 [.525, .711] & .633 [.539, .728] & .581 [.486, .675] \\
\bottomrule
\end{tabular}}

\vspace{1ex}
\begin{tabular}{lcc}
\toprule
Setting & C2 (\Ours{}$-$PM4LOCK-L) & C1 (\Ours{}$-$LAD) \\
\midrule
\multicolumn{3}{l}{\textit{Loss-tolerant supply area}} \\
\PT{}, Token & \textbf{+.058 [+.021, +.097]} & +.029 [$-$.001, +.060] \\
\PT{}, Latent & \textbf{+.047 [+.021, +.072]} & +.002 [$-$.027, +.031] \\
\PT{}, Pixel & \textbf{+.051 [+.028, +.077]} & +.011 [$-$.013, +.037] \\
\PTM{}, Token & \textbf{+.044 [+.009, +.081]} & +.025 [$-$.007, +.058] \\
\PTM{}, Latent & \textbf{+.048 [+.024, +.074]} & +.008 [$-$.012, +.029] \\
\PTM{}, Pixel & \textbf{+.035 [+.008, +.064]} & \textbf{+.053 [+.023, +.086]} \\
\midrule
\multicolumn{3}{l}{\textit{Supply@23}} \\
\PT{}, Token & \textbf{+.092 [+.050, +.142]} & \textbf{+.042 [+.008, +.081]} \\
\PT{}, Latent & +.025 [$-$.011, +.061] & \textbf{$-$.047 [$-$.094, $-$.006]} \\
\PT{}, Pixel & \textbf{+.072 [+.039, +.117]} & $-$.003 [$-$.019, +.014] \\
\PTM{}, Token & +.047 [$-$.006, +.103] & $-$.014 [$-$.053, +.028] \\
\PTM{}, Latent & +.044 [$-$.008, +.097] & $-$.025 [$-$.078, +.025] \\
\PTM{}, Pixel & \textbf{+.075 [+.031, +.125]} & +.022 [$-$.011, +.058] \\
\bottomrule
\end{tabular}

\par\smallskip\parbox{0.95\linewidth}{\footnotesize\linespread{1}\selectfont Note: includes \OursZero{}; 90 seeds per cell (unacquired seeds scored as zero), coil sweep, NFE~4, surrogate predictions. 95\% bootstrap CIs shown; bold: CI excludes zero.}
\end{table}

\subsection{Bank-pull weight}
\label{app:bankpull}
The bank-pull weight was selected during method development using a reduced-label surrogate and held fixed at $\pi=0.50$ for all main evaluations without further tuning; Tables~\ref{tab:pi_supply} and~\ref{tab:pi_chain} report the $\pi$ sweep under that reduced-label surrogate. On the supply benchmark, supply@23 and the number of qualified candidates rise with $\pi$, while six-cell area stays within .004 from $\pi=0$ to $0.75$ and drops at $\pi=1.0$. On chain metrics, pixel-generator realization rises with $\pi$, while partner-specificity estimates shrink from $\pi=0$ to $\pi=1.0$ across all three generators. Thus $\pi=0.50$ sits at a balanced operating point rather than the extreme of either sweep. Table~\ref{tab:pi_supplyk} tracks supply@$k$ as candidate count grows: with the main surrogate, the gap between \Ours{} and \OursZero{} is largest at small $k$, and \Ours{} already reaches \OursZero{}'s 23-candidate supply with 16 candidates (.606 versus .603). Paired 95\% CIs of the supply@23($\lambda$) difference between the two exclude zero only at $\lambda\ge 8.6$. A check of code-fixed straight lines (Tables~\ref{tab:code4} and~\ref{tab:code4_contrasts}) showed the same ordering (paired differences and 95\% CIs in Table~\ref{tab:code4_contrasts}).

\begin{table}[tbp]
\centering\footnotesize
\caption{Main supply measures across bank-pull weight $\pi$ (reduced-label surrogate; Section~\ref{app:surrogate}; 30 seeds per cell).}
\label{tab:pi_supply}
\resizebox{\linewidth}{!}{%
\begin{tabular}{lccccc}
\toprule
Measure & $\pi=0$ & $0.25$ & $0.50$ & $0.75$ & $1.0$ \\
\midrule
Supply@23 & \begin{tabular}[t]{@{}c@{}}.682\\{\scriptsize[.617, .747]}\end{tabular} & \begin{tabular}[t]{@{}c@{}}.688\\{\scriptsize[.625, .750]}\end{tabular} & \begin{tabular}[t]{@{}c@{}}.696\\{\scriptsize[.632, .760]}\end{tabular} & \begin{tabular}[t]{@{}c@{}}.717\\{\scriptsize[.653, .781]}\end{tabular} & \begin{tabular}[t]{@{}c@{}}.717\\{\scriptsize[.653, .781]}\end{tabular} \\
Loss-tolerant supply area & \begin{tabular}[t]{@{}c@{}}.304\\{\scriptsize[.268, .340]}\end{tabular} & \begin{tabular}[t]{@{}c@{}}.305\\{\scriptsize[.268, .343]}\end{tabular} & \begin{tabular}[t]{@{}c@{}}.307\\{\scriptsize[.271, .343]}\end{tabular} & \begin{tabular}[t]{@{}c@{}}.305\\{\scriptsize[.269, .341]}\end{tabular} & \begin{tabular}[t]{@{}c@{}}.292\\{\scriptsize[.255, .328]}\end{tabular} \\
Qualified candidates (of 23) & \begin{tabular}[t]{@{}c@{}}12.49\\{\scriptsize[11.22, 13.71]}\end{tabular} & \begin{tabular}[t]{@{}c@{}}13.37\\{\scriptsize[12.07, 14.61]}\end{tabular} & \begin{tabular}[t]{@{}c@{}}13.97\\{\scriptsize[12.66, 15.22]}\end{tabular} & \begin{tabular}[t]{@{}c@{}}14.35\\{\scriptsize[13.04, 15.60]}\end{tabular} & \begin{tabular}[t]{@{}c@{}}14.52\\{\scriptsize[13.20, 15.78]}\end{tabular} \\
\bottomrule
\end{tabular}}

\par\smallskip\parbox{0.95\linewidth}{\footnotesize\linespread{1}\selectfont Note: six-cell means with 95\% seed-bootstrap CIs (NFE~4, coil sweep). $\pi=0$ is \OursZero{} and $\pi=0.50$ is \Ours{}. Qualified candidates count how many of a pair's 23 candidates qualify for at least one parent.}
\end{table}

\begin{table}[tbp]
\centering\scriptsize
\setlength{\tabcolsep}{4pt}
\caption{Chain measures across bank-pull weight $\pi$ (300 PM3$\times$PM5 pairs excluded from generator training, NFE~4).}
\label{tab:pi_chain}
\resizebox{\linewidth}{!}{%
\begin{tabular}{lccccc}
\toprule
Measure & $\pi=0$ & $0.25$ & $0.50$ & $0.75$ & $1.0$ \\
\midrule
\multicolumn{6}{l}{\textit{Token}} \\
Intermediate hit & \begin{tabular}[t]{@{}c@{}}.976\\{\scriptsize[.966, .984]}\end{tabular} & \begin{tabular}[t]{@{}c@{}}.988\\{\scriptsize[.982, .993]}\end{tabular} & \begin{tabular}[t]{@{}c@{}}.994\\{\scriptsize[.989, .998]}\end{tabular} & \begin{tabular}[t]{@{}c@{}}.997\\{\scriptsize[.994, .999]}\end{tabular} & \begin{tabular}[t]{@{}c@{}}.997\\{\scriptsize[.993, .999]}\end{tabular} \\
Chain realization & \begin{tabular}[t]{@{}c@{}}.933\\{\scriptsize[.919, .947]}\end{tabular} & \begin{tabular}[t]{@{}c@{}}.943\\{\scriptsize[.930, .956]}\end{tabular} & \begin{tabular}[t]{@{}c@{}}.946\\{\scriptsize[.933, .958]}\end{tabular} & \begin{tabular}[t]{@{}c@{}}.938\\{\scriptsize[.924, .951]}\end{tabular} & \begin{tabular}[t]{@{}c@{}}.934\\{\scriptsize[.921, .948]}\end{tabular} \\
S-cnt & \begin{tabular}[t]{@{}c@{}}.443\\{\scriptsize[.414, .472]}\end{tabular} & \begin{tabular}[t]{@{}c@{}}.449\\{\scriptsize[.422, .477]}\end{tabular} & \begin{tabular}[t]{@{}c@{}}.459\\{\scriptsize[.429, .489]}\end{tabular} & \begin{tabular}[t]{@{}c@{}}.438\\{\scriptsize[.411, .466]}\end{tabular} & \begin{tabular}[t]{@{}c@{}}.414\\{\scriptsize[.387, .442]}\end{tabular} \\
Reach & \begin{tabular}[t]{@{}c@{}}.957\\{\scriptsize[.946, .967]}\end{tabular} & \begin{tabular}[t]{@{}c@{}}.955\\{\scriptsize[.943, .966]}\end{tabular} & \begin{tabular}[t]{@{}c@{}}.952\\{\scriptsize[.939, .963]}\end{tabular} & \begin{tabular}[t]{@{}c@{}}.941\\{\scriptsize[.927, .953]}\end{tabular} & \begin{tabular}[t]{@{}c@{}}.938\\{\scriptsize[.924, .951]}\end{tabular} \\
Partner specificity & \begin{tabular}[t]{@{}c@{}}.0051\\{\scriptsize[.0016, .0089]}\end{tabular} & \begin{tabular}[t]{@{}c@{}}.0051\\{\scriptsize[.0014, .0090]}\end{tabular} & \begin{tabular}[t]{@{}c@{}}.0028\\{\scriptsize[$-$.0005, .0062]}\end{tabular} & \begin{tabular}[t]{@{}c@{}}.0034\\{\scriptsize[.0002, .0067]}\end{tabular} & \begin{tabular}[t]{@{}c@{}}.0022\\{\scriptsize[$-$.0010, .0056]}\end{tabular} \\
\addlinespace[3pt]
\multicolumn{6}{l}{\textit{Latent}} \\
Intermediate hit & \begin{tabular}[t]{@{}c@{}}.890\\{\scriptsize[.874, .906]}\end{tabular} & \begin{tabular}[t]{@{}c@{}}.897\\{\scriptsize[.881, .913]}\end{tabular} & \begin{tabular}[t]{@{}c@{}}.893\\{\scriptsize[.877, .909]}\end{tabular} & \begin{tabular}[t]{@{}c@{}}.900\\{\scriptsize[.884, .915]}\end{tabular} & \begin{tabular}[t]{@{}c@{}}.907\\{\scriptsize[.892, .922]}\end{tabular} \\
Chain realization & \begin{tabular}[t]{@{}c@{}}.848\\{\scriptsize[.830, .867]}\end{tabular} & \begin{tabular}[t]{@{}c@{}}.854\\{\scriptsize[.834, .873]}\end{tabular} & \begin{tabular}[t]{@{}c@{}}.850\\{\scriptsize[.831, .869]}\end{tabular} & \begin{tabular}[t]{@{}c@{}}.858\\{\scriptsize[.840, .876]}\end{tabular} & \begin{tabular}[t]{@{}c@{}}.874\\{\scriptsize[.857, .891]}\end{tabular} \\
S-cnt & \begin{tabular}[t]{@{}c@{}}.381\\{\scriptsize[.358, .405]}\end{tabular} & \begin{tabular}[t]{@{}c@{}}.376\\{\scriptsize[.352, .400]}\end{tabular} & \begin{tabular}[t]{@{}c@{}}.378\\{\scriptsize[.353, .403]}\end{tabular} & \begin{tabular}[t]{@{}c@{}}.392\\{\scriptsize[.368, .416]}\end{tabular} & \begin{tabular}[t]{@{}c@{}}.397\\{\scriptsize[.374, .422]}\end{tabular} \\
Reach & \begin{tabular}[t]{@{}c@{}}.953\\{\scriptsize[.943, .963]}\end{tabular} & \begin{tabular}[t]{@{}c@{}}.953\\{\scriptsize[.942, .963]}\end{tabular} & \begin{tabular}[t]{@{}c@{}}.952\\{\scriptsize[.941, .962]}\end{tabular} & \begin{tabular}[t]{@{}c@{}}.948\\{\scriptsize[.938, .958]}\end{tabular} & \begin{tabular}[t]{@{}c@{}}.958\\{\scriptsize[.948, .967]}\end{tabular} \\
Partner specificity & \begin{tabular}[t]{@{}c@{}}.0056\\{\scriptsize[.0016, .0098]}\end{tabular} & \begin{tabular}[t]{@{}c@{}}.0030\\{\scriptsize[$-$.0009, .0070]}\end{tabular} & \begin{tabular}[t]{@{}c@{}}.0031\\{\scriptsize[$-$.0008, .0069]}\end{tabular} & \begin{tabular}[t]{@{}c@{}}.0023\\{\scriptsize[$-$.0015, .0059]}\end{tabular} & \begin{tabular}[t]{@{}c@{}}.0014\\{\scriptsize[$-$.0019, .0044]}\end{tabular} \\
\addlinespace[3pt]
\multicolumn{6}{l}{\textit{Pixel}} \\
Intermediate hit & \begin{tabular}[t]{@{}c@{}}.878\\{\scriptsize[.856, .899]}\end{tabular} & \begin{tabular}[t]{@{}c@{}}.913\\{\scriptsize[.894, .931]}\end{tabular} & \begin{tabular}[t]{@{}c@{}}.948\\{\scriptsize[.934, .962]}\end{tabular} & \begin{tabular}[t]{@{}c@{}}.980\\{\scriptsize[.971, .988]}\end{tabular} & \begin{tabular}[t]{@{}c@{}}.994\\{\scriptsize[.990, .998]}\end{tabular} \\
Chain realization & \begin{tabular}[t]{@{}c@{}}.876\\{\scriptsize[.854, .898]}\end{tabular} & \begin{tabular}[t]{@{}c@{}}.912\\{\scriptsize[.893, .930]}\end{tabular} & \begin{tabular}[t]{@{}c@{}}.947\\{\scriptsize[.932, .961]}\end{tabular} & \begin{tabular}[t]{@{}c@{}}.979\\{\scriptsize[.970, .987]}\end{tabular} & \begin{tabular}[t]{@{}c@{}}.994\\{\scriptsize[.989, .998]}\end{tabular} \\
S-cnt & \begin{tabular}[t]{@{}c@{}}.501\\{\scriptsize[.469, .532]}\end{tabular} & \begin{tabular}[t]{@{}c@{}}.546\\{\scriptsize[.514, .577]}\end{tabular} & \begin{tabular}[t]{@{}c@{}}.586\\{\scriptsize[.555, .616]}\end{tabular} & \begin{tabular}[t]{@{}c@{}}.613\\{\scriptsize[.585, .642]}\end{tabular} & \begin{tabular}[t]{@{}c@{}}.637\\{\scriptsize[.608, .666]}\end{tabular} \\
Reach & \begin{tabular}[t]{@{}c@{}}.998\\{\scriptsize[.996, 1.000]}\end{tabular} & \begin{tabular}[t]{@{}c@{}}.999\\{\scriptsize[.997, 1.000]}\end{tabular} & \begin{tabular}[t]{@{}c@{}}.998\\{\scriptsize[.996, 1.000]}\end{tabular} & \begin{tabular}[t]{@{}c@{}}.999\\{\scriptsize[.997, 1.000]}\end{tabular} & \begin{tabular}[t]{@{}c@{}}.999\\{\scriptsize[.998, 1.000]}\end{tabular} \\
Partner specificity & \begin{tabular}[t]{@{}c@{}}.0052\\{\scriptsize[.0014, .0089]}\end{tabular} & \begin{tabular}[t]{@{}c@{}}.0050\\{\scriptsize[.0017, .0084]}\end{tabular} & \begin{tabular}[t]{@{}c@{}}.0046\\{\scriptsize[.0010, .0082]}\end{tabular} & \begin{tabular}[t]{@{}c@{}}.0046\\{\scriptsize[.0015, .0076]}\end{tabular} & \begin{tabular}[t]{@{}c@{}}.0026\\{\scriptsize[$-$.0006, .0058]}\end{tabular} \\
\bottomrule
\end{tabular}}

\par\smallskip\parbox{0.95\linewidth}{\footnotesize\linespread{1}\selectfont Note: reduced-label surrogate (Section~\ref{app:surrogate}) for candidate selection, three repeats, 95\% bootstrap CIs. Measure definitions match Table~\ref{tab:chain} of the paper and Table~\ref{tab:chain_card}.}
\end{table}

\begin{table}[tbp]
\centering\footnotesize
\caption{Supply@$k$ by candidate count $k$ (surrogate predictions, 90 seeds per cell, six-cell means).}
\label{tab:pi_supplyk}
\setlength{\tabcolsep}{4pt}
\begin{tabular}{cccccc}
\toprule
$k$ & \Ours{} & \OursZero{} & LAD & PM4LOCK-L & \Ours{} $-$ \OursZero{} \\
\midrule
1 & .194 & .142 & .212 & .094 & +.052 \\
4 & .357 & .287 & .381 & .228 & +.071 [+.048, +.094] \\
7 & .441 & .347 & .442 & .288 & +.094 \\
12 & .485 & .411 & .487 & .334 & +.074 \\
16 & .606 & .557 & .617 & .520 & +.049 \\
23 & .639 & .603 & .643 & .580 & +.036 [+.021, +.052] \\
\bottomrule
\end{tabular}

\par\smallskip\parbox{0.95\linewidth}{\footnotesize\linespread{1}\selectfont Note: NFE~4, coil sweep; share of reference parents supplied within the first $k$ candidates of the pair pool (the first 12 come from the PM3 parent end). 95\% CIs are shown at $k=4$ and $23$.}
\end{table}

\subsection{Reference arms and supply curves}
\label{app:refarms}
\label{app:psosupply}
\begin{figure}[tbp]
\centering
\includegraphics[width=\linewidth]{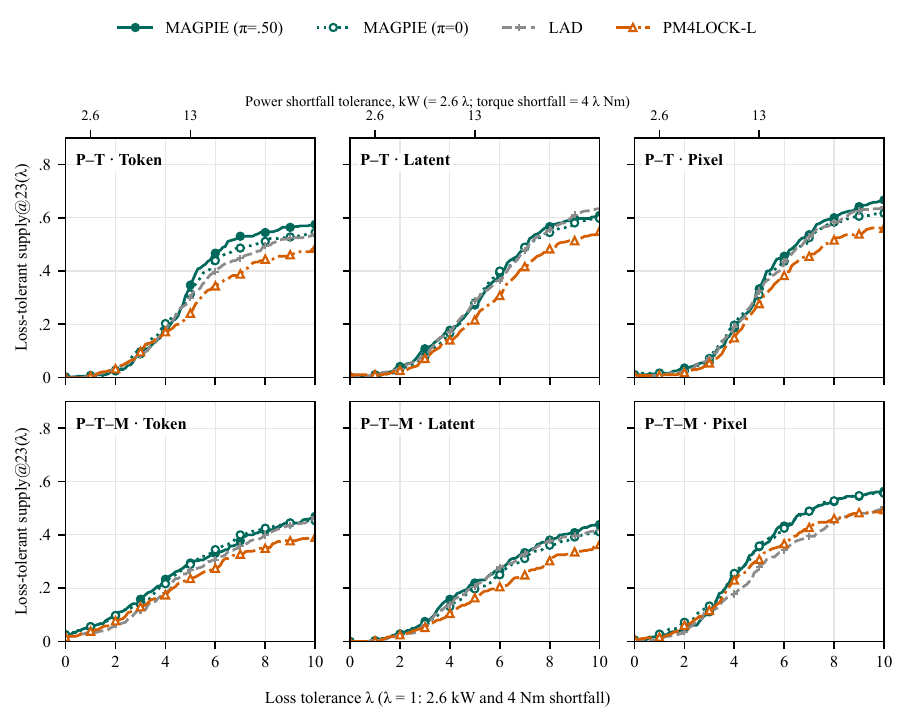}
\caption{Loss-tolerant supply curves supply@23($\lambda$) across all six cells at NFE~4 (surrogate predictions, 90 seeds per cell; $\lambda=1$ equals 2.6~kW and 4~Nm shortfall).}
\label{fig:area_old}
\end{figure}

\begin{figure}[tbp]
\centering
\includegraphics[width=\linewidth]{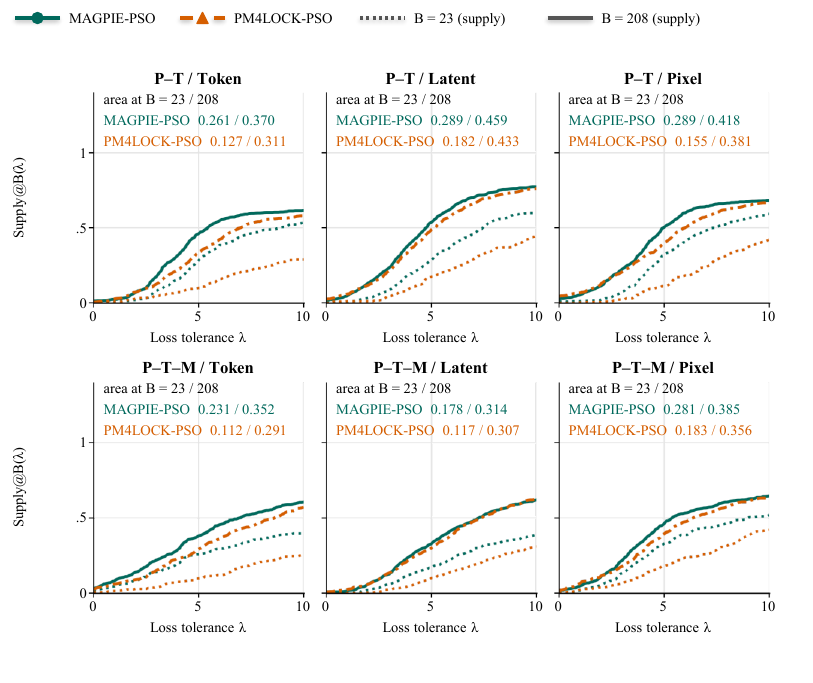}
\caption{Supply curves supply@$B$($\lambda$) of MAGPIE-PSO and PM4LOCK-PSO at $B=23$ and $208$ (surrogate predictions, 90 seeds per cell; numbers give supply areas).}
\label{fig:pso_supply_curves_s}
\end{figure}

Figure~\ref{fig:refarms} of the paper compares \Ours{} against external reference arms under the surrogate on the main supply benchmark (30 seeds per cell, NFE~4, fixed-coil and $5\times 5$ coil-sweep conditions):
\begin{itemize}
\item \emph{Diffusion crossover adaptation} (Kumada et al., 2026): recombines paired parents via noise-sequence interpolation ($\eta=1$, $N=4$ steps, averaged over three independent noise repeats), setting count codes to \PMfour{} and moving shape entries by $\beta=0.25$ toward the nearest \PMfour{} reference design (23 candidates per pair).
\item \emph{DiffEvo adaptation} (Zhang et al., 2025): runs four evolutionary generations ($6+6+6+5=23$ candidates; 12 from end~A, 11 from end~B) over normalized start latents and shape entries with count codes locked to \PMfour{}. It starts from six spherically interpolated states ($\alpha_t\in\{0.20,0.50,0.80,0.95\}$, random 2-D projection) and uses the selection-fold fitness $J$ of the surrogate.
\item \emph{Wasserstein crossover} (Kii et al., 2026): applies image-space optimal-transport interpolation followed by inversion and regeneration on the token generator, yielding 0 valid \PMfour{} designs out of 2{,}070 candidates (on a parent set from a reduced-label surrogate).
\end{itemize}
Supplementary Figures~\ref{fig:area_old} and~\ref{fig:pso_supply_curves_s} show the underlying supply@23($\lambda$) and downstream PSO supply@$B$($\lambda$) curves across all six cells.

\subsection{Chain-metric detail}
\label{app:chain_detail}
\paragraph{Full chain-metric breakdown.}
Table~\ref{tab:chain_card} reports the additional ladder measures omitted from Table~\ref{tab:chain} of the paper: intermediate hit (planned intermediate magnet-count bin reached), chain realization (intermediate hit plus a valid final candidate), final-target reach, and mask IoU across chain junctions (parent--child and child--final). Note that intermediate hit tracks the planned bin rather than the raw fraction of four-magnet children (Middle-step PM4 in Table~\ref{tab:chain}), so the two values differ. On the pixel generator, both \Ours{} (.955 and .954) and \OursZero{} (.879 and .878) trail LAD (.993 and .992) on intermediate hit and chain realization; on token and latent generators all three ladder arms sit close together. Child--final IoU is highest for \OursZero{} and lowest for LAD across all three generators.

\begin{table}[tbp]
\centering
\caption{Full chain-metric breakdown for the ladder family (300 PM3$\times$PM5 pairs excluded from generator training, 3 repeats, NFE~4).}
\label{tab:chain_card}
\scriptsize
\setlength{\tabcolsep}{2.5pt}
\resizebox{\linewidth}{!}{%
\begin{tabular}{llccccccc}
\toprule
Generator & Arm & \begin{tabular}[b]{@{}c@{}}Intermediate\\hit\end{tabular} & \begin{tabular}[b]{@{}c@{}}Chain\\realization\end{tabular} & S-cnt & Reach & \begin{tabular}[b]{@{}c@{}}IoU\\parent--child\end{tabular} & \begin{tabular}[b]{@{}c@{}}IoU\\child--final\end{tabular} \\
\midrule
Token & \OursZero{} & .977 [.967, .985] & .933 [.920, .946] & .445 [.416, .474] & .956 [.944, .966] & .259 [.247, .271] & .381 [.375, .387] \\
Token & \Ours{} & .994 [.990, .998] & .941 [.928, .953] & .457 [.427, .486] & .946 [.934, .958] & .264 [.251, .276] & .376 [.370, .383] \\
Token & LAD & 1.000 [1.000, 1.000] & .935 [.921, .949] & .419 [.393, .446] & .935 [.921, .949] & .273 [.261, .285] & .370 [.363, .377] \\
\midrule
Latent & \OursZero{} & .890 [.874, .905] & .848 [.829, .866] & .385 [.361, .409] & .953 [.942, .963] & .274 [.265, .283] & .381 [.373, .389] \\
Latent & \Ours{} & .894 [.878, .910] & .853 [.834, .871] & .386 [.361, .412] & .953 [.942, .963] & .277 [.267, .286] & .373 [.365, .380] \\
Latent & LAD & .905 [.891, .919] & .868 [.851, .885] & .378 [.352, .405] & .954 [.945, .964] & .280 [.270, .289] & .360 [.353, .367] \\
\midrule
Pixel & \OursZero{} & .879 [.858, .901] & .878 [.857, .900] & .519 [.488, .551] & .999 [.997, 1.000] & .281 [.269, .292] & .393 [.385, .401] \\
Pixel & \Ours{} & .955 [.942, .967] & .954 [.941, .966] & .601 [.572, .631] & .999 [.997, 1.000] & .278 [.266, .289] & .379 [.372, .385] \\
Pixel & LAD & .993 [.989, .996] & .992 [.987, .996] & .617 [.588, .646] & .999 [.997, 1.000] & .286 [.274, .299] & .378 [.371, .384] \\
\bottomrule
\end{tabular}%
}

\par\smallskip\parbox{0.95\linewidth}{\footnotesize\linespread{1}\selectfont Note: means over two ends and three repeats with pair-clustered 95\% bootstrap CIs (denominator 300; generators not pooled; LAD is the pair-free reference). Intermediate hit: planned intermediate bin reached; chain realization: intermediate hit plus valid final candidate; reach: final target reached; IoU: mask overlap at chain junctions. Metrics use geometry only; internal selection uses surrogate predictions.}
\end{table}

\begin{table}[tbp]
\centering\footnotesize
\caption{A-side partner identification rate of the \Ours{} family (300 pairs excluded from generator training, 3 repeats, NFE~4).}
\label{tab:chain_aside}
\begin{tabular}{llcc}
\toprule
Generator & Arm & ID rate, A side [95\% CI] & Chance \\
\midrule
Token & \Ours{} ($\pi{=}0.50$) & 0.336 [0.280, 0.392] & 0.334 \\
Token & \Ours{} ($\pi{=}0$) & 0.364 [0.300, 0.430] & 0.334 \\
Latent & \Ours{} ($\pi{=}0.50$) & 0.397 [0.330, 0.464] & 0.343 \\
Latent & \Ours{} ($\pi{=}0$) & 0.399 [0.328, 0.472] & 0.341 \\
Pixel & \Ours{} ($\pi{=}0.50$) & 0.366 [0.304, 0.429] & 0.337 \\
Pixel & \Ours{} ($\pi{=}0$) & 0.388 [0.320, 0.459] & 0.341 \\
\bottomrule
\end{tabular}

\par\smallskip\parbox{0.95\linewidth}{\footnotesize\linespread{1}\selectfont Note: same benchmark as Table~\ref{tab:chain} of the paper; 95\% cross-bootstrap CIs; chance equals mean $1/\text{set size}$ across sibling sets. Every interval contains chance; LAD is pair-free and at chance.}
\end{table}

\paragraph{Function evaluations and the count gap.}
Table~\ref{tab:chain_nfe} reports count-chain metrics for the token generator across NFE~4--64 on both two-piece gaps (300 PM3$\times$PM5 pairs) and three-piece gaps (150 PM2$\times$PM5 pairs). It compares \Ours{}, LAD, and the mismatched-partner control (replacing the partner with another same-count design at $\pi=0.25$). Because this suite used a reduced-label surrogate, its NFE~4 row differs from Table~\ref{tab:chain_card}. On the two-piece gap, LAD and the mismatched-partner control reuse stored start states across NFE~4, 16, 32, and 64, so NFE rows are not independent replications. As NFE grows, LAD chain realization climbs from .926 to .978 while \Ours{} stays between .946 and .968. Thus \Ours{} raises chain realization over LAD by $+.021$ (95\% CI $[+.008,+.034]$) at NFE~4, the difference has a 95\% CI spanning zero at NFE~8--32, and \Ours{} lowers it by .009 (95\% CI $[-.018,-.001]$) at NFE~64. On the three-piece gap, \Ours{} raises chain realization over LAD by $+.034$ (95\% CI $[+.007,+.061]$) at NFE~8; at NFE~4, 16, and 32 the differences are at most .04 with CIs spanning zero, and \Ours{} is below LAD at NFE~64 (.714 vs.\ .729). Because the sign flips with NFE, we treat this difference as inconsistent. Against the mismatched-partner control on the two-piece gap, \Ours{} raises chain realization by $+.023$ (95\% CI $[+.012,+.034]$) at NFE~8 and S-cnt by $+.022$ (95\% CI $[+.001,+.043]$) at NFE~8 and $+.033$ (95\% CI $[+.012,+.054]$) at NFE~16; most other CIs contain zero. The control uses $\pi=0.25$, whereas \Ours{} uses $\pi=0.50$. Compared with the ladder at the same weight (two-parent target, $\pi=0.25$), the intervals for intermediate hit, chain realization, and S-cnt all contain zero at NFE~4--64 (chain-realization differences $-.007$ to $+.008$), so the exceptions above cannot be attributed to partner information.

\begin{table}[tbp]
\centering
\caption{Count-chain measures across NFE~4--64 for the token generator ($\Delta\text{PM}=2$ and $3$).}
\label{tab:chain_nfe}
\scriptsize
\setlength{\tabcolsep}{3pt}
\begin{tabular}{llcccccc}
\toprule
 & & & \multicolumn{5}{c}{Number of function evaluations} \\
\cmidrule(lr){4-8}
Count gap & Measure & Arm & 4 & 8 & 16 & 32 & 64 \\
\midrule
2 & Intermediate hit & \Ours{} & .994 & .985 & .981 & .977 & .977 \\
 & & LAD & .999 & .994 & .992 & .988 & .986 \\
 & & Mismatched partner & .988 & .971 & .974 & .973 & .969 \\
 & Chain realization & \Ours{} & .946 & .967 & .966 & .967 & .968 \\
 & & LAD & .926 & .971 & .976 & .972 & .978 \\
 & & Mismatched partner & .939 & .944 & .961 & .959 & .961 \\
 & S-cnt & \Ours{} & .459 & .470 & .489 & .472 & .478 \\
 & & LAD & .419 & .476 & .467 & .459 & .459 \\
 & & Mismatched partner & .444 & .448 & .457 & .454 & .460 \\
 & Reach & \Ours{} & .952 & .981 & .984 & .991 & .989 \\
 & & LAD & .927 & .977 & .983 & .986 & .992 \\
 & & Mismatched partner & .951 & .973 & .984 & .984 & .989 \\
\midrule
3 & Intermediate hit & \Ours{} & .916 & .924 & .919 & .921 & .918 \\
 & & LAD & .913 & .919 & .914 & .911 & .923 \\
 & & Mismatched partner & .914 & .910 & .916 & .911 & .913 \\
 & Chain realization & \Ours{} & .702 & .706 & .702 & .706 & .714 \\
 & & LAD & .679 & .671 & .686 & .700 & .729 \\
 & & Mismatched partner & .683 & .713 & .713 & .712 & .722 \\
 & S-cnt & \Ours{} & .293 & .287 & .268 & .294 & .292 \\
 & & LAD & .309 & .304 & .269 & .281 & .296 \\
 & & Mismatched partner & .307 & .290 & .299 & .318 & .319 \\
 & Reach & \Ours{} & .739 & .738 & .740 & .748 & .754 \\
 & & LAD & .723 & .721 & .733 & .748 & .770 \\
 & & Mismatched partner & .724 & .758 & .752 & .758 & .761 \\
\bottomrule
\end{tabular}

\par\smallskip\parbox{0.95\linewidth}{\footnotesize\linespread{1}\selectfont Note: separate suite from Table~\ref{tab:chain_card} (reduced-label surrogate; Section~\ref{app:surrogate}); means over two ends and three repeats (300 pairs for gap 2; 150 for gap 3). For gap 3, intermediate hit requires both intermediate bins to be valid and is not directly comparable with gap 2. Mismatched partner substitutes another same-count design at $\pi=0.25$; selected difference intervals appear in the text.}
\end{table}

\paragraph{Count gap of three at four evaluations, three generators.}
Table~\ref{tab:chain_dpm3} summarizes 150 PM2$\times$PM5 pairs at NFE~4 across all three generators and three straight-line baselines. Across generators, ladder arms achieve chain realization in 60\%--91\% of cases (token .679--.702, latent .888--.907, pixel .602--.617) and S-cnt of .26--.37, whereas straight-line baselines reach at most .49 and .009, respectively. Intermediate hit spans .87--.97 for ladder arms versus .16--.68 for straight lines. Within each generator, ladder arms differ by at most .023 in chain realization; on the token generator, \Ours{} is comparable to LAD in chain realization ($+.023$, 95\% CI $[-.008,+.054]$) and S-cnt ($-.016$, 95\% CI $[-.043,+.012]$). On the pixel generator, both MAGPIE arms trail LAD in intermediate hit (.894 and .871 vs.\ .968), matching the two-piece gap. This suite uses its own pairs and generation environment and is not pooled with the tables above.

\begin{table}[tbp]
\centering
\caption{Chain-metric summary for a three-piece count gap (150 PM2$\times$PM5 pairs, 3 repeats, NFE~4; reduced-label surrogate, Section~\ref{app:surrogate}).}
\label{tab:chain_dpm3}
\scriptsize
\setlength{\tabcolsep}{2.5pt}
\resizebox{\linewidth}{!}{%
\begin{tabular}{llcccc}
\toprule
Generator & Arm & Intermediate hit & Chain realization & S-cnt & Reach \\
\midrule
Token & LAD & .913 [.888, .937] & .679 [.643, .714] & .309 [.276, .343] & .723 [.691, .756] \\
Token & \OursZero{} & .909 [.884, .932] & .684 [.648, .721] & .296 [.263, .330] & .722 [.690, .754] \\
Token & \Ours{} & .916 [.891, .938] & .702 [.669, .736] & .293 [.259, .329] & .739 [.709, .769] \\
Token & Line, noise held & .579 [.544, .613] & .489 [.456, .522] & .002 [.000, .006] & .877 [.859, .893] \\
Token & Line, noise linear & .450 [.419, .481] & .450 [.419, .481] & .006 [.000, .013] & 1.000 [1.000, 1.000] \\
Token & Line, noise spherical & .291 [.259, .323] & .291 [.259, .323] & .004 [.001, .009] & 1.000 [1.000, 1.000] \\
\midrule
Latent & LAD & .908 [.886, .929] & .888 [.863, .911] & .373 [.338, .408] & .984 [.974, .993] \\
Latent & \OursZero{} & .943 [.927, .959] & .907 [.884, .928] & .360 [.321, .399] & .963 [.950, .976] \\
Latent & \Ours{} & .947 [.930, .962] & .900 [.878, .921] & .343 [.309, .378] & .954 [.940, .968] \\
Latent & Line, noise held & .526 [.493, .558] & .444 [.411, .478] & .009 [.003, .016] & .901 [.880, .921] \\
Latent & Line, noise linear & .681 [.647, .716] & .328 [.301, .353] & .006 [.001, .012] & .530 [.519, .542] \\
Latent & Line, noise spherical & .668 [.634, .701] & .448 [.414, .481] & .008 [.002, .016] & .733 [.712, .754] \\
\midrule
Pixel & LAD & .968 [.953, .981] & .617 [.582, .651] & .264 [.229, .302] & .636 [.602, .670] \\
Pixel & \OursZero{} & .871 [.840, .901] & .602 [.564, .640] & .273 [.242, .306] & .640 [.606, .673] \\
Pixel & \Ours{} & .894 [.864, .922] & .614 [.573, .656] & .273 [.242, .306] & .649 [.611, .687] \\
Pixel & Line, noise held & .258 [.221, .294] & .191 [.158, .224] & .000 [.000, .000] & .812 [.782, .841] \\
Pixel & Line, noise linear & .212 [.180, .246] & .212 [.180, .246] & .000 [.000, .000] & .999 [.997, 1.000] \\
Pixel & Line, noise spherical & .157 [.127, .188] & .157 [.127, .188] & .000 [.000, .000] & .997 [.991, 1.000] \\
\bottomrule
\end{tabular}%
}

\par\smallskip\parbox{0.95\linewidth}{\footnotesize\linespread{1}\selectfont Note: means over two ends and three repeats with pair-clustered 95\% bootstrap CIs (single compute environment; surrogate-assisted selection; pair specificity not computed). Intermediate hit requires both intermediate bins (PM3 and PM4) to be valid. Straight-line rows place 23 evenly spaced candidates with linear condition interpolation and latent noise held fixed, interpolated linearly, or interpolated spherically.}
\end{table}

\subsection{Definitions used in the main text}
\label{app:defs}
\paragraph{Image and magnet count.} Each $512\times512$ image represents half of one pole (22.5$^\circ$ of an 8-pole, 132~mm OD rotor) unwrapped in polar coordinates. Rows span radius 25--66~mm (0.080~mm/px), and columns span the half-pole angle with the $d$-axis at column 511 (0.051~mm/px at the outer radius, 0.019~mm/px at the inner); mirroring about the $d$-axis gives a full pole. Magnet count per pole equals twice the number of components $\ge 1{,}227$~px ($\approx 5$~mm$^2$ at the outer radius) minus those touching column 511, so a $d$-axis magnet counts once. The 31-pixel axis gap equals roughly 1.0--1.6~mm across radii 40--66~mm.

\paragraph{Bank and target.} The reference banks hold 100 PM3, 100 \PMfour{}, and 150 PM5 designs kept outside generator training (the \PMfour{} bank uses the same two synthesis recipes as corpus \PMfour{} families). Distances are unnormalized Euclidean distances over the three shape entries (magnet area, dispersion, angular spread), and the bank term is the inverse-distance-weighted mean of the five nearest designs.

\paragraph{Ladder arms.} All ladder arms share the same rounds, noise schedule, and selection score, differing only in shape target: \Ours{} uses the shared two-parent target; \OursZero{} uses the parent midpoint alone; LAD uses the single bank design nearest each end's parent; and PM4LOCK-L holds each parent's shape fixed. In Figure~\ref{fig:parents} of the paper, the one-parent variant blends each parent equally with its own five-design bank term, and the reversed variant shifts the target center half a parent-to-partner step away from the partner. On the chain-metric benchmark, the mismatched-partner control substitutes another non-training parent from the same family at a matched distance.

\paragraph{Shuffled-partner check.} This additional check swaps a pair's shared target with that of another pair sharing the same problem and parent counts (step length within 30\%, different nearest bank design, step-direction cosine $\le 0.9$, closest step length picked). Donor targets come from pairs of either the same generator (first 30 seeds) or the other two generators (drawn from the 90-seed pool). Both comparisons are evaluated on the pairs of the first 30 seeds, with the parents, start states, and generator unchanged (Table~\ref{tab:swap}). Relative to donor targets, the own-pair target gives comparable supply area against same-generator donors ($-.006$, 95\% CI $[-.024,+.010]$) and lowers it by .017 (95\% CI $[-.033,-.0004]$) against other-generator donors; it lowers supply@23 by .032 (95\% CI $[-.058,-.009]$) against same-generator donors and lowers fixed-coil area by .033 (95\% CI $[-.051,-.016]$) against other-generator donors. Because donor targets still point in similar directions (median cosine .83 and .84), arbitrary pairings were not tested; this check also differs from the one-parent control in Figure~\ref{fig:parents}, which drops the second parent entirely.

\begin{table}[htbp]
\centering\footnotesize
\caption{Shuffled-partner check: own-pair target minus donor-pair target (coil sweep, NFE~4, 30 seeds per cell).}
\label{tab:swap}
\setlength{\tabcolsep}{3pt}\resizebox{\linewidth}{!}{\begin{tabular}{lccc}
\toprule
Target taken from & Pairs matched & Loss-tolerant supply area & Supply@23 \\
\midrule
Another pair, same generator & 98 of 136 & $-.006$ [$-.024$, $+.010$] & $-.032$ [$-.058$, $-.009$] \\
Another pair, other generator & 129 of 136 & $-.017$ [$-.033$, $-.0004$] & $-.017$ [$-.046$, $+.012$] \\
\bottomrule
\end{tabular}}

\par\smallskip\parbox{0.95\linewidth}{\footnotesize\linespread{1}\selectfont Note: surrogate predictions, six-cell means over the first 30 of 90 seeds per cell, 95\% seed-bootstrap CIs (uncorrected). Pairs without a donor are omitted from that row; unacquired seeds score zero in both arms.}
\end{table}

\paragraph{Chains.} In a chain of two or three integer steps the consensus target is used at the first step; each later step starts from the valid child of the previous step that overlaps its starting design most and moves toward the nearest bank design of the next count. Parents of the chain-metric benchmark are designs excluded from generator training and have no stored start latent, so their chains start from seeded Gaussian noise. The three straight-line rows of the chain tables interpolate the condition linearly toward the nearest bank design of the final count and differ in the latent (held at the start noise, interpolated linearly, or interpolated spherically).

\paragraph{Selection score and hits.} A candidate is eligible when it has the target count and no fragment. Its score is $J=\min\{(\Delta P+2.6)/2.6,\ (\Delta T+4)/4,\ (L_r-r)/(0.05\,L_r)\}$ over $r\in\{r_6,r_{12},F_r\}$ with limits $L_r$ (and $(0.025-\Delta M/M_p)/0.025$ for \PTM{}), where $\Delta$ is child minus parent. The scales 2.6~kW and 4~Nm are margins at the scale of surrogate noise, not finite-element error. A candidate is a hit for the supply metrics when it meets the rows of Table~\ref{tab:constraints} of the paper; absolute torque and power floors are not applied to children, whose torque and power enter through the parent-relative loss $S$.

\paragraph{Supply metrics.} The 23 pooled candidates of a pair (12 from end~A, 11 from end~B) are scored against each parent in turn and averaged across parents and two noise streams; seeds without a valid pair score zero. Because 385 of 540 seeds yield a pair, six-cell supply@23 cannot exceed .713 (cell ceilings .633, .778, .689, .711, .756, and .711). Four 23-candidate areas appear in the paper under distinct protocols: .283 (Table~\ref{tab:area}, 90 seeds, $5\times 5$ coil sweep), .304 (Figure~\ref{fig:refarms}, 30 seeds, coil sweep), .276 (Figure~\ref{fig:refarms}(a), 30 seeds, parent's fixed coil), and .255 (Figure~\ref{fig:area} at $B=23$, 90 seeds, seeded-search starting pool generated separately and scored at each candidate's own coil).

\paragraph{Preparation cost.} The 46 calls are the surrogate evaluations of the two end ladders. Because the 23 starting candidates are also counted inside $B$, charging all 46 on top of $B$ is conservative.

\paragraph{Finite-element labels.} Maximum torque and the ripple amplitudes $r_6$ and $r_{12}$ refer to 4000~rpm (ripple at the minimum-current 300~Nm point), maximum power to 9000~rpm, and $F_r$ to 8000~rpm at 140~kW; ripple is undefined below 300~Nm and $F_r$ when 140~kW cannot be reached at 8000~rpm. The 300~Nm point is located on the map computed with speed-scaled 100~rpm core loss; the reported maximum torque uses the directly solved loss at that point and can therefore fall slightly below 300~Nm (by less than 1~Nm) for a few designs that have ripple values. Ripple is not solved at speed: the phase flux linkage is solved on the 97 full-load points at 100~rpm, torque is reconstructed from it with the two-step skew synthesized, and the 6th and 12th harmonic amplitudes are read at the 300~Nm point.

\subsection{Machine geometry, materials and evaluation settings}
\label{app:geometry}
Table~\ref{tab:geom_detail} lists dimensions, materials, and operating points complementing Table~\ref{tab:geom} of the paper. Derived values follow directly from coil height $h$ and width $w$; because the model is two-dimensional, end windings are not modeled.

\begin{table}[tbp]
\centering
\caption{Additional machine geometry, materials, and evaluation settings (complementing Table~\ref{tab:geom} of the paper).}
\label{tab:geom_detail}
\scriptsize
\setlength{\tabcolsep}{3pt}
\renewcommand{\arraystretch}{0.95}
\begin{tabular}{@{}lp{0.37\linewidth}lp{0.20\linewidth}@{}}
\toprule
Item & Value / range & Unit & Note \\
\midrule
\multicolumn{4}{@{}l}{\emph{(a) Stator slot}} \\
Slot opening & 1.4 & mm & fixed \\
Slot width & $w+0.94$ ($2.94$--$5.94$) & mm & (derived) \\
Slot depth & $h+0.95$ ($10.95$--$20.95$) & mm & (derived) \\
Shoe height $H_1$ & 0.5 & mm & fixed \\
Shoe angle & 45 & deg & fixed \\
Yoke thickness & about $9.5$--$21$ & mm & (derived), varies with $h$ and $w$ \\
Tooth width & varies with radius & mm & (derived) \\
\multicolumn{4}{@{}l}{\emph{(b) Materials}} \\
Lamination steel & nonlinear $B$--$H$ curve, maximum 1.99; density 7{,}700 & T; kg/m$^3$ & \\
Magnet (NdFeB) & $\mu_r=1.05$; $H_c=-924.6$ ($B_r\approx1.22$); conductivity $7.1\times10^{5}$ & kA/m; T; S/m & no temperature dependence \\
Winding copper & conductivity $5.8\times10^{7}$ & S/m & \\
\multicolumn{4}{@{}l}{\emph{(c) Design image}} \\
Representation & $512\times512$ pixels, three materials; half-pole polar unwrapping & px & \\
\multicolumn{4}{@{}l}{\emph{(d) Evaluation and drive limits}} \\
Evaluation speeds & 4{,}000 ($T$, $r_6$, $r_{12}$), 9{,}000 ($P$), 8{,}000 ($F_r$) & rpm & \\
Power limit & 140 at 4{,}455--9{,}000~rpm; 122.5 at 14{,}600~rpm & kW & \\
Phase-voltage peak limit & 394 & V & DC link 650~V \\
Current limit & 346.5 peak (245 rms) & A & \\
Maximum speed & 14{,}600 & rpm & structural check \\
\bottomrule
\end{tabular}

\par\smallskip\parbox{0.95\linewidth}{\footnotesize\linespread{1}\selectfont Note: $h$ and $w$ denote coil height and width (mm). End windings are omitted in the 2-D model.}
\end{table}

\subsection{Alternative definition of the non-dominated set}
\label{app:n2_alt}
Table~\ref{tab:n2_pm_share_alt} reports the magnet-count shares of the non-dominated set under this alternative definition.

\begin{table}[tbp]
\centering
\caption{Alternative split-union definition of the non-dominated set over 90 runs (15 seeds per problem and generator; point estimates).}
\label{tab:n2_pm_share_alt}
\small
\setlength{\tabcolsep}{3.5pt}\begin{tabular}{lrcccc}
\toprule
 & & \multicolumn{3}{c}{Share of non-dominated points (\%)} & Seeds with at least \\
\cmidrule(lr){3-5}
Generator & Points & PM3 (\%) & PM4 (\%) & PM5 (\%) & one PM4 point \\
\midrule
Token  & 1{,}659 & 80.8 & 1.6 & 15.6 & 13/30 \\
Latent & 2{,}071 & 75.9 & 2.8 & 19.4 & 11/30 \\
Pixel  & 2{,}363 & 68.5 & 3.4 & 27.6 & 17/30 \\
\midrule
All generators & 6{,}093 & 74.4 & 2.7 & 21.5 & 41/90 \\
\bottomrule
\end{tabular}

\par\smallskip\parbox{0.95\linewidth}{\footnotesize\linespread{1}\selectfont Note: union of the PM3-targeted and PM5-targeted non-dominated sets per run, using the same search logs as Table~\ref{tab:n2_pm_share} of the paper.}
\end{table}

\section{Mechanical audit: structural path, counts and local edits}
\label{app:stress}

\paragraph{Structural path.} Each rotor image is converted to a one-pole polygonal model via the CAD path of Section~\ref{app:fea} and solved under 2-D plane-stress, linear-elastic centrifugal loading at 14{,}600~rpm (outer magnet face bonded to iron, remaining faces in frictional contact with $\mu=0.2$, frictionless supports on radial pole boundaries, free shaft bore, 0.22~mm mesh). The stress index $M1_{ns}$ is the peak iron first principal stress averaged over a 0.5~mm disk. A design is accepted only when two independent solvers agree within 5\% on $M1_{ns}$ and 2~mm on hot-spot location; all 115 completed two-solver runs agreed within 5\% (100 within 1\%). For the two designs in Figure~\ref{fig:stress_em} of the paper, reported indices and fields come from the frictional-contact solver, and the second solver (MAPDL) agrees within 0.4\%.

\paragraph{Audited designs and parent--child comparison.} The audit covers 18 parent pairs (36 parents and 36 \Ours{} children: 12 token, 6 latent, 18 pixel ends; Table~\ref{tab:stress_audit}). Hot spots separated cleanly into two regimes: \emph{rib type} (within 1~mm of the $d$-axis, radius 41--49~mm) and \emph{bridge type} (outer bridge near radius 65~mm). All 25 valid parents peaked at an outer bridge, whereas 17 of 22 valid \PMfour{} children peaked at the $d$-axis rib, matching rotor parity (every parent places a magnet across the $d$-axis; no \PMfour{} child does). Across the 16 ends where both designs were valid, children showed lower stress at 9 ends and higher stress at 7 (median $-9.9\%$, range $-68.7\%$ to $+67.2\%$; parents $>420$~MPa at 13 ends, children at 7).

\begin{table}[tbp]
\centering
\caption{Mechanical audit counts across 36 ends of 18 parent pairs (14{,}600~rpm; 420~MPa counting reference).}
\label{tab:stress_audit}
\small
\linespread{1}\selectfont\begin{tabular}{lcc}
\toprule
 & Parents & \Ours{} children \\
\midrule
Designs submitted / model built / valid & 36 / 25 / 25 & 36 / 23 / 22 \\
Index: min., median, max. (MPa) & 270, 508, 1352 & 197, 369, 855 \\
Index above 420~MPa & 21 & 9 \\
Hot spot: rib type / bridge type & 0 / 25 & 17 / 5 \\
\bottomrule
\end{tabular}
\end{table}

\begin{figure}[tbp]
\centering
\includegraphics[width=0.9\linewidth]{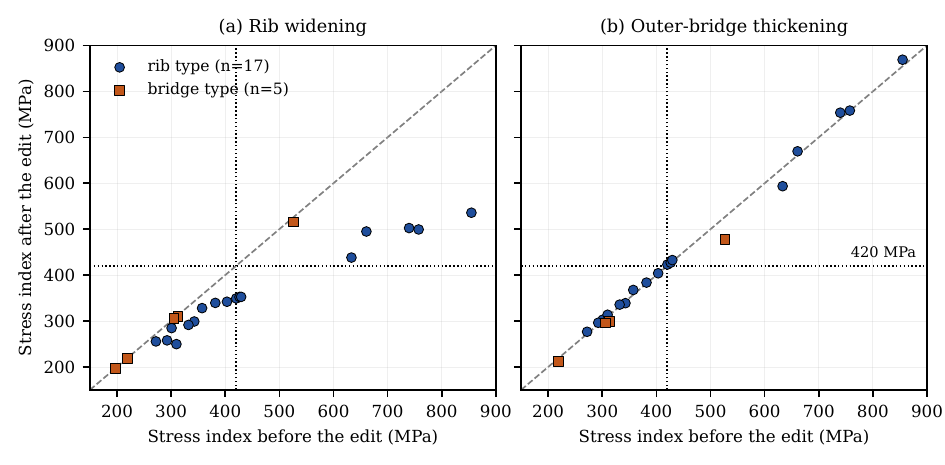}
\caption{Stress index of the 22 valid children before and after (a)~rib widening and (b)~outer-bridge thickening (21 designs in panel~b; dashed: no change; dotted: 420~MPa reference).}
\label{fig:stress_ba}
\end{figure}

\paragraph{Local edits and stress reduction.} Local edits replace air pixels with steel without changing magnets: \emph{rib widening} adds six pixels per side ($\approx 0.4$~mm total after mirroring) along the $d$-axis pocket end, an \emph{equal-pixel control} adds the same count $\ge 10$~mm away on another pocket wall, and \emph{outer-bridge thickening} adds four pixel layers at the outer pocket end. The two Figure~\ref{fig:stress_em} designs apply rib widening at 16 and 12 pixels per side ($\approx 1.0$ and $0.8$~mm total), the smallest tested widths below 420~MPa; 6-pixel (535.5 and 480.1~MPa), 8-pixel (495.6 and 433.7~MPa), and the first design's 12-pixel (456.8~MPa) edits stayed above it. These two designs are selected examples. Their equal-pixel controls gave 663.4~MPa ($-11.0\%$) and 716.9~MPa ($-5.8\%$), against $-44.9\%$ and $-50.8\%$ for rib widening (frictional-contact solver; MAPDL 665.1 and 717.3~MPa); the first control reduction lies outside the range in Table~\ref{tab:stress_edit}, whose edits add fewer pixels. The controls were not re-solved electromagnetically. Tables~\ref{tab:stress_edit}--\ref{tab:stress_ba_sum} and Figure~\ref{fig:stress_ba} summarize all 22 valid children. Across all 17 rib-limited children, rib widening lowered $M1_{ns}$ by 5.4\%--37.3\% (median 16.9\%; control-corrected $R_1 - R_c$ median 11.2 percentage points across 16 pairs, exceeding 5 points in 13). This reduced the count above 420~MPa from 9 to 6: borderline rotors fell below 420~MPa, while the six children exceeding it by $>100$~MPa stayed at 438--536~MPa. Outer-bridge thickening reduced stress only in bridge-limited children ($-2.9\%$ to $-9.2\%$, $n=4$) and raised it in 15 of 17 rib-limited children.

\begin{table}[tbp]
\centering
\caption{Stress-index change of \Ours{} children under rib widening versus equal-pixel control edits (negative = reduction).}
\label{tab:stress_edit}
\small
\linespread{1}\selectfont\begin{tabular}{llccl}
\toprule
Hot spot & Edit & Cases & Pixels & Index change: range (median) \\
\midrule
Rib (17) & Widening & 17 & 109--386 & $-37.3\%$ to $-5.4\%$ ($-16.9\%$) \\
 & Control & 16 & same & $-8.2\%$ to $-0.6\%$ ($-3.9\%$) \\
Bridge (5) & Widening & 5 & 4--14 & $-2.1\%$ to $0.0\%$ \\
 & Control & 5 & same & $-1.7\%$ to $+0.2\%$ \\
\bottomrule
\end{tabular}
\end{table}

\begin{table}[tbp]
\centering
\caption{Mean (median) stress index (MPa) before and after local edits across 22 valid children.}
\label{tab:stress_ba_sum}
\scriptsize
\linespread{1}\selectfont\setlength{\tabcolsep}{2.5pt}\begin{tabular}{llcccccc}
\toprule
Hot spot & Edit & $n$ & Before & After & Mean change [95\% CI] & Median change & $>$420~MPa \\
\midrule
Rib & Widening & 17 & 466 (403) & 363 (342) & $-$18.4\% [$-$23.1, $-$13.9] & $-$16.9\% & 8 $\to$ 5 \\
 & Thickening & 17 & 466 (403) & 467 (404) & 0.5\% [$-$0.5, 1.3] & 0.8\% & 8 $\to$ 8 \\
Bridge & Widening & 5 & 312 (305) & 309 (305) & $-$0.7\% [$-$1.4, $-$0.1] & $-$0.4\% & 1 $\to$ 1 \\
 & Thickening & 4 & 341 (309) & 321 (297) & $-$4.9\% [$-$7.7, $-$3.0] & $-$3.8\% & 1 $\to$ 1 \\
All & Widening & 22 & 431 (369) & 351 (334) & $-$14.4\% [$-$19.2, $-$9.8] & $-$12.5\% & 9 $\to$ 6 \\
 & Thickening & 21 & 442 (382) & 440 (384) & $-$0.5\% [$-$1.9, 0.6] & 0.6\% & 9 $\to$ 9 \\
\bottomrule
\end{tabular}

\par\smallskip\parbox{0.95\linewidth}{\footnotesize\linespread{1}\selectfont Note: 95\% bootstrap CIs over designs; last column counts designs $>420$~MPa before $\to$ after.}
\end{table}

\paragraph{Electromagnetic impact and modeling caveats.} Across 11 rib-widened children evaluated on the surrogate, predicted power and torque shifted by at most 0.12~kW and 0.33~Nm (within ensemble fold spread). No audited child was re-solved electromagnetically after editing. For the two non-audit designs in Figure~\ref{fig:stress_em} of the paper (which use wider edits), 107-point FEA showed torque drops of 1.0\% and 0.7\% and power drops of 2.2\% and 0.4\%, while both still met all five requirements; broader electromagnetic effects remain unquantified. Because absolute stress depends on contact and mesh modeling (showing a 15.5\%--18.7\% offset relative to parametric reference models in seven rib-type corpus designs, versus a 0.99 median ratio across 35 designs) and a separate stress surrogate had weak rank correlation on PSO rotors (Spearman $\rho=0.15$, $n=30$), stress is audited strictly by FEA via relative changes along one consistent path.

\section{Generator and surrogate training settings}
\label{app:gen}
Table~\ref{tab:gen_settings} lists the settings of the three generators and Table~\ref{tab:tok_settings} lists their image encoders and decoders. All three share the same DiT block code and conditioning module (Fourier features and an MLP feeding adaptive layer normalization), differing only in input/output projections, representation, and objective; each was trained once from scratch with seed 43. The latent and pixel models reuse the token generator's optimization recipe so optimizer settings stay identical, comparing generator families rather than individually tuned models.

\begin{table}[tbp]
\centering
\scriptsize
\caption{Training and sampling settings of the three generators.}
\label{tab:gen_settings}
\linespread{1}\selectfont\setlength{\tabcolsep}{3pt}\begin{tabular}{@{}p{0.19\linewidth}p{0.25\linewidth}p{0.25\linewidth}p{0.25\linewidth}@{}}
\toprule
 & Token generator (flow matching) & Latent generator & Pixel generator (diffusion) \\
\midrule
Representation & $32\times32$ grid of codebook indices & continuous latent $4\times32\times32$ & RGB image $512\times512\times3$ \\
Objective & variational flow matching, categorical cross-entropy & DDPM, $\varepsilon$-prediction, cosine schedule (Nichol and Dhariwal, 2021), $T=1000$ & DDPM, $x_0$-prediction (loss in $v$-space, weight $1+\mathrm{SNR}\le 26$), cosine schedule with resolution shift, $T=1000$ \\
DiT depth / width / heads & 12 / 768 / 12 & 12 / 768 / 12 & 12 / 768 / 12 \\
Patch size / tokens & 2 / 256 & 2 / 256 & 32 / 256 \\
Latent or codebook size & codebook $K=256$, $D=128$ & 4 channels (KL, $\lambda_{\mathrm{KL}}=10^{-6}$) & none \\
Condition vector & 7 entries: magnet area, d-axis magnet ratio$^{\ast}$, magnet dispersion, short-magnet level, connected-region count on the half-pole image$^{\ast}$, magnet-count code$^{\ast}$, magnet angular spread ($^{\ast}$: count-code entries 1, 4 and 5) & same & same \\
Parameters & 134{,}331{,}584 & 133{,}175{,}504 & 137{,}872{,}576 \\
Training data & 22{,}344 images; train 18{,}993 / val 3{,}351 (split seed 43) & same split & same split \\
Optimizer & AdamW (Loshchilov and Hutter, 2019), $\beta=(0.9,0.99)$, weight decay 0.05 & same & same \\
Learning rate & $5\times10^{-5}$, 10 linear warm-up epochs, then cosine to 0 at epoch 600 & same & same \\
Batch size & 256 (micro-batch 64, 4 accumulation steps; 74 optimizer steps per epoch) & same & 256 (micro-batch 256, no accumulation) \\
Epochs / selection & 600; EMA checkpoint of epoch 565 (best validation CE 0.690) & 600; EMA checkpoint of epoch 600 (best validation loss 0.0577) & 600; EMA checkpoint of epoch 600 (best validation loss 0.0153) \\
EMA, clipping, precision & EMA 0.9999, gradient clip 1.0, mixed precision, dropout 0.1 & same & same \\
Guidance & none & none & none \\
Training device & one NVIDIA RTX A6000 (48\,GB) & one NVIDIA RTX A5000 (24\,GB) & one NVIDIA A100 80\,GB \\
Training time (wall-clock, on the stated device) & 15.7 h & 16.9 h & 10.2 h \\
Sampler (NFE~4) & Heun (Karras et al., 2022), temperature 0.7 (two steps of two evaluations) & DDIM, $\eta=0$, log-SNR time grid, 4 steps & DDIM, $\eta=0$, linear time grid, 4 steps \\
\bottomrule
\end{tabular}
\end{table}

Entry 3 of the condition vector (short-magnet level) takes the values 0, 0.25, 0.5, 0.75, or 1 and records how far the lower magnet was shortened during data augmentation; the ladder keeps each parent's value fixed and updates only shape entries 0, 2, and 6. Because the three generators trained on different GPUs, wall-clock training times are not directly comparable.

\begin{table}[tbp]
\centering
\footnotesize
\caption{Image encoders and decoders used by the generators.}
\label{tab:tok_settings}
\linespread{1}\selectfont\begin{tabular}{@{}p{0.18\linewidth}p{0.38\linewidth}p{0.38\linewidth}@{}}
\toprule
 & Vector-quantized tokenizer (token generator) & KL autoencoder (latent generator) \\
\midrule
Input / latent & $512\times512$ three-material image / $32\times32$ indices, codebook $K=256$, $D=128$ & $512\times512$ image / $4\times32\times32$ continuous latent, embedding 128 \\
Encoder / decoder widths & (64, 128, 128, 128) / (128, 128, 128, 64), 2 residual blocks & (64, 128, 128, 128) / (128, 128, 128, 64) \\
Training & AdamW, $\beta=(0.5,0.9)$, weight decay 0.01; learning rate $2\times10^{-4}$ with cosine decay over 300 epochs; mixed precision; adversarial loss from epoch 30 & batch 8, 200 epochs, validation fraction 0.15, seed 42, $\lambda_{\mathrm{KL}}=10^{-6}$ \\
Checkpoint & generator trained on codes of the epoch-90 checkpoint (reconstruction $L_1\approx0.0089$); encoding and decoding at generation and inversion use the epoch-110 checkpoint & epoch 79 (validation $L_1=0.000995$) \\
Latent standardization & not applicable & channel-wise mean and standard deviation from the training split, inverted before decoding \\
Data & the same 22{,}344 images & the same 22{,}344 images \\
\bottomrule
\end{tabular}
\end{table}

Optimizer settings, the 300-epoch cosine learning-rate schedule, and the epoch-30 adversarial-loss start of the vector-quantized tokenizer were verified directly from the saved optimizer and scheduler states in both checkpoints.

\subsection{Training corpus}
\label{app:corpus}
Table~\ref{tab:corpus} lists the composition of the generator training corpus.

\begin{table}[tbp]
\centering
\caption{Composition of the 22{,}344-image training corpus by nominal magnet count and source.}
\label{tab:corpus}
\footnotesize
\setlength{\tabcolsep}{2.5pt}\resizebox{\linewidth}{!}{\begin{tabular}{@{}lrrrrrr@{}}
\toprule
Magnet pieces & Own parametric & Published-derived & Own synthesized & Total & of which shortened & Share \\
\midrule
PM2 & 0 & 962 & 0 & 962 & 0 & .043 \\
PM3 & 4{,}810 & 4{,}810 & 0 & 9{,}620 & 7{,}696 & .431 \\
PM4 & 0 & 0 & 9{,}000 & 9{,}000 & 7{,}200 & .403 \\
PM5 & 0 & 962 & 1{,}800 & 2{,}762 & 0 & .124 \\
\midrule
Total & 4{,}810 & 6{,}734 & 10{,}800 & 22{,}344 & 14{,}896 & 1 \\
\bottomrule
\end{tabular}}

\par\smallskip\parbox{0.95\linewidth}{\footnotesize\linespread{1}\selectfont Note: nominal counts follow the source design family; measured counts using the paper's counter differ (most for PM2) (1{,}951 PM2, 8{,}733 PM3, 8{,}901 PM4, 2{,}759 PM5 vs.\ nominal 962, 9{,}620, 9{,}000, 2{,}762) and appear in Table~\ref{tab:n2_pm_share} of the paper. ``Shortened'' denotes base variants with shortened lower magnets.}
\end{table}

\begin{figure}[!h]
\centering
\includegraphics[width=\linewidth]{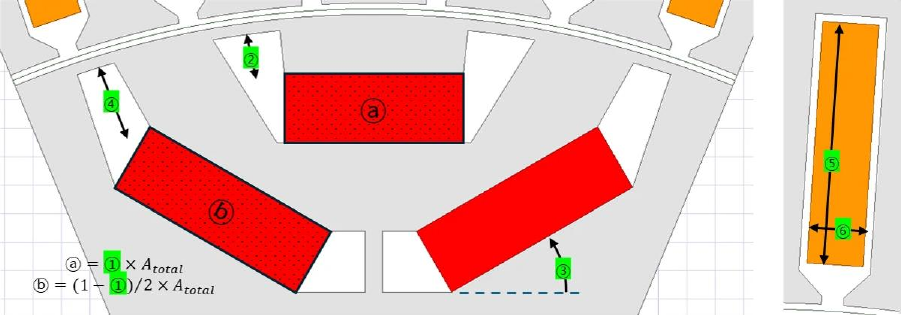}
\caption{Six variables of the own parametric PM3 family (left, rotor; right, one stator coil) with sampled ranges. \textcircled{\scriptsize 1}~area share of the central magnet \textcircled{a} in the total magnet area (0.2--0.45), each inclined magnet \textcircled{b} taking half of the remainder; \textcircled{\scriptsize 2}~depth of the air pocket beside the central magnet (1--3~mm); \textcircled{\scriptsize 3}~inclination angle of the side magnets (7.5--60$^\circ$); \textcircled{\scriptsize 4}~length of the outer air pocket of each side magnet (7--10~mm); \textcircled{\scriptsize 5}~coil height (10--20~mm); \textcircled{\scriptsize 6}~coil width (2--5~mm).}
\label{fig:param_pm3}
\end{figure}

Figure~\ref{fig:param_pm3} shows the parametrization of the own parametric PM3 family. We built this family directly in AEDT, separately from the published shapes. Four variables set the magnets and air cavities of the rotor and two set the stator coil. The 962 base designs were drawn by maximin sampling, and their shortened-magnet variants complete the 4{,}810 images; the coil variables do not appear in the rotor image.

\subsection{Step schedule of the ladder within one end}
\label{app:ladder_steps}
Within each end, the ladder runs a short local search starting from the parent and guided by the surrogate selection folds ($\mathcal{F}_{\mathrm{sel}}=\{0,1,2\}$):
\begin{enumerate}
\item \emph{First jump.} One child is sampled from the parent's stored latent and condition, setting the count-code entries to \PMfour{} and shifting the three shape entries by $\beta=0.25$ toward the target (consensus target for \Ours{}, nearest bank design for LAD). This child initializes the incumbent if it is eligible (measured count four, fragment-free).
\item \emph{Rounds of four candidates.} Each round samples four candidates around the incumbent $(z^\star, s^\star)$ with count-code entries locked: (i)~Gaussian noise on both shape ($\sigma_c^{(r)}$) and latent ($\sigma_z^{(r)}$); (ii)~shape pulled by $\eta=0.15$ toward the target plus half-size shape noise ($0.5\,\sigma_c^{(r)}$); (iii)~half-size shape noise only ($0.5\,\sigma_c^{(r)}$); and (iv)~latent noise only ($\sigma_z^{(r)}$). Noise scales decay over rounds 1--3 as $\sigma_c=(0.06,\,0.03,\,0.015)$ and $\sigma_z=(0.03,\,0.015,\,0.008)$, then stay fixed at the round-3 level for rounds 4--6.
\item \emph{Rounds and pool.} Six rounds generate 4, 4, 4, 4, 4, and 2 candidates, totaling 23 per end including the jump child (up to 46 per pair). The fixed-budget pair pool $\mathcal{P}_{23}$ slices the first 12 from end~A and the first 11 from end~B.
\item \emph{Scoring and acceptance.} Each candidate is decoded, measured, and scored on $\mathcal{F}_{\mathrm{sel}}$ relative to its parent at the same coil. The selection score $J(x,p)$ in Algorithm~\ref{alg:magpie} takes the minimum margin across power, torque, the three ripple limits (plus magnet area fraction $M$ for \PTM{}). Power, torque, and magnet margins are scaled so 1 equals no loss and 0 sits at the tolerance boundary of $S$ ($2.6$~kW, $4$~Nm, and $+0.025$ relative magnet area), while each ripple margin is scaled in units of 5\% of its limit (Section~\ref{app:defs}). An eligible candidate replaces the incumbent whenever its score is higher, taking effect at the start of the next round.
\item \emph{Output and fallback.} Candidates stay in generation order. The end's final child is the last accepted incumbent, or the initial jump child if no candidate was eligible.
\end{enumerate}

\subsection{Surrogate}
\label{app:surrogate}
The electromagnetic surrogate is a five-fold cross-validation ensemble (seed 42) of DenseNet-161 regressors (Huang et al., 2017). Each network replaces the first convolution of DenseNet-161 with a newly initialized one that accepts a five-channel $512\times512$ input---the three-color RGB rotor image stacked with two spatially uniform channels encoding normalized coil height and coil width---and appends a two-layer regression head (\texttt{Linear(2208,256)--}\allowbreak\texttt{ReLU--Dropout(0.1)--}\allowbreak\texttt{Linear(256,16)}) predicting 16 electromagnetic targets under masked MSE with per-fold \texttt{StandardScaler} normalization: motor efficiency, inverter efficiency, combined motor--inverter efficiency, drive-cycle copper and iron losses, maximum torque ($T$), torque margin, maximum power ($P$), power margin, 6th- and 12th-order torque ripples ($r_6$, $r_{12}$), copper and iron losses at maximum torque, copper and iron losses at a reference operating point, and 12th-order radial-force ripple ($F_r$). Five outputs ($T$, $P$, $r_6$, $r_{12}$, $F_r$) enter optimization and evaluation, while the remaining 11 act as auxiliary multi-task targets. Training has two stages, both using only labeled designs from the 22{,}344-image corpus. First, for each of the five folds, a base network that is ImageNet-pretrained except for the new first convolution and the regression head is trained on the other four folds of 1{,}409 labeled corpus designs for 200 epochs (Adam, learning rate $5\times10^{-5}$, weight decay $10^{-4}$, batch size 16), retaining the epoch with the lowest loss on the held-out fold. Second, starting from these base weights, the network of each fold is fine-tuned on the extended label set described below for 20 epochs (Adam, learning rate $10^{-5}$, weight decay $10^{-4}$, batch size 16), keeping the final epoch. No generated-design FEA label enters training. The training labels comprise 2{,}091 corpus designs (torque and power 2{,}091, $r_6$ and $r_{12}$ 1{,}336, $F_r$ 953; 36 \PMfour{} corpus entries failing the magnetization-orientation quality check are excluded). The labeled designs are not a uniform sample of the corpus: part of the \PMfour{} labels were chosen for high predicted torque and solved with the 97 full-load points plus direct loss solves at 4000 and 9000~rpm (not 577-point maps). An additional targeted holdout set of 97 high-torque \PMfour{} corpus designs, selected and evaluated under the same reduced-point protocol, was excluded from all training folds; on this targeted holdout set, $R^2$ is 0.47 for $r_6$ and 0.85 for $T$. The surrogate overpredicts torque on corpus \PMfour{} designs below 300~Nm (mean bias about $+8$~Nm).

Unless noted otherwise, all main-text tables and figures---plus Supplementary Tables~\ref{tab:nfe_supply}, \ref{tab:area_cells}, \ref{tab:surrogate_accuracy_indep}, and~\ref{tab:fea_transfer} and Figures~\ref{fig:area_old} and~\ref{fig:pso_supply_curves_s}---use this main 2{,}091-label surrogate, including the parent searches. A separate set of auxiliary sensitivity sweeps, qualitative examples, and legacy 577-point or structural diagnostics used reduced-label corpus surrogates trained on earlier corpus-label subsets without generated-design FEA labels (prior to the final 2{,}091-design corpus curation and 36-entry orientation-quality filter): Figure~\ref{fig:claim1_qual}; Tables~\ref{tab:chain_nfe} and~\ref{tab:chain_dpm3} and the mismatched-partner control; Tables~\ref{tab:code4}, \ref{tab:code4_contrasts}, \ref{tab:pi_supply}, \ref{tab:pi_chain}, and~\ref{tab:fea_cells}; the method-development $\pi$ sweep; the parent checks of Section~\ref{app:fea_yield}; the Wasserstein crossover of Section~\ref{app:refarms}; and the audited designs of Tables~\ref{tab:stress_audit}, \ref{tab:stress_edit}, and~\ref{tab:stress_ba_sum} and Figure~\ref{fig:stress_ba}. Main and reduced-label results are never pooled in any table or figure. Table~\ref{tab:surrogate_accuracy_indep} reports the accuracy of the main surrogate on generated designs outside the corpus.

\paragraph{Surrogate and sample behind each result.} With the main surrogate, the parent searches (Tables~\ref{tab:n2_pm_share} and~\ref{tab:n2_pm_share_alt}) use 90 runs in total (15 seeds per problem and generator), and the six-cell results (Table~\ref{tab:area}, Tables~\ref{tab:area_cells} and~\ref{tab:pi_supplyk}, and Figures~\ref{fig:forest}, \ref{fig:area}, \ref{fig:area_old}, and~\ref{fig:pso_supply_curves_s}) use 90 seeds per cell. Figure~\ref{fig:refarms} and Tables~\ref{tab:nfe_supply} and~\ref{tab:swap} use the first 30 seeds per cell. Figure~\ref{fig:parents} uses 90 seeds, except for its shuffled-partner row (30 seeds). Table~\ref{tab:surrogate_accuracy} is computed out of fold on the standard set of 1{,}408 labeled designs. The ladder rows of Table~\ref{tab:chain} and Tables~\ref{tab:chain_card} and~\ref{tab:chain_aside} use 300 pairs with three repeats; the straight-line rows of Table~\ref{tab:chain} use no surrogate. Table~\ref{tab:fea_means}, Table~\ref{tab:fea_transfer}, Table~\ref{tab:surrogate_accuracy_indep}, and the design selection of Figure~\ref{fig:stress_em} rest on the 107-point FEA.

\begin{table}[tbp]
\centering
\small
\setlength{\tabcolsep}{4pt}
\caption{Surrogate accuracy against FEA on generated \PMfour{} search designs outside the corpus.}
\label{tab:surrogate_accuracy_indep}
\begin{tabular}{llrrrr}
\toprule
Quantity & Set & $n$ & MAE & Bias & $R^2$ \\
\midrule
$T$ & MAGPIE-PSO & 191 & 14.07 & +7.79 & 0.09 \\
 & PM4LOCK-PSO & 226 & 12.42 & +5.50 & 0.25 \\
$P$ & MAGPIE-PSO & 191 & 6.00 & $-$2.25 & 0.70 \\
 & PM4LOCK-PSO & 226 & 6.02 & $-$2.22 & 0.81 \\
$r_6$ & MAGPIE-PSO & 191 & 2.71 & $-$1.97 & $-$0.35 \\
 & PM4LOCK-PSO & 226 & 2.15 & $-$1.30 & $-$0.19 \\
$r_{12}$ & MAGPIE-PSO & 191 & 1.12 & +0.05 & 0.25 \\
 & PM4LOCK-PSO & 226 & 1.05 & +0.33 & 0.20 \\
$F_r$ & MAGPIE-PSO & 188 & 6.26 & +1.77 & 0.12 \\
 & PM4LOCK-PSO & 215 & 6.31 & +2.31 & 0.10 \\
\bottomrule
\end{tabular}

\par\smallskip\parbox{0.95\linewidth}{\footnotesize\linespread{1}\selectfont Note: all completed solves of the two seeded searches, scored on judgment folds 3--4 (bias = prediction minus FEA; $T,r_6,r_{12}$ in Nm, $P$ in kW, $F_r$ in N). Because designs were selected by surrogate-guided search, $T$ and $P$ use reduced-point loss solves as reference only.}
\end{table}

\section{Finite-element verification protocol and magnetization audit}
\label{app:fea}

\subsection{Electromagnetic model and qualification specification}
\label{app:fea_model}
\label{app:qualify}
\label{app:fea_post}
One pole ($45^\circ$ sector) of the 8-pole, 48-slot IPMSM is solved as a 2-D transient problem in Ansys Maxwell (Electronics Desktop 2023 R2) with periodic radial boundaries and zero outer vector potential (Table~\ref{tab:fea_model}); only the rotor interior and coil height/width change across designs.

\begin{table}[tbp]
\centering
\footnotesize
\caption{Electromagnetic finite-element model settings.}
\label{tab:fea_model}
\linespread{1}\selectfont\begin{tabular}{@{}p{0.25\linewidth}p{0.70\linewidth}@{}}
\toprule
Item & Value \\
\midrule
Geometry & 8 poles, 48 slots; stack 153~mm; rotor OD 132~mm, shaft bore 50~mm; stator OD 200~mm; air gap 0.8~mm \\
Lamination steel & nonlinear $B$--$H$ curve (68 points, max 1.99~T); rotor/stator core loss post-processed \\
Magnet (NdFeB) & $\mu_r=1.05$, $H_c=-924.6$~kA/m ($B_r\approx 1.22$~T), $\sigma=7.1\times 10^5$~S/m (eddy currents enabled) \\
Winding \& excitation & 3-phase stranded coils, 2 parallel paths, 8 conductors/coil side; $i_a=I_{pk}\cos(\omega_e t+\beta)$ \\
Mesh \& solver & length-based mesh ($\le 2{,}500$ elements/object), nonlinear residual $10^{-4}$; map: 1.5 electrical periods ($4^\circ$ steps, 135 steps); $F_r$: 1/6 period ($2^\circ$ steps, 30 steps) \\
\bottomrule
\end{tabular}
\end{table}

Table~\ref{tab:qualify_spec} summarizes qualification limits and operating points. Full efficiency maps run 577 transient solves (1 no-load point plus an $8\times 12\times 6$ grid over $I_{pk}\in\{1,50,\dots,350\}$~A, $\beta\in[-20^\circ,90^\circ]$, and speeds 100--20{,}000~rpm), taking $\approx 6.5$~h per design on a 64-core workstation (eight concurrent solves) or 13--26~h on a 6-core desktop. Post-processing applies two-step rotor skew ($\pm 7.5^\circ$ electrical), analytical copper loss ($50\,^\circ$C with AC factor), mechanical loss, and 12~kHz inverter loss under drive limits ($V_{dc}=650$~V, $V_{ph,\text{pk}}=394$~V, $I_{pk}=346.5$~A). For generated-design verification, the 107-point protocol replaces the 577-point sweep with 97 full-load points plus 10 requirement points (50--60~min/design on 64 cores), agreeing with 577-point maps within 0.032~Nm in $r_6$/$r_{12}$ (eight designs) and, where the 577-point reference is free of the loss artifact noted in Section~\ref{app:fea_yield}, within 0.01~Nm in $T$ and 0.02~kW in $P$ (three designs). Within the 97 full-load points, an initial \emph{25-point screening gate} checks whether the torque-spline upper bound reaches $\ge 300$~Nm before solving the remaining 72 points, terminating weak rotors early. Ripples ($r_6, r_{12}$) and $F_r$ are undefined whenever a rotor cannot reach 300~Nm at 4000~rpm or 140~kW at 8000~rpm; efficiency (audit only) is evaluated over a 1{,}801~s drive cycle. Table~\ref{tab:fea_cohorts} summarizes all electromagnetic FEA cohorts reported in Section~\ref{sec:fea}.

\begin{table}[tbp]
\centering
\caption{Electromagnetic finite-element verification cohorts (Section~\ref{sec:fea} of the paper and Section~\ref{app:fea_yield}).}
\label{tab:fea_cohorts}
\scriptsize
\setlength{\tabcolsep}{3pt}
\begin{tabular}{@{}>{\raggedright\arraybackslash}p{0.19\linewidth}>{\raggedright\arraybackslash}p{0.11\linewidth}>{\raggedright\arraybackslash}p{0.17\linewidth}>{\raggedright\arraybackslash}p{0.13\linewidth}>{\raggedright\arraybackslash}p{0.33\linewidth}@{}}
\toprule
Cohort & Protocol & Count & Selecting surrogate & Role \\
\midrule
Parent error checks & 577-pt map & 8 + 7 parents & Reduced-label & Parent-level bias \& ripple sensitivity \\
Orientation audit & CAD check & 65 (+1{,}486 retro.) & --- & Diagnose \& fix even-count mag.\ tilt \\
Diagnostic map batch & 577-pt map & 134 (incl.\ 40 search) & Reduced-label & Quantify optimistic selection bias (Table~\ref{tab:fea_cells}) \\
Balanced verification & 107-pt (+25-pt gate) & 23 parents; $\le$54 per arm and budget & Main & Main physical comparison (Table~\ref{tab:fea_means}) \\
\bottomrule
\end{tabular}

\par\smallskip\parbox{0.95\linewidth}{\footnotesize\linespread{1}\selectfont Note: one further parent map is excluded from the eight-parent check because its converted model did not match its source image.}
\end{table}

\begin{table}[tbp]
\centering
\caption{Qualification specification and evaluation operating points (harmonic amplitudes, not peak-to-peak).}
\label{tab:qualify_spec}
\footnotesize
\begin{tabular}{@{}>{\raggedright\arraybackslash}p{0.18\linewidth}>{\raggedright\arraybackslash}p{0.52\linewidth}cc@{}}
\toprule
Quantity & Operating point and definition & Requirement & Unit \\
\midrule
Torque $T$ & largest net torque within drive limits at 4000~rpm & $\ge 300$ & Nm \\
Power $P$ & largest output power within drive limits at 9000~rpm & $\ge 140$ & kW \\
Torque ripple $r_6$, $r_{12}$ & 6th/12th harmonic amplitude at 4000~rpm, 300~Nm (min.\ current) & $\le 7.3$, $\le 4.9$ & Nm \\
Radial force $F_r$ & 12th-order amplitude at 8000~rpm, 140~kW ($\approx 167.1$~Nm, max of two skews) & $\le 29.0$ & N \\
\bottomrule
\end{tabular}
\end{table}

\subsection{Image-to-solver conversion and magnetization-direction audit}
\label{app:cond_mag}
Each $512\times512$ half-pole polar image is mapped back to physical coordinates, cleaned of sub-mesh fragments, and traced into smoothed closed polylines. Magnets are slightly enlarged to eliminate iron slivers (raising magnet area by 1.9\%--3.1\% and reducing air area by 5.4\%--6.7\%), mirrored to a $45^\circ$ pole, exported as STEP bodies, and imported into the base Maxwell project with the design's coil parameters. Every converted model is checked for coil values, magnet count, and magnet area ($\pm 5\%$).

Auditing the first 65 converted files exposed systematic magnetization errors concentrated on even-count (\PMfour{}) children (Table~\ref{tab:mag_audit}), confirmed by a retrospective audit of 1{,}486 historical CAD files (Table~\ref{tab:mag_hist}). The converter assigns a fixed radial axis only to magnets centered within 0.5~mm of the pole centerline (covering odd-count PM3/PM5 center magnets). For all other magnets, it aligns magnetization along the single longest polyline edge while heavily penalizing axes pointing away from the centerline. On left--right outer magnet pairs beside the centerline in \PMfour{} rotors, slight edge tilt triggered this penalty and rotated magnetization nearly circumferentially (reproducing all 261 axes across the 65 files within $2\times 10^{-6}$~deg, and 5{,}809 of 5{,}832 historical magnets). Because 5 of 26 children also showed $10^\circ$--$30^\circ$ tilts (up to 3.4\% magnetization loss), a pre-solver audit blocks deviations $>30^\circ$ and realigns magnets $>10^\circ$ (aspect ratio $\ge 1.5$, area $\ge 1$~mm$^2$) to their short principal axis on a copy before solving.

\begin{table}[tbp]
\centering
\footnotesize
\caption{Magnet-orientation audit of the first 65 converted designs (angle from magnet short axis, $30^\circ$ threshold).}
\label{tab:mag_audit}
\linespread{1}\selectfont\setlength{\tabcolsep}{2.5pt}\resizebox{\linewidth}{!}{\begin{tabular}{@{}lccccc@{}}
\toprule
Role & Designs & Magnets & Median / max angle ($^\circ$) & Magnets $>30^\circ$ & Designs affected \\
\midrule
Parent A (PM3) & 20 & 60 & 1.7 / 10.6 & 0 & 0 \\
Parent B (PM5) & 19 & 97 & 2.5 / 67.2 & 4 & 2 \\
Child (PM4) & 26 & 104 & 7.6 / 89.8 & 40 & 20 \\
\bottomrule
\end{tabular}}
\end{table}

\begin{table}[tbp]
\centering
\footnotesize
\caption{Retrospective orientation audit of historical CAD files ($>30^\circ$ affected / total; overlapping batches).}
\label{tab:mag_hist}
\linespread{1}\selectfont\begin{tabular}{@{}lc@{}}
\toprule
Group & Affected / total \\
\midrule
\PMfour{} designs & 349 / 840 \\
Other even magnet counts & 15 / 72 \\
Odd magnet counts & 16 / 574 \\
\bottomrule
\end{tabular}
\end{table}

\subsection{Efficiency-map completion and search-design comparison}
\label{app:fea_yield}
Across the initial corrected-copy batch (13 parent and 22 child maps: 12 corrected, 10 uncorrected; 12 \Ours{}, 10 PM4LOCK-L) and the expanded 577-point diagnostic batch (Table~\ref{tab:funnel2}), 134 full 577-point maps completed: 36 parents, 33 \Ours{} children, 25 PM4LOCK-L children, and 40 search designs. Among the 58 child maps, 41 used orientation-corrected files and 17 passed uncorrected, giving 15 complete parent\,+\,\Ours{}\,+\,PM4LOCK-L triplets and 30 parent\,+\,\Ours{} pairs (completed solves, not a random sample). Parent and ladder-child maps are tallied without arm comparison, so no conclusions are drawn from them; these parents are distinct from Table~\ref{tab:fea_means} of the paper. In a subset of these diagnostic maps, a solver loss configuration artifact inflated iron loss several-fold, lowering FEA $T$ by about 0.4--1.1~Nm and $P$ by about 3--6.5~kW (seven designs compared with direct-loss solves); $r_6$ and $r_{12}$, obtained from flux linkage, are unaffected. The number of affected search designs has not been determined, so the $T$ and $P$ columns of Table~\ref{tab:fea_cells} carry this additional error. Table~\ref{tab:fea_cells} lists cell-by-cell surrogate-minus-FEA differences for the 40 surrogate-selected search designs (37/40 predicted within ripple limits vs.\ 3/40 passing in FEA: 2/16 uncorrected and 1/24 corrected). Because these designs were chosen under surrogate ripple screening, the table reflects optimistic selection bias rather than unconditional surrogate error.

\begin{table}[tbp]
\centering
\footnotesize
\caption{Completed 577-point efficiency maps in the expanded diagnostic batch by group.}
\label{tab:funnel2}
\linespread{1}\selectfont\setlength{\tabcolsep}{3pt}\resizebox{\linewidth}{!}{\begin{tabular}{@{}lccc@{}}
\toprule
Group & Maps completed & Uncorrected / corrected & Ripple defined ($T\ge 300$~Nm) \\
\midrule
Parents & 23 & 21 / 2 & 23 \\
\Ours{} children & 21 & 5 / 16 & 18 \\
PM4LOCK-L children & 15 & 2 / 13 & 11 \\
Search designs & 40 & 16 / 24 & 35 \\
\bottomrule
\end{tabular}}
\end{table}

\begin{table}[tbp]
\centering
\scriptsize
\caption{Surrogate-minus-FEA differences across the 40 diagnostic search designs by cell.}
\label{tab:fea_cells}
\linespread{1}\selectfont\setlength{\tabcolsep}{3pt}
\resizebox{\linewidth}{!}{%
\begin{tabular}{@{}lclllcl@{}}
\toprule
Cell & $n$ & Torque (Nm) & Power (kW) & $r_6$ (Nm) & Limits & Parent \\
\midrule
\multicolumn{7}{@{}l}{\emph{Search started from \Ours{} candidates}} \\
\PT{}, latent & 4 & $+5.8$ [$-7.2$, $+23.8$] & $+0.5$ [$-3.3$, $+13.1$] & $-1.4$ [$-3.5$, $+2.6$] (4) & 0/4 & 4/0/0 of 4 \\
\PT{}, pixel & 4 & $-3.3$ [$-8.7$, $+6.9$] & $-4.4$ [$-7.0$, $-2.4$] & $-2.3$ [$-4.8$, $+0.0$] (4) & 1/4 & 1/0/1 of 2 \\
\PT{}, token & 2 & $+24.0$ [$+5.5$, $+42.4$] & $-2.7$ [$-11.3$, $+6.0$] & $-1.2$ [$-2.6$, $+0.3$] (2) & 1/2 & 1/0/1 of 2 \\
\PTM{}, latent & 4 & $+16.5$ [$-16.8$, $+40.7$] & $+0.7$ [$-4.9$, $+21.9$] & $-1.0$ [$-4.8$, $-0.3$] (3) & 0/4 & 1/0/1 of 2 \\
\PTM{}, pixel & 3 & $+0.8$ [$-0.7$, $+15.5$] & $-8.9$ [$-12.2$, $+2.7$] & $-7.1$ [$-7.4$, $-4.8$] (3) & 0/3 & -- \\
\PTM{}, token & 3 & $+33.7$ [$+20.5$, $+48.6$] & $+1.3$ [$-5.7$, $+5.2$] & $-2.8$ [$-5.3$, $-0.4$] (2) & 0/3 & 1/0/0 of 1 \\
\midrule
\multicolumn{7}{@{}l}{\emph{Search started from comparison-arm candidates}} \\
\PT{}, latent & 3 & $-8.6$ [$-19.8$, $+8.6$] & $-2.8$ [$-10.0$, $+0.7$] & $-1.4$ [$-1.6$, $-0.5$] (3) & 0/3 & 2/0/1 of 3 \\
\PT{}, pixel & 4 & $-1.8$ [$-24.1$, $+6.9$] & $-6.3$ [$-15.6$, $-3.4$] & $-1.1$ [$-6.8$, $-0.3$] (4) & 1/4 & 1/1/0 of 2 \\
\PT{}, token & 3 & $+27.4$ [$+20.6$, $+34.4$] & $-4.6$ [$-6.0$, $+3.2$] & $-1.9$ [$-3.4$, $-1.4$] (3) & 0/3 & 3/0/0 of 3 \\
\PTM{}, latent & 4 & $+29.1$ [$+19.0$, $+41.3$] & $+7.4$ [$+2.1$, $+16.7$] & $-5.3$ [$-7.5$, $-3.0$] (2) & 0/4 & 2/0/0 of 2 \\
\PTM{}, pixel & 4 & $-1.4$ [$-12.5$, $+14.2$] & $-5.8$ [$-8.2$, $+1.7$] & $-1.8$ [$-4.4$, $-0.6$] (4) & 0/4 & -- \\
\PTM{}, token & 2 & $+49.6$ [$+42.2$, $+57.1$] & $+20.4$ [$+2.5$, $+38.4$] & $-1.4$ [$-1.4$, $-1.4$] (1) & 0/2 & 0/1/0 of 1 \\
\bottomrule
\end{tabular}}

\par\smallskip\parbox{0.95\linewidth}{\footnotesize\linespread{1}\selectfont Note: median [min, max] from the reduced-label surrogate that selected these designs (positive = surrogate higher; $r_6$ count where $T\ge 300$~Nm in parentheses). Limits: FEA pass count out of $n$ (surrogate passed 37/40). Parent: agree / differ / within 1.2~Nm on torque-change sign versus parent.}
\end{table}

\paragraph{Search-design bias (577-point diagnostic maps).} The 40 search designs are \PMfour{} designs from surrogate-guided PSO initialized by two arms (20 each). Across those 40 surrogate-selected search designs, the reduced-label surrogate predicted 37/40 within all three ripple limits, whereas FEA passed only 3/40 (2/16 uncorrected, 1/24 corrected). Five \PTM{} designs fell below 300~Nm in FEA, leaving $r_6$/$r_{12}$ undefined at the 300~Nm, 4000~rpm operating point. Where defined, predicted $r_6$ spanned 5.8--7.9~Nm versus FEA 4.0--15.3~Nm, with negative median surrogate-minus-FEA $r_6$ in all 12 (arm, problem, generator) cells---showing systematic $r_6$ underprediction. Cell-median surrogate-minus-FEA errors ranged from $-8.6$ to $+49.6$~Nm in torque (three of the four largest in token-generator cells) and $-8.9$ to $+20.4$~kW in power; FEA $T$ and $P$ from some of these maps carry a solver loss artifact that leaves $r_6$ unaffected (see above). Across the 22 designs with a matched parent map (10 cells), median FEA torque shifted by $-8$ to $-59$~Nm in eight cells and $+0.2$ to $+7.7$~Nm in two; whenever FEA dropped by $\ge 20$~Nm, the surrogate predicted smaller drops ($-3$ to $-11$~Nm) or the opposite sign. Because these 40 designs were chosen by the surrogate, they reflect optimistic selection bias rather than unconditional surrogate error.

\paragraph{Parent-design comparison (577-point maps).} Two parent checks rest on reduced-label surrogates (Table~\ref{tab:fea_cohorts}; Section~\ref{app:surrogate}). In the first (eight \PT{} parents: four PM3, four PM5), surrogate-minus-FEA torque bias on 577-point maps was $+2.9$~Nm (MAE 9.0~Nm). The surrogate passed all eight on torque, power, and both ripple limits ($F_r$ not evaluated), whereas FEA passed four (failing three on $r_{12}$ and one on $r_6$). In a separate seven-parent check, two met all five requirements; torque errors lay within $\pm 16$~Nm for six designs ($+51$~Nm for one), and two of three ripple exceedances were $\le 0.24$~Nm---smaller than the $r_6$ MAE of the first check's surrogate (1.9~Nm). By contrast, under an intermediate reduced-label surrogate and 107-point labels, parent torque was underpredicted (bias $-9.8$ and $-4.9$~Nm across 27 PM3 and 19 PM5 parents). Because the surrogate checkpoint, label protocol, and sample all differed across these diagnostic batches, this sign reversal cannot be attributed to any single factor.

\paragraph{Prediction-to-FEA transfer on the balanced 107-point set.} Table~\ref{tab:fea_transfer} compares surrogate predictions (judgment folds) with FEA across the $B=208$ designs of Table~\ref{tab:fea_means} (54 per arm). Paired power differences (MAGPIE-PSO minus PM4LOCK-PSO, 95\% CIs) at $B=23$, 52, 104, and 208 are $+6.5$ $[-1.6,+16.5]$, $+1.6$ $[-4.6,+7.6]$, $-0.5$ $[-6.0,+4.7]$, and $-0.4$ $[-4.6,+3.1]$~kW. Power transfers well in both arms (mean error under 2~kW), while torque is overpredicted by 9 and 7~Nm and $r_6$ is underpredicted by 2.2 and 1.9~Nm. Although every design was predicted to pass the $r_6$ limit, only 19/54 met it in FEA in each arm, and predicted $r_6$ correlated poorly with FEA ($r=0.13$ and $-0.06$). Because \Ours{} seeds come from surrogate-guided ladder rounds whereas control seeds use two count-code projections plus 21 unguided random \PMfour{}-coded designs, this comparison mixes method effects with surrogate selection intensity and does not test whether the ladder arms in Table~\ref{tab:area} share the same ripple offset.

\begin{table}[tbp]
\centering
\footnotesize
\caption{Surrogate predictions versus FEA on the balanced 107-point set ($B=208$, judgment folds).}
\label{tab:fea_transfer}
\linespread{1}\selectfont\setlength{\tabcolsep}{4pt}
\begin{tabular}{@{}llrrrrrl@{}}
\toprule
Group & Output & $n$ & Predicted & FEA & Mean error & $r$ & Pass \\
\midrule
MAGPIE-PSO & $T$ (Nm) & 54 & 335.6 & 326.6 & $+9.1$ & 0.57 & 54 $\rightarrow$ 53 \\
 & $P$ (kW) & 54 & 176.5 & 178.3 & $-1.8$ & 0.82 & 54 $\rightarrow$ 54 \\
 & $r_6$ (Nm) & 54 & 6.27 & 8.48 & $-2.22$ & 0.13 & 54 $\rightarrow$ 19 \\
 & $r_{12}$ (Nm) & 54 & 2.87 & 2.76 & $+0.12$ & 0.61 & 54 $\rightarrow$ 47 \\
 & $F_r$ (N) & 54 & 19.9 & 18.6 & $+1.3$ & 0.34 & 54 $\rightarrow$ 48 \\
\midrule
PM4LOCK-PSO & $T$ (Nm) & 54 & 337.0 & 329.5 & $+7.4$ & 0.59 & 54 $\rightarrow$ 53 \\
 & $P$ (kW) & 54 & 172.1 & 174.1 & $-2.0$ & 0.85 & 53 $\rightarrow$ 53 \\
 & $r_6$ (Nm) & 54 & 6.26 & 8.13 & $-1.88$ & $-0.06$ & 54 $\rightarrow$ 19 \\
 & $r_{12}$ (Nm) & 54 & 2.71 & 2.53 & $+0.19$ & 0.60 & 54 $\rightarrow$ 49 \\
 & $F_r$ (N) & 54 & 20.4 & 17.5 & $+3.0$ & 0.34 & 54 $\rightarrow$ 52 \\
\bottomrule
\end{tabular}

\par\smallskip\parbox{0.95\linewidth}{\footnotesize\linespread{1}\selectfont Note: error = surrogate minus FEA; $r$ = Pearson correlation. Pass gives predicted passes $\rightarrow$ FEA passes among those predicted to pass; $F_r$ counts designs where $F_r$ is defined.}
\end{table}

\end{document}